\documentclass[12pt]{article}
\usepackage[margin=1in]{geometry}
\usepackage[T1]{fontenc}
\usepackage[utf8]{inputenc}
\usepackage{CJKutf8} 
\usepackage{amsmath,amssymb,amsthm}
\usepackage{graphicx}
\usepackage[round,authoryear]{natbib}
\bibpunct{(}{)}{;}{a}{,}{,}
\usepackage{mathtools,bm}
\usepackage{booktabs,array,tabularx}
\usepackage{placeins}
\usepackage[normalem]{ulem}
\usepackage{needspace}
\usepackage{algorithm}
\usepackage{algpseudocode}
\usepackage{microtype}
\usepackage{xcolor}
\usepackage{enumitem}
\usepackage[hidelinks]{hyperref}
\usepackage[nameinlink,capitalize,noabbrev]{cleveref}
\usepackage{etoolbox}
\usepackage{bibunits}
\usepackage[font=small]{caption}
\newenvironment{keywords}{\par\noindent\textbf{Keywords:}\enspace\ignorespaces}{\par}
\makeatletter
\renewcommand{\@bibunitname}{\jobname-bu\the\@bibunitauxcnt}
\newcommand{\bdonbibnamespace}[1]{%
  \def\@extra@b@citeb{.#1}%
  \def\@extra@binfo{.#1}%
}
\newcommand{\bdonsupplementnumbering}{%
  \setcounter{section}{0}%
  \setcounter{subsection}{0}%
  \renewcommand{\thesection}{S\arabic{section}}%
  \renewcommand{\theHsection}{supp.\arabic{section}}%
  \crefalias{appendix}{section}%
  \crefalias{subappendix}{subsection}%
  \crefalias{subsubappendix}{subsubsection}%
}
\makeatother

\allowdisplaybreaks

\hypersetup{
  pdftitle={Barycentric DeepONet for Regression with Functional Predictors
    and Metric-Space-Valued Functional Responses},
  pdfauthor={Wenhao Yuan and Yin Xia},
  pdfsubject={V5 manuscript with revised simulations, applications and supplementary material},
  pdfkeywords={Frechet means, neural operators, trajectory dictionaries,
    Hadamard geometry, universal approximation}
}

\newcommand{\R}{\mathbb{R}}

\newcommand{\cD}{\mathcal{D}}
\newcommand{\cT}{\mathcal{T}}
\newcommand{\cK}{\mathcal{K}}
\newcommand{\cG}{\mathcal{G}}
\newcommand{\cR}{\mathcal{R}}
\newcommand{\cA}{\mathcal{A}}
\newcommand{\cL}{\mathcal{L}}

\newcommand{\Om}{\Omega}
\newcommand{\eps}{\varepsilon}
\newcommand{\bpi}{\bm{\pi}}
\newcommand{\bw}{\bm{w}}
\newcommand{\bv}{\bm{v}}
\newcommand{\bz}{\bm{z}}
\newcommand{\bh}{\bm{h}}
\newcommand{\bb}{\bm{b}}
\newcommand{\btau}{\bm{\tau}}

\newcommand{\simplex}{\Delta^{M-1}}
\newcommand{\dOm}{d_{\Om}}
\newcommand{\dinfty}{d_{\infty}}
\DeclareMathOperator*{\argmin}{arg\,min}
\DeclareMathOperator{\softmax}{softmax}
\DeclareMathOperator{\Bary}{Bar}

\DeclareMathOperator{\supp}{supp}

\theoremstyle{plain}
\newtheorem{theorem}{Theorem}[section]
\newtheorem{lemma}[theorem]{Lemma}
\newtheorem{proposition}[theorem]{Proposition}
\newtheorem{corollary}[theorem]{Corollary}
\newtheorem{assumption}[theorem]{Assumption}
\theoremstyle{definition}

\newtheorem{remark}[theorem]{Remark}
\newtheorem*{remark*}{Remark}

\crefname{assumption}{{A}ssumption}{{A}ssumptions}
\Crefname{assumption}{Assumption}{Assumptions}
\crefname{proposition}{{P}roposition}{{P}ropositions}
\Crefname{proposition}{Proposition}{Propositions}
\crefname{algorithm}{{A}lgorithm}{{A}lgorithms}
\Crefname{algorithm}{Algorithm}{Algorithms}
\algrenewcommand\algorithmicrequire{\textbf{Input:}}
\algrenewcommand\algorithmicensure{\textbf{Output:}}

\title{Barycentric DeepONet for Regression with Functional Predictors\\[2pt]
  and Metric-Space-Valued Functional Responses}
\author{Wenhao Yuan and Yin Xia}
\date{}
\makeatletter
\renewcommand{\maketitle}{%
  \begin{center}
    \fontfamily{lmr}\small
    {\large\fontseries{bx}\selectfont \@title}\\[6pt]
    \@author\\[2pt]
    {\footnotesize Department of Statistics and Data Science, Fudan University, Shanghai, China}
  \end{center}%
}
\makeatother

\newif\ifVfourreview
\Vfourreviewtrue
\DeclareRobustCommand{\VfourBlue}{\ifVfourreview\color{blue}\else\color{black}\fi}

\DeclareRobustCommand{\VfourDel}[1]{\ifVfourreview{\color{red}\sout{#1}\unskip}\space\fi}

\newcommand{\ThreeSimPageBreak}{\par}

\newif\ifVfourSuppBib
\newcommand{\VfourReferenceColor}[1]{\color{black}}
\NewDocumentCommand{\VfourTrackedBibItem}{o m}{%
  \IfNoValueTF{#1}{\VfourBibItem{#2}}{\VfourBibItem[#1]{#2}}%
  \VfourReferenceColor{#2}}
\AtBeginEnvironment{thebibliography}{%
  \let\VfourBibItem\bibitem
  \let\bibitem\VfourTrackedBibItem}
\space%
\begin{document}
\bdonbibnamespace{main}
\bibunit[plainnat]
\maketitle

\begin{abstract}

Structured, non-Euclidean data arise throughout scientific
modeling and data analysis, with observations taking the
form of probability distributions, networks, or symmetric
positive-definite matrices.
When these objects vary over time or space, the aim is to predict
their trajectories from functional predictors {while respecting the geometry of the response space}.
We introduce Barycentric DeepONet (BDON) for regression with
functional predictors and metric-space-valued functional responses.
In BDON, Two neural networks encode the predictor function and query location separately, and products of their features are used to compute weights over a shared dictionary of complete response trajectories.
At each query, the predicted response is the weighted Fr\'echet mean
of the dictionary values at that location, so it belongs to the
response space without post-hoc projection.
For different response spaces, the network structure for learning
weights can remain the same, while the Fr\'echet mean is computed
using the distance defined on each space.
Under suitable conditions, we establish continuity of
the predicted trajectories and uniform universal
approximation of continuous regression operators.
For a fixed dictionary, we bound the uniform and integrated squared errors
of suitable BDON predictors using the maximum distance from a target
response trajectory to its nearest dictionary trajectory.
As dictionaries of independently sampled trajectories grow, the proposed
BDON can achieve arbitrarily small approximation errors almost surely,
with rates under additional coverage conditions.
In simulations with distribution-valued response fields and trajectories of positive-definite covariance matrices,
BDON achieves lower mean prediction errors than query-concatenated
end-to-end metric regression (E2M) with shared dictionaries and decoders.
This advantage over E2M is also observed when forecasting
aerosol size distributions from recent station measurements and predicting
local output-voltage covariances from applied voltage waveforms.

\end{abstract}

\begin{keywords}
Fr\'echet means, neural operators,
trajectory dictionaries, Hadamard geometry,
universal approximation
\end{keywords}

\section{Introduction}
\label{sec:introduction}

\begin{figure}[!t]
    \centering
    \includegraphics[width=\linewidth]{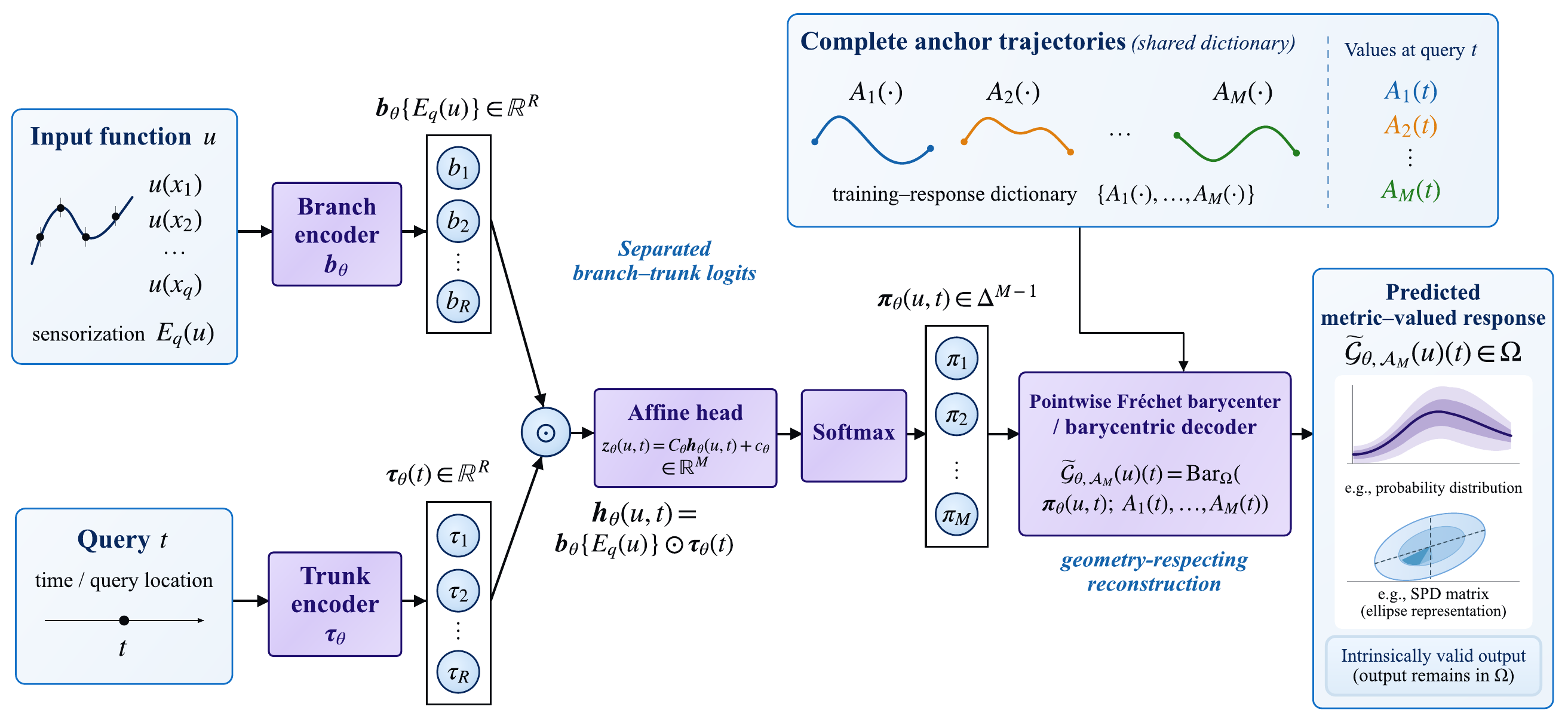}
\caption{Architecture of Barycentric DeepONet.
Branch and trunk features interact through a coordinatewise
product, an affine map, and softmax to generate $M$ reconstruction
weights. At each query $t$, the decoder evaluates the shared
response-trajectory anchors $A_1,\ldots,A_M$ and reconstructs
the response as their weighted Fr\'echet barycenter.}
    \label{fig:bdon-architecture}
\end{figure}

Regression with non-Euclidean responses arises in applications ranging
from population studies to neuroimaging
\citetext{\citealp{marron2014overview}{; \citealp{petersen2019frechet}}}.
Examples include probability distributions describing population
heterogeneity \citep{petersen2022modeling}
and symmetric positive-definite (SPD) matrices characterizing tissue
structure \citep{dryden2009non}.
Other examples include networks \citep{zhou2022network},
phylogenetic trees \citep{nye2017principal},
and shapes \citep{dryden2016shape}.
These responses are naturally modeled as random objects in a metric space.
Even when numerical coordinates are available, standard vector
operations and Euclidean distances do not necessarily respect
the geometry of the response space.
Regression methods for these data therefore need to measure
prediction error using an appropriate metric and construct predictions
within the response space \citep{petersen2019frechet}.

When these objects are observed over time or space, they form
response trajectories whose variation may depend on functional predictors.
We formulate this regression problem through an operator
of the form
\[
    \cG:\cK\longrightarrow C(\cT;\Om),
\]
where $\cK$ is a class of functional predictors, $\cT$ is the
time or spatial query domain, and $(\Om,\dOm)$ describes the response
objects and their geometry. The space $C(\cT;\Om)$ consists of continuous
metric-space-valued response trajectories, so $\cG$ maps each predictor
function to an entire response trajectory.

To address this regression problem, we propose \emph{Barycentric DeepONet}
(BDON), which predicts responses using a shared dictionary of complete
response trajectories. For a given functional predictor and query
location, BDON assigns a weight to each dictionary trajectory and
combines the trajectory values at that location. The weights are
learned using two neural networks: the branch network extracts features
from observations of the predictor function, while the trunk network
extracts features from the query location, such as the prediction time.
Their combined features produce nonnegative weights that sum to one.
With these weights, the predicted response is the weighted Fr\'echet mean, also called a barycenter,
of the dictionary values, that is, the response object minimizing the
weighted sum of squared distances to them. This minimization is carried
out within the response space, so the prediction belongs to that space.
Different response spaces use their own distance in the minimization,
while the network structure for learning weights stays the same.
\Cref{fig:bdon-architecture} illustrates the proposed architecture.

\FloatBarrier

\subsection{Related Work}
\label{sec:related-work}

This function-to-function regression viewpoint connects our
problem to operator learning, which learns mappings between input and
response functions from paired observations
\citep[Section~2]{subedi2026operator}.
Classical operator approximation theory provides a foundation
for learning nonlinear mappings between function spaces.
Under suitable compactness and continuity assumptions, nonlinear
operators can be approximated through finitely many evaluations
of the input function and separable expansions in the query
variable \citep{chen1995universal}.
Building on this result, the deep operator network (DeepONet) uses a branch network to encode
input-function observations and a trunk network to encode query
locations, reconstructing the response through an inner product
of their outputs \citep{lu2021learning}.
Fourier neural operators and related architectures learn mappings
between function spaces through spectral representations or
learnable integral layers
\citep{li2021fourier,kovachki2023neural}.
The Neural Operator on Riemannian Manifolds (NORM)  extends operator learning to functions defined on
non-Euclidean domains, including Riemannian manifolds
\citep{chen2024learning}.
These architectures provide flexible representations of
nonlinear operators, but their standard output reconstruction
relies on vector-space operations and does not automatically
preserve constraints such as probability normalization or
positive definiteness.
Such constraints can be enforced through output parameterizations
or projections tailored to the response geometry.
To extend this operator formulation to responses for which standard linear reconstruction does not guarantee valid outputs, we keep
DeepONet's separate input and query encodings and construct
predictions directly in the response space.

Fr\'echet regression provides a way to define predictions directly
in the response space.
It generalizes conditional mean regression by defining the
predictor as a minimizer of conditional expected squared
metric distance \citep{petersen2019frechet}.
Extensions of this formulation allow object-valued predictors
in object-on-object regression
\citep{bhattacharjee2025nonlinear} and responses indexed
by time or another domain in dynamic Fr\'echet regression
\citep{adhikari2026dynamic}.
For time-indexed predictors and responses, concurrent object
regression (CORE) relates the two objects at each time through the
conditional Fr\'echet mean of \(Y(t)\) given \(X(t)\)
\citep{bhattacharjee2022concurrent}.
Neural approaches provide flexible ways to estimate the regression
relationship. To address the curse of dimensionality in Fr\'echet regression
with high-dimensional predictors, \citet{iao2025deep} combine
deep neural networks with low-dimensional representations
of the responses and local Fr\'echet reconstruction.
Neural feature learning can also be combined with a global
Fr\'echet regression output layer, as in the deep Fr\'echet neural network
(DFNN), which is trained end to end by minimizing a Fr\'echet risk
\citep{kim2025dfnn}.
A weighted-mean construction is used in end-to-end metric regression
(E2M), which considers regression with finite-dimensional predictors
and metric-space-valued responses. It learns simplex-valued weights over
training responses and predicts through their weighted Fr\'echet mean
\citep{zhou2026end}.
BDON extends this weighting approach to regression with functional
predictors and metric-space-valued functional responses.
Its weights depend on both the input function and query location,
and its dictionary consists of complete response trajectories.

BDON's weighted Fr\'echet means also connect it to geometric
deep learning, where
data geometry informs neural representations and operations on
non-Euclidean domains such as graphs and manifolds
\citep{bronstein2017geometric}.
For example, ManifoldNet uses weighted Fr\'echet means to
construct convolution operations on manifolds
\citep{chakraborty2020manifoldnet}.
Barycenter maps also allow predictions to be reconstructed directly
in a metric space. Using such maps,
\citet{kratsios2023approximation} develop approximation frameworks
based on finitely supported probability measures
under suitable geometric assumptions.
For operators on discrete-time paths, geometric hypertransformers
combine geometric decoding with hypernetworks
\citep{acciaio2024designing}.
These approximation results allow reconstruction points to be chosen
for a prescribed accuracy, but do not directly quantify error for a fixed
dictionary of complete response trajectories. For BDON, we derive lower
bounds from the responses this dictionary can produce and upper bounds
for suitable predictors based on the maximum distance from a target response
trajectory to its nearest dictionary trajectory.

Table~\ref{tab:related-work-comparison} summarizes these
comparisons for the frameworks in their original formulations. It
highlights how BDON combines operator learning, structure-preserving
decoding, and approximation guarantees based on trajectory-dictionary
coverage.

\ifVfourreview\enlargethispage{\baselineskip}\fi
\begin{table}[!htbp]
\centering
{%
\footnotesize
\setlength{\tabcolsep}{3pt}
\renewcommand{\arraystretch}{1.35}
\begin{tabularx}{\linewidth}{@{}>{\raggedright\arraybackslash}p{3.0cm}*{6}{>{\centering\arraybackslash}X}@{}}
\toprule
Method & Neural network & Operator learning & Non-Euclidean structure preservation & Continuous-query evaluation & UAT & Trajectory-dictionary coverage \\
\midrule
Fr\'echet regression \citep{petersen2019frechet}
& $\times$ & $\times$ & $\checkmark$ & $\times$ & $\times$ & $\times$ \\
Deep Fr\'echet regression \citep{iao2025deep}
& $\checkmark$ & $\times$ & $\checkmark$ & $\times$ & $\times$ & $\times$ \\
E2M \citep{zhou2026end}
& $\checkmark$ & $\times$ & $\checkmark$ & $\times$ & $\checkmark$ & $\times$ \\
DeepONet \citep{lu2021learning}
& $\checkmark$ & $\checkmark$ & $\times$ & $\checkmark$ & $\checkmark$ & $\times$ \\
\textbf{BDON (ours)}
& $\checkmark$ & $\checkmark$ & $\checkmark$ & $\checkmark$\footnotemark & $\checkmark$ & $\checkmark$ \\
\bottomrule
\end{tabularx}
\caption{Comparison of model constructions and theoretical guarantees.}
\label{tab:related-work-comparison}
}
\end{table}
\footnotetext[\value{footnote}]{{Continuous-query} evaluation {by BDON} requires the {dictionary}
trajectories to be evaluable at {each} requested {query.}}
\FloatBarrier

\subsection{Our Contributions}
\label{sec:contributions}

Methodologically, we develop BDON for regression with functional
predictors and continuous metric-space-valued functional responses.
It combines separate input and query encodings with
a shared trajectory dictionary and pointwise barycentric
reconstruction, producing predictions within the response
space. When the barycenter computation is differentiable, its derivatives enable end-to-end training of BDON using the response-metric loss.

Theoretically, we establish well-posedness and universal approximation
under Hadamard geometry and approximation conditions on the branch
and trunk networks.
For any continuous target regression operator on a compact class of
functional predictors,
we construct a barycentric approximation with arbitrarily
small error, uniformly over inputs and query locations, using
finitely many sensors, a finite trajectory dictionary,
and finite-sized networks.
For a fixed trajectory dictionary, we construct predictors with
upper bounds on their uniform and integrated squared errors based on
trajectory fill distance. Pointwise barycentric-hull distances provide
lower bounds. For dictionaries formed by response trajectories sampled
independently from a common distribution with full support on the target
trajectory range, we provide probability bounds for coverage. We show
that a sequence of suitably chosen BDON predictors has both errors
tending to zero almost surely and derive rates under quantitative coverage
conditions. We also separate reconstruction, weight approximation, and
numerical decoding errors.

Empirically, we evaluate BDON on distribution-valued fields
and positive-definite covariance trajectories in simulations and
real-data applications. In the moving-source diffusion and rotating-frame
covariance experiments, BDON achieves lower mean prediction errors than
query-concatenated E2M with the same trajectory dictionaries and decoders.
For aerosol forecasts {based on} {three hours of} {observations,} {direct
quantile DeepONet} {attains} {the smallest mean squared Wasserstein error,}
{with} {BDON} {close behind. BDON also} {has lower error than E2M at all six
forecast horizons and} {preserves quantile order without projection.}
{In the circuit} {application,} {BDON} {has} {the lowest overall covariance}
{prediction} {error} {among the compared methods} {on} {independently recorded}
{excitations.}

\subsection{Organization of the Paper}
\label{sec:organization}

\Cref{sec:method} presents the method, and
\cref{sec:theory} develops the theoretical results.
\Cref{sec:threegeom-sim} compares predictions of distribution fields and covariance trajectories. \Cref{sec:v4-applications} applies them to aerosol size distributions and circuit covariances. We discuss the results in \cref{sec:conclusion}.
Proofs are given in Appendix~\ref{app:proofs}.
The supplementary material contains implementation details,
additional results, and numerical diagnostics.

\section{Methodology}
\label{sec:method}
\label{sec:problem}

Recall that our aim is to predict a metric-space-valued response trajectory
from a functional predictor. For example, in a heating system subject to random
fluctuations, the predictor is the entire heating-power curve $u$, and the
response is a trajectory of temperature distributions. The variable $x$
indexes the predictor: $u(x)$ is the heating power at time $x$.
The query $t$ specifies the time at which a temperature distribution
is requested. The input sampling times and query times need not coincide.

More generally, let $\cD\subset\R^{d_x}$ and $\cT\subset\R^{d_t}$ be
compact input and query domains. Here $d_x$ and $d_t$ are the coordinate
dimensions of $x$ and $t$, and each input value $u(x)\in\R^{d_u}$ has
$d_u$ components. For the scalar input curve and time queries above,
$d_x=d_t=d_u=1$.
$C(A;B)$ denotes the space of continuous functions from $A$ to $B$.

Our goal is to learn the regression operator that maps a functional
predictor $u\in\cK\subset C(\cD;\R^{d_u})$ to its target response trajectory,
where $\cK$ is the class of predictor functions under consideration:
\begin{equation}
    \cG:\cK\longrightarrow C(\cT;\Om),
    \qquad
    u\longmapsto\{\cG(u)(t):t\in\cT\},
    \label{eq:target-operator}
\end{equation}
where $(\Om,\dOm)$ is the response metric space. Here $\cG(u)$ is the
target response trajectory for predictor $u$,
and $\cG(u)(t)$ is its value at query $t$.

For a random functional predictor $U$ and response trajectory $Y$,
the regression target is the conditional Fr\'echet mean
\citep{petersen2019frechet},
\[
 \cG(u)(t)=\argmin_{z\in\Om}
       \mathbb E\{\dOm^2(Y(t),z)\mid U=u\},
\]
whenever this minimizer exists and is unique. An observed response
$Y(t)$ need not equal this conditional mean. For deterministic
input--response relations, as in our simulations, $Y(t)=\cG(U)(t)$
before numerical approximation. For example, in \cref{sec:threegeom-laws}, a random source
produces a distribution of states. Although the states are random, their
distribution is fixed for a given input and query and serves as the response object.

To compare two response trajectories,
we take their largest pointwise distance, giving the supremum metric
\begin{equation}
    \dinfty(v_1,v_2)
    :=\sup_{t\in\cT}\dOm\{v_1(t),v_2(t)\}.
    \label{eq:sup-metric}
\end{equation}
The formulation covers, for example, distributional, positive-definite,
tree-valued, and network-valued responses observed across a continuum of
queries.

\subsection{Separated branch--trunk networks for weight prediction}
\label{sec:weight-network}

To predict $\cG(u)(t)$, BDON computes weights for the dictionary
trajectories using both the input function $u$ and the query location $t$.
The branch network receives sampled values of $u$, while the trunk network
receives $t$. Choose $q$ sensor locations
$x_1,\ldots,x_q\in\cD$. Stacking the $d_u$ components observed at each
location gives the input vector $E_q(u)$:
\begin{equation}
    E_q(u)=\bigl(u(x_1),\ldots,u(x_q)\bigr)\in\R^{q d_u}.
    \label{eq:sensor-encoder}
\end{equation}
The branch and trunk encoders are two feedforward neural networks.
Their numbers of layers, layer widths, and activation functions are
specified before training. Let $R$ denote the number of features
produced by each encoder.

The symbol $\theta$ denotes the weights and biases in these two networks
and the output layer. The joint training updates for these parameters will be described in
\cref{sec:estimation}.
The functions $\bb_\theta$ and $\btau_\theta$ are computed by the branch
and trunk networks with these parameters. Each encoder uses
its own subset of $\theta$, so the common subscript does not imply
shared weights. The branch encoder $\bb_\theta$ maps the sampled input
vector $E_q(u)$ to $R$ input features, while the trunk encoder
$\btau_\theta$ maps the query $t$ to $R$ query features:
\begin{equation*}
    \bb_\theta\{E_q(u)\}\in\R^R,
    \qquad
    \btau_\theta(t)\in\R^R.
\end{equation*}
Componentwise multiplication, denoted by $\odot$, combines the encoder
outputs into the joint feature vector $\bh_\theta(u,t)$:
\begin{equation*}
    \bh_\theta(u,t)
    =\bb_\theta\{E_q(u)\}\odot\btau_\theta(t)\in\R^R.
\end{equation*}
For a dictionary of $M$ response trajectories, the decoder requires one
nonnegative weight per trajectory, with the weights summing to one. Write
$\bw=(w_1,\ldots,w_M)$ for a generic weight vector, and let
$\simplex$ denote the closed probability simplex
\[
    \simplex
    :=\left\{\bw\in[0,1]^M:
    \sum_{m=1}^{M}w_m=1\right\}.
\]
To compute these weights, the joint features $\bh_\theta(u,t)$
first pass through an affine output layer with weight matrix
$C_\theta\in\R^{M\times R}$ and bias vector $c_\theta\in\R^M$.
This produces a score vector $\bz_\theta(u,t)$,
with one score for each dictionary trajectory.
Softmax then converts these scores into the reconstruction weight vector
$\bw=\bpi_\theta(u,t)$, with positive entries that sum to one:
\begin{align}
    \bz_\theta(u,t)
    &=C_\theta\bh_\theta(u,t)+c_\theta\in\R^M,
    \qquad C_\theta\in\R^{M\times R},
    \label{eq:logits}\\
    \bpi_\theta(u,t)
    &=\softmax\{\bz_\theta(u,t)\}\in\simplex.
    \label{eq:softmax}
\end{align}
The softmax transformation is defined by
$\{\softmax(\bz)\}_m=\exp(z_m)/\sum_{j=1}^{M}\exp(z_j)$ for
$m=1,\ldots,M$. The component $\pi_{\theta,m}(u,t)$ is the weight
assigned to dictionary trajectory $m$ when predicting for input $u$
at query $t$.

The scores before softmax are called logits.
The logit for dictionary trajectory $m$ is
\begin{equation}
    z_{\theta,m}(u,t)
    =c_{\theta,m}+\sum_{r=1}^{R}C_{\theta,mr}
      b_{\theta,r}\{E_q(u)\}\tau_{\theta,r}(t).
    \label{eq:coordinate-logit}
\end{equation}
Here $r$ indexes feature coordinates and $m$ indexes dictionary
trajectories. The functions $b_{\theta,r}$ and $\tau_{\theta,r}$ give
the $r$th components of the two encoders, while $C_{\theta,mr}$ is the
$(m,r)$th entry of $C_\theta$ and $c_{\theta,m}$ is the $m$th entry
of $c_\theta$.
Each logit is an affine combination of the same $R$ separable products
of input-function and query features, with anchor-specific coefficients
and biases.

For comparison, after sensorization, a direct pointwise adaptation of E2M
\citep{zhou2026end} can be written as
$\bpi^{\mathrm{cat}}_\vartheta(u,t)
=\softmax\!\left[g_\vartheta\bigl\{E_q(u),t\bigr\}\right]$,
where $g_\vartheta$ is a neural network with parameter vector $\vartheta$
that maps the concatenated vector $(E_q(u),t)$ to $M$ logits.
The superscript $\mathrm{cat}$ indicates concatenation. BDON instead encodes
the input observations and query coordinates separately and specifies their interaction through the shared
separable factors in \cref{eq:coordinate-logit}.
This distinction parallels that between DeepONet and a
query-conditioned multilayer perceptron (MLP). It provides an operator-oriented inductive
bias and allows each input encoding to be reused across queries.

\begin{remark}[Choosing the branch network and the trunk network]
\label{rem:modular-encoders}
{Both the branch and trunk encoders can be chosen to suit
their respective inputs, following the modular design of DeepONet
\citep{lu2021learning}.}
The branch can use a convolutional neural network (CNN)
for grid data or a graph neural network for
measurements on a graph, while retaining $R$ output features.
The trunk can likewise use a fully connected or residual
network to encode the query coordinates and produce $R$ query features.
\Cref{thm:uat} applies to the feedforward networks in
Assumption~\ref{ass:main} (A5).
For other encoders, the ability to approximate continuous
input--query score functions uniformly to arbitrary accuracy must be
established separately.
\end{remark}

\subsection{Pointwise Fr\'echet-barycentric reconstruction}
\label{sec:decoder}
We now use the weights from \cref{sec:weight-network} to combine
responses from the dictionary at each query.
Weighted Fr\'echet means provide an averaging operation based on
distances between response objects \citep{petersen2019frechet}.
We apply this operation pointwise: at each query $t$, we combine
dictionary values evaluated at that same $t$.

Let
\begin{equation*}
    \cA_M=\{A_1,\ldots,A_M\},
    \qquad A_m\in C(\cT;\Om),
\end{equation*}
be a dictionary of $M$ continuous response trajectories.
Each $A_m$ is called an anchor and serves as a reference trajectory:
$A_m$ denotes the whole trajectory, whereas $A_m(t)\in\Om$ is
its response value at query $t$.
For a weight vector $\bw\in\simplex$ and response objects
$a_1,\ldots,a_M\in\Om$, define their weighted Fr\'echet mean,
also called a barycenter, by
\begin{equation}
    \Bary_{\Om}(\bw;a_1,\ldots,a_M)
    :=\argmin_{\omega\in\Om}
      \sum_{m=1}^{M}w_m\dOm^2(\omega,a_m).
    \label{eq:frechet-bar}
\end{equation}
Here, $\omega$ is a candidate response object, and $w_m$ is the
$m$th component of the weight vector $\bw$, assigned to $a_m$.

For BDON prediction, $w_m=\pi_{\theta,m}(u,t)$ is the $m$th
reconstruction weight produced by softmax in \eqref{eq:softmax}
for input $u$ and query $t$.
The objective sums the squared distances $\dOm^2(\omega,a_m)$
with these weights; $\argmin$ denotes the response object, or set
of objects, that minimizes this sum with the weights held fixed.
When the minimizer is unique, the BDON prediction is obtained
by using the network weights $\bw=\bpi_\theta(u,t)$ and the
dictionary values $a_m=A_m(t)$:
\begin{equation}
    \widetilde{\cG}_{\theta,\cA_M}(u)(t)
    =\Bary_{\Om}
      \bigl(\bpi_\theta(u,t);A_1(t),\ldots,A_M(t)\bigr).
    \label{eq:full-model}
\end{equation}
Here, $\widetilde{\cG}_{\theta,\cA_M}$ denotes the BDON predictor
with network parameters $\theta$ and dictionary $\cA_M$.
For a functional predictor $u$, $\widetilde{\cG}_{\theta,\cA_M}(u)$
is the predicted response trajectory, and
$\widetilde{\cG}_{\theta,\cA_M}(u)(t)$ is its value at query $t$.
The tilde indicates that the prediction uses the exact minimizer
in \eqref{eq:frechet-bar}.
Under the Hadamard assumption on $(\Om,\dOm)$ in
Assumption~\ref{ass:main}(A3), the minimizer exists uniquely and
depends continuously on the weights and anchor values.
For other geometries, existence and continuity must be established
separately; if the minimizer is nonunique, a continuous selection
is required.

The network combines real-valued features in
\cref{eq:coordinate-logit}, while the reconstruction in
\cref{eq:full-model} minimizes weighted squared distances within $\Om$.
Every exact prediction therefore belongs to the response space.
If $\Om=\R^p$ equipped with the Euclidean metric, where $p$ is the
number of components in each response vector, then
\begin{equation*}
    \Bary_{\R^p}(\bw;a_1,\ldots,a_M)=\sum_{m=1}^{M}w_m a_m,
\end{equation*}
so the decoder reduces to the usual weighted average of the
response vectors.
For one-dimensional distributions with finite second moments under
the 2-Wasserstein metric, let $Q_m(\alpha,t)$ be the quantile function
of anchor $A_m(t)$ at probability level $\alpha\in(0,1)$.
The BDON prediction has quantile function
$\sum_{m=1}^M\pi_{\theta,m}(u,t)Q_m(\alpha,t)$, which defines a valid
distribution. This explicit weighted average is the decoder used in
the moving-source and aerosol studies.

To compute the prediction in \cref{eq:full-model}, we need the
anchor values $A_1(t),\ldots,A_M(t)$. One option is to select $M$
training inputs and construct one continuous anchor trajectory
$A_m$ from the responses observed for each selected input.
For example, when responses are measured only at discrete times,
interpolation within $\Om$ can provide
values between observations.
The same dictionary is shared across inputs and query locations,
with each trajectory evaluated at the requested location.
During training, the dictionary and the rule used to construct it
are held fixed, and only the network parameters $\theta$ are estimated.

\subsection{Loss function and network training}
\label{sec:estimation}

To fit BDON to observed data, we estimate the network parameters
$\theta$ using a loss based on squared distances between predicted and
observed responses in the response metric $\dOm$.
Suppose that we observe $n$ input functions $u_1,\ldots,u_n$ and
their responses on a common grid of $L$ query locations
$\{t_\ell\}_{\ell=1}^{L}\subseteq\cT$.
The training set $\cD_{\mathrm{train}}$ is
\[
    \cD_{\mathrm{train}}=\bigl\{(u_i,t_\ell,Y_{i\ell}):
    i=1,\ldots,n,\ \ell=1,\ldots,L\bigr\},
    \qquad Y_{i\ell}\in\Om.
\]
Here, $i$ indexes input functions, $\ell$ indexes query locations,
and $Y_{i\ell}$ is the observed response for input $u_i$ at $t_\ell$;
it need not equal the regression target $\cG(u_i)(t_\ell)$.

Let $A_m$ be the dictionary trajectory constructed from the
observed responses $Y_{i_m,1},\ldots,Y_{i_m,L}$ associated with
training input $u_{i_m}$, where $i_m$ is the selected
training-sample index. For example, interpolating these observations gives
$A_m(t_\ell)=Y_{i_m,\ell}$ on the observed grid and defines $A_m(t)$
at other query locations.
With the resulting trajectory dictionary $\cA_M$ held fixed, we estimate
the network parameters $\theta$ by minimizing
the regularized empirical loss $\widehat{\cL}$,
\begin{equation}
    \widehat{\cL}(\theta,\cA_M)
    =\frac{1}{nL}
      \sum_{i=1}^{n}\sum_{\ell=1}^{L}
      \dOm^2\!\left(
        \widetilde{\cG}_{\theta,\cA_M}(u_i)(t_\ell),
        Y_{i\ell}
      \right)
      +\lambda\,\mathcal R(\theta,\cA_M).
    \label{eq:empirical-loss}
\end{equation}
The data-fitting term averages the squared distances between
predicted and observed responses over all $nL$ input--query pairs.
When responses are observed only at a subset of the query
locations, we average the data-fitting term over the observed input--query
pairs. In the circuit study, for example, most
training waveforms supply covariance matrices for three lags at a single
center (\cref{sec:circuit-real}).
The optional regularizer $\mathcal R$ is a penalty that can control
the size of the network parameters or the entropy of the
reconstruction weights, which measures how spread out these weights are.
The coefficient $\lambda$ controls the contribution of the
regularizer to the loss. For example, if $\mathcal R$ is the average Shannon
entropy of the reconstruction weights, with
$H(\bw)=-\sum_{m=1}^{M}w_m\log w_m$, then $\lambda>0$
encourages more concentrated weights, whereas $\lambda<0$
encourages more diffuse weights.
Setting $\lambda=0$ gives the unregularized objective.

Equation \eqref{eq:empirical-loss} uses the exact barycentric prediction.
When an explicit formula is available, as in the Euclidean and
one-dimensional Wasserstein examples above, we evaluate the barycenter
directly. Otherwise, a numerical solver approximates the minimizer in
\eqref{eq:frechet-bar}, and its output replaces the exact prediction
in the loss, using the same weights $\bpi_\theta(u,t)$ and anchor values
$A_m(t)$.

To update $\theta$, we need the derivatives of this loss with
respect to the network weights and biases. A change in $\theta$
alters the reconstruction weights, which in turn affect the
computed barycenter and the loss. We therefore use a differentiable
barycenter computation: its derivatives with respect to the
reconstruction weights allow backpropagation to compute the loss
gradients with respect to $\theta$. These gradients are used to
update the branch network, trunk network, and affine output layer
jointly, with the trajectory dictionary held fixed.
Differentiability depends on the response geometry and the chosen
computation; existence and continuity of the barycenter alone do not
ensure it. The distribution and covariance experiments
in \cref{sec:threegeom-laws,sec:threegeom-spd} use the explicit
barycenter formulas in Equations~\eqref{eq:threegeom-quantile}
and~\eqref{eq:threegeom-spd}, respectively.

\Cref{alg:bdon-training} summarizes the training procedure
and the computation of the fitted predictor BDON.
Each update uses a subset of training input functions and a subset of query
locations to compute the loss and update $\theta$.
The branch encoding is computed once per input and reused across
queries, while the trunk encoding and anchor values are computed
once per query and reused across inputs in the batch.
Let $\cD_{\mathrm{val}}=\{(u_i^{\mathrm{val}},t_\ell^{\mathrm{val}},Y_{i\ell}^{\mathrm{val}})\}$
denote a separate validation set of observed triples. The superscript $\mathrm{val}$
identifies its input functions, query locations and response observations.
At scheduled checks, we save the current parameters and their mean
squared response-metric error on $\cD_{\mathrm{val}}$. The final
predictor uses the saved parameters with the smallest validation error.
The simulation schedules and candidate models are given in
\cref{sec:supp-sim-training}. For the aerosol forecasts, we use the 2022 observations
for model selection and the 2023 observations for testing. In the circuit
study, we use separate groups of excitation waveforms for validation
and testing (\cref{sec:supp-application-fits}).

\begin{algorithm}[!htbp]
\caption{BDON training and prediction}
\label{alg:bdon-training}
\small
\begin{algorithmic}[1]
\Require Training data $\cD_{\mathrm{train}}$,
validation data $\cD_{\mathrm{val}}$,
sensors $x_1,\ldots,x_q$, fixed trajectory dictionary $\cA_M$, $\lambda$,
and stopping and validation settings from
\cref{sec:supp-sim-training}.
\Ensure Fitted BDON predictor.

\State Initialize $\theta$ and compute $E_q(u_i)$ from \eqref{eq:sensor-encoder}.

\While{the prescribed stopping rule is not met}
    \State Sample nonempty input and query batches $\mathcal B$ and $\mathcal I$
    from $\{1,\ldots,n\}$ and $\{1,\ldots,L\}$, using the batch settings in
    \cref{sec:supp-sim-training} for the simulations.
    \State Compute $\bb_\theta\{E_q(u_i)\}$ for $i\in\mathcal B$.
    \State Compute $\btau_\theta(t_\ell)$ and retrieve $A_1(t_\ell),\ldots,A_M(t_\ell)$ for $\ell\in\mathcal I$.

    \For{$(i,\ell)\in\mathcal B\times\mathcal I$}
        \State Compute weights $\bpi_\theta(u_i,t_\ell)$ from \eqref{eq:softmax}.
        \State Compute the predicted response from \eqref{eq:frechet-bar} using these weights and the anchors at $t_\ell$.
    \EndFor

    \State Compute the batch loss over the observed pairs in
$\mathcal B\times\mathcal I$ as in~\eqref{eq:empirical-loss}.
    \State Update $\theta$ using the loss gradient.
    \State At validation checks, save $\theta$ and its validation error on $\cD_{\mathrm{val}}$.
\EndWhile

\State Select the saved $\theta$ with the lowest validation error.
\State For a new $(u,t)$, compute weights $\bpi_\theta(u,t)$ using the selected $\theta$.
\State Predict from \eqref{eq:frechet-bar} using these weights and the anchors at $t$.
\end{algorithmic}
\end{algorithm}

\FloatBarrier

\Needspace{6\baselineskip}
\section{Theoretical Results}
\label{sec:theory}

We study whether BDON with exact barycentric decoding can approximate
a continuous regression mapping from functional predictors to
metric-space-valued response trajectories, with arbitrarily small
prediction error over all inputs and query locations.
We first show that the decoder produces a unique, continuous response
trajectory. We then prove universal approximation and examine how the choice
and size of the dictionary affect approximation accuracy.
Finally, a separate error bound accounts for
approximating the weights and evaluating the barycenter numerically.

\Needspace{6\baselineskip}
\subsection{Existence, uniqueness, and continuity of barycentric predictions}
\label{sec:theory-setting}

The prediction in \cref{eq:full-model} is defined by a minimization
problem. We first verify that the solution is unique and varies
continuously with the weights and anchor values, so that the predicted
response trajectory is continuous.
These properties hold when $(\Om,\dOm)$ is a Hadamard space. The following proposition
states the resulting continuity of the prediction.

\begin{proposition}
\label{prop:wellposed}
Suppose $(\Om,\dOm)$ is Hadamard,
$A_m\in C(\cT;\Om)$ for $m=1,\ldots,M$, and
$\bpi:\cK\times\cT\to\simplex$ is continuous. Then
\begin{equation*}
    (u,t)\longmapsto
    \Bary_{\Om}\bigl(\bpi(u,t);A_1(t),\ldots,A_M(t)\bigr)
\end{equation*}
is single-valued and continuous. In particular, the prediction in
\cref{eq:full-model} belongs to $C(\cT;\Om)$ for every $u\in\cK$.
\end{proposition}

Thus, continuous weights and anchor trajectories give a continuous
prediction as the input and query location vary.
This continuity also holds when some weights are zero.
The proof is given in \cref{app:wellposed-barycentric-decoder}.

To control approximation error, we need to bound the distance
from a barycenter to a target response. In a Hadamard space, the variance
inequality \citep{sturm2003probability} provides such a bound. Specifically, if
$b=\Bary_{\Om}(\bw;a_1,\ldots,a_M)$, then for every $y\in\Om$,

\begin{equation*}
    \sum_{m=1}^{M}w_m\dOm^2(y,a_m)
    \geq
    \sum_{m=1}^{M}w_m\dOm^2(b,a_m)+\dOm^2(y,b).
\end{equation*}

Here, $y$ is any response object in $\Om$, and taking $y=\cG(u)(t)$
makes $\dOm(y,b)$ the prediction error. The inequality ensures that if
the anchors receiving positive weight are close to $y$, their barycenter
is also close to $y$. We next study how a finite dictionary and finite
networks can make this error uniformly small over inputs and query locations.

\subsection{Universal approximation with exact barycentric decoding}
\label{sec:uat}

We first study $\widetilde{\cG}_{\theta,\cA_M}$, the predictor obtained
from the exact barycenter in \cref{eq:full-model}. This determines the
approximation accuracy attainable by the dictionary and network before
accounting for numerical error in computing the barycenter. For any
tolerance $\eps>0$, we seek finitely many sensors, a finite dictionary,
and a finite network such that the error between
$\widetilde{\cG}_{\theta,\cA_M}(u)(t)$ and $\cG(u)(t)$ is below $\eps$
for every input $u\in\cK$ and query location $t\in\cT$.
The following assumptions specify the input class, response space,
and networks for this uniform approximation result.

\begin{assumption}
\label{ass:main}
\leavevmode
\begin{enumerate}[label=(A\arabic*),leftmargin=*,beginpenalty=10000]
    \item $\cD\subset\R^{d_x}$ and $\cT\subset\R^{d_t}$ are nonempty and
    compact.
    \item $\cK\subset C(\cD;\R^{d_u})$ is nonempty and compact under the
    supremum norm.
    \item $(\Om,\dOm)$ is a Hadamard space.
    \item $\cG:\cK\to C(\cT;\Om)$ is continuous under the metric in
    \cref{eq:sup-metric}.
    \item The branch and trunk encoders are feedforward networks with bias
    terms and a continuous nonpolynomial activation function $\sigma:\R\to\R$.
    The number of units in each hidden layer and the number of output
    features $R$ may be any finite positive integers.
    We further assume that each encoder class admits constant
    output coordinates, including the constant $1$,
    and is closed under finite concatenation of subnetworks.
\end{enumerate}
\end{assumption}

\begin{remark*}
Conditions (A1)--(A2) provide compact domains and input classes.
The rectified linear unit (ReLU) and $\tanh$ satisfy the activation
condition in (A5). For the approximation result, the network widths
and $R$ may increase as the requested error $\eps$ decreases, while
each chosen network remains finite.

Condition (A3) ensures the barycentric properties in
\cref{sec:theory-setting}. Examples include Hilbert spaces, complete
$\R$-trees, SPD matrices with the affine-invariant metric, and
$\mathcal P_2(\R)$ with the Wasserstein metric through its quantile
representation in $L^2(0,1)$. For the power-half metric
$d_{1/2}(S,T)=2\|S^{1/2}-T^{1/2}\|_F$
\citep[Section 7, {E}quation (10)]{dryden2009non},
the bounded domain
$\Om_{\ell,L}=\{S=S^\top:\ell I\preceq S\preceq LI\}$,
$0<\ell\leq L<\infty$, is Hadamard because its square-root
representation is closed and convex. Its barycenter is
$(\sum_m w_m S_m^{1/2})^2$; see \cref{app:power-half}.

For stochastic responses, assume (A3) holds, $\Om$ is separable,
and the conditional laws $\mu_{u,t}=\mathcal L\{Y(t)\mid U=u\}$
have finite second moments and vary continuously on all of
$\cK\times\cT$ in $W_2$, the 2-Wasserstein metric induced by $\dOm$.
Then the conditional Fr\'echet mean introduced in \cref{sec:problem}
is unique \citep{sturm2003probability} and defines
a continuous map $\cG:\cK\to C(\cT;\Om)$, satisfying (A4);
see \cref{app:conditional-operator}.
\end{remark*}

\begin{theorem}[Universal approximation of metric-valued operators]
\label{thm:uat}
Under \cref{ass:main}, for every $\eps>0$ there exist finite integers
$q,R,M$, sensors $x_1,\ldots,x_q\in\cD$, network parameters $\theta$, and
anchor trajectories $A_1,\ldots,A_M\in C(\cT;\Om)$ such that the BDON in \cref{eq:full-model} satisfies
\begin{equation}
    \sup_{u\in\cK}\sup_{t\in\cT}
    \dOm\!\left(
      \widetilde{\cG}_{\theta,\cA_M}(u)(t),\cG(u)(t)
    \right)<\eps.
    \label{eq:uat-conclusion}
\end{equation}
Moreover, the existential construction may take every anchor trajectory to
be constant, $A_m(t)\equiv a_m$.
\end{theorem}

The proof uses compactness of the target response range to choose a
finite dictionary of constant anchor trajectories and continuous weights
whose barycenters approximate the target responses. A finite branch--trunk
network then approximates these weights through its softmax output,
using finitely many input observations and the query location. For the
fixed dictionary, a small weight error leads to a small change in the
barycenter, allowing the error of $\widetilde{\cG}_{\theta,\cA_M}$ to be kept below $\eps$.
The full proof is given in \cref{app:universal-approximation-theorem}.

\begin{remark*}[MLP fusion]
Replacing the product--affine fusion by an MLP
$g_\vartheta[\bb_\theta\{E_q(u)\},\btau_\theta(t)]$ retains
\cref{thm:uat} if the MLP has arbitrary finite width, an activation
satisfying (A5), and an affine output. It can approximate the original
fusion map uniformly on the compact encoder range, with width allowed
to depend on the desired accuracy; see \cref{app:fusion-extension}.
\end{remark*}

\Needspace{6\baselineskip}
\subsection{Dictionary coverage and approximation error}
\label{sec:dictionary-approximation}
\label{sec:anchor-corollaries}

\Cref{thm:uat} allows the dictionary and network to be chosen for a
prescribed accuracy. We now fix the trajectory dictionary and study
the uniform and integrated approximation errors of the exact
barycentric predictor $\widetilde{\cG}_{\theta,\cA_M}$.
The bounds relate approximation accuracy to dictionary coverage and
show how response trajectories can be chosen as anchors.

Let $\mathcal X=\cG(\cK)$ denote the response-trajectory range of the
target regression operator, and fix a finite dictionary
\[
    \cA_M=\{A_1,\ldots,A_M\}\subset C(\cT;\Om).
\]
Each $A_m$ is a complete trajectory, and $\cA_M$ is the collection
of these trajectory anchors. Fixing the dictionary means keeping
the same $M$ trajectories as the sensors and network vary and using
them for every input and query. Their values $A_m(t)$ may still vary
with $t$. At this stage, the anchors need not be target responses
of the form $\cG(u_m)$.
At each query $t\in\cT$, define
\[
    B_t(\bw)=\Bary_{\Om}\bigl(\bw;A_1(t),\ldots,A_M(t)\bigr),
    \qquad
    \mathcal H_M(t)=B_t(\simplex).
\]
The pointwise barycentric hull $\mathcal H_M(t)$ consists of all responses
obtained by varying the simplex weights at query $t$. Under
\cref{ass:main}, it is compact by continuity of the barycenter map and
compactness of the simplex.

For this fixed dictionary, define the infimum of the uniform
approximation error over the BDON class by
\begin{equation}
    e_M:=\inf_{q,R,x_{1:q},\theta}
    \sup_{u\in\cK,\ t\in\cT}
    \dOm\!\left(
        \widetilde{\cG}_{\theta,\cA_M}(u)(t),\cG(u)(t)
    \right).
    \label{eq:dense-dictionary-error}
\end{equation}
For fixed sensors, feature dimension, network size, and parameters,
the supremum in \eqref{eq:dense-dictionary-error} is the uniform error of
one BDON predictor. The quantity $e_M$ takes the infimum of these errors
over all positive integers $q,R$, sensor locations
$x_1,\ldots,x_q\in\cD$, finite branch and trunk networks from the classes in
Assumption~\ref{ass:main}(A5), and parameter values $\theta$,
while keeping $\cA_M$ fixed.
To relate $e_M$ to how closely the dictionary represents the target
trajectories, we define the fill distance
\begin{equation}
    h_M:=h(\cA_M;\mathcal X)
    :=\sup_{v\in\mathcal X}
      \min_{1\leq m\leq M}\dinfty(v,A_m).
    \label{eq:fill-distance}
\end{equation}
Thus, a small $h_M$ means that every target trajectory is close to
at least one anchor throughout the query domain. The nearest anchor
may differ between inputs, but each comparison uses one anchor over
the whole query domain. The next proposition shows how this coverage
controls the error achievable with a fixed dictionary.

\begin{proposition}
\label{prop:dictionary-bounds}
\label{prop:fixed-lower-bound}
\label{prop:coverage-transfer}
Under \cref{ass:main}, fix a finite continuous trajectory dictionary
$\cA_M$. For every $\eps>0$, there exist a finite sensor set,
finite-sized networks, and parameters $\theta$ such that
\[
 \sup_{u\in\cK,\ t\in\cT}
 \dOm\!\left(\widetilde{\cG}_{\theta,\cA_M}(u)(t),\cG(u)(t)\right)
 <h_M+\eps.
\]
The uniform error infimum for this dictionary satisfies
\begin{equation}
    \mathllap{
        \underbrace{
            \sup_{u\in\cK,\ t\in\cT}
            \operatorname{dist}\!\left(
                \cG(u)(t),\mathcal H_M(t)
            \right)
        }_{\text{dictionary limit}}
        \;\leq\;
    }
    e_M
    \mathrlap{
        \;\leq\;
        \underbrace{
            \vphantom{\sup_{u\in\cK,\ t\in\cT}} h_M
        }_{\mathclap{\text{coverage error}}}.
    }
    \label{eq:dictionary-approximation-bounds}
\end{equation}
\end{proposition}

The lower bound reflects a restriction imposed by the dictionary:
every exact prediction lies in $\mathcal H_M(t)$, so its error cannot
be smaller than the distance from the target to this set.
For the upper bound, $\eps$ is an additional tolerance that can be made
arbitrarily small by choosing suitable sensors and networks; $h_M$ remains
fixed by the dictionary. This coverage bound need not be sharp:
combining anchors can yield errors below $h_M$. The proof constructs continuous weights
on nearby anchor trajectories and approximates their regularized logits;
see \cref{app:dictionary-bounds}.

For the same fixed dictionary, we can also measure approximation error by
averaging squared distances over inputs and query locations.
Minimizing the squared error over the weights separately at each $(u,t)$
and then averaging gives a lower bound for the integrated error of any
BDON with this dictionary.
For the upper bound, the predictor supplied by \cref{prop:dictionary-bounds}
has integrated squared error no larger than the square of its uniform error.
\begin{proposition}
\label{prop:integrated-oracle}
Under \cref{ass:main}, fix a finite continuous trajectory
dictionary $\cA_M$. For a Borel probability measure $\nu$
on $\cK\times\cT$, define
\begin{equation}
\begin{aligned}
    c_M(u,t)
    &:=\operatorname{dist}^2\!\left(
        \cG(u)(t),\mathcal H_M(t)\right)=\min_{\bw\in\simplex}
      \dOm^2\!\left(\cG(u)(t),B_t(\bw)\right),\\
    \mathcal O_M(\nu)
    &:=\int_{\cK\times\cT}c_M(u,t)\,d\nu(u,t).
\end{aligned}
\label{eq:oracle-definition}
\end{equation}
The pointwise minimum is attained, and its value $c_M$
is continuous on $\cK\times\cT$.
For every $\eps>0$, there exist a finite sensor set,
finite-sized networks, and parameters $\theta$ such that
\[
 \mathcal O_M(\nu)
 \leq \int_{\cK\times\cT}
 \dOm^2\!\left(\widetilde{\cG}_{\theta,\cA_M}(u)(t),\cG(u)(t)\right)
 \,d\nu(u,t)
 <(h_M+\eps)^2
\]
simultaneously for every Borel probability measure $\nu$ on $\cK\times\cT$.
The lower bound holds for every BDON with this dictionary.
Moreover,
\begin{equation}
    0\leq\mathcal O_M(\nu)
    \;\leq\;
    \inf_{q,R,x_{1:q},\theta}
    \int_{\cK\times\cT}
    \dOm^2\!\left(
        \widetilde{\cG}_{\theta,\cA_M}(u)(t),\cG(u)(t)
    \right)\,d\nu(u,t)
    \;\leq e_M^2\;\leq h_M^2.
\label{eq:integrated-oracle-bounds}
\end{equation}
The infimum is over the same BDON class as in
\cref{eq:dense-dictionary-error}, with the dictionary fixed.
\end{proposition}

The oracle $\mathcal O_M(\nu)$ measures the residual imposed
by the dictionary under an integrated squared-error criterion.
It permits weights to be chosen separately at each input
and query, giving a lower bound for the integrated error of every
BDON with this dictionary. The sensors and network in the existence
statement can be chosen independently of $\nu$.
The proof is given in \cref{app:integrated-oracle}.

The preceding propositions give uniform and integrated error
bounds for a fixed dictionary. We now allow the dictionary to vary and show
that the universal approximation in \cref{thm:uat} also holds when the anchors
are target response trajectories.
Since the target response range $\mathcal X{=\cG(\cK)}$ is compact,
for any $\eps>0$ we can choose finitely many anchors
$A_m=\cG(u_m)$, $u_m\in\cK$, so that $h_M<\eps/2$.
Applying \cref{prop:dictionary-bounds} with tolerance $\eps/2$ then gives
finite sensors, finite-sized networks, and parameters $\theta$ for which
the uniform prediction error is less than $h_M+\eps/2<\eps$.
The remark after the corollary accounts for errors
in reconstructing these trajectories from observations.

\Needspace{11\baselineskip}
\begin{corollary}
\label{cor:trajectory-anchors}
Under \cref{ass:main}, for every $\eps>0$, there exist finitely many
inputs $u_1,\ldots,u_M\in\cK$, a finite sensor set, finite-sized networks,
and parameters $\theta$ such that, with the dictionary
$\cA_M=\{\cG(u_1),\ldots,\cG(u_M)\}$,
\[
 \sup_{u\in\cK,\ t\in\cT}
 \dOm\!\left(\widetilde{\cG}_{\theta,\cA_M}(u)(t),\cG(u)(t)\right)
 <\eps.
\]
In particular, this dictionary satisfies $e_M<\eps$.
\end{corollary}

The proof uses continuous reference weights $\bw:\cK\to\simplex$
that depend only on $u$. The prediction can still vary with $t$ through
the anchor values $A_m(t)$, while BDON permits weights depending on both
$u$ and $t$. The dictionary and network may grow as $\eps$ decreases.
The proof is given in
\cref{app:trajectory-anchor-universality}.

\begin{remark*}
For anchors reconstructed from observations, the approximation bound
includes their reconstruction error. Let $\widetilde A_m\in C(\cT;\Om)$
approximate $A_m$ and write
$\widetilde h_M:=h(\{\widetilde A_1,\ldots,\widetilde A_M\};\mathcal X)$.
If $\max_m\dinfty(A_m,\widetilde A_m)\leq\xi$, then
$|\widetilde h_M-h_M|\leq\xi$. For any $\eps>0$,
\cref{prop:dictionary-bounds} provides a BDON using the reconstructed
dictionary with uniform error below $h_M+\xi+\eps$.
See \cref{app:empirical-coverage} for the proof and finite-data coverage diagnostics.
\end{remark*}

The bound $h_M+\xi$ separates the contribution of dictionary coverage
from reconstruction error. The next section studies how the coverage term
$h_M$ decreases as the dictionary grows when its anchors are sampled independently.

\subsection{Random dictionary coverage and almost-sure approximation}
\label{sec:random-dictionaries}
To analyze $h_M$, consider a random dictionary
$\cA_M=\{A_1,\ldots,A_M\}$ whose anchor trajectories are sampled independently
from a common Borel probability measure $\mu$ on the compact
range $\mathcal X=\cG(\cK)$. For $r>0$, if every ball in a
radius-$r$ cover of $\mathcal X$ contains at least one sampled anchor,
then $h_M\leq2r$ \citep{reznikov2016covering}.

Let $N_{\mathcal X}(r)$ denote the smallest
number of open balls of radius $r$, centered in $\mathcal X$,
needed to cover $(\mathcal X,\dinfty)$, and define
\begin{equation*}
    p_\mu(r)
    :=\inf_{v\in\mathcal X}
      \mu\!\left(B_{\mathcal X}(v,r)\right),
\end{equation*}
where $B_{\mathcal X}(v,r)$ is the open ball centered at $v$
under $\dinfty$.
The covering number measures how many radius-$r$ balls are needed
to cover $\mathcal X$, while $p_\mu(r)$ gives a uniform lower bound
on the probability of sampling within distance $r$ of any target
trajectory.
The next theorem bounds the
probability that some target trajectory remains farther than $2r$
from every sampled anchor, and uses this bound to establish
almost-sure approximation.

\begin{theorem}
\label{thm:random-coverage}
Under \cref{ass:main}, let $A_1,A_2,\ldots$
be i.i.d.\ with law $\mu$, where $\supp\mu=\mathcal X$, and set
$\cA_M=\{A_1,\ldots,A_M\}$. Then, for every $r>0$,
$p_\mu(r)>0$ and
\begin{equation}
 \mathbb P(h_M>2r)
 \leq \min\{1,N_{\mathcal X}(r)\exp[-M p_\mu(r)]\}.
 \label{eq:random-coverage-bound}
\end{equation}
In addition, as the dictionary size $M$ tends to infinity,
$h_M\to0$ almost surely. On the same event, there exists a sequence of
BDON predictors $\{\widetilde{\cG}_{\theta_M,\cA_M}\}_{M\geq1}$,
each using finitely many sensors and finite-sized networks, such that
\[
 \sup_{u\in\cK,\ t\in\cT}
 \dOm\!\left(\widetilde{\cG}_{\theta_M,\cA_M}(u)(t),\cG(u)(t)\right)
 \longrightarrow0\qquad\text{as }M\to\infty.
\]
The sensors, network sizes, and parameters $\theta_M$ may depend on $M$
and the sampled dictionary. Consequently,
\[
 e_M\to0,\qquad \mathcal O_M(\nu)\to0
\]
simultaneously for every $\nu$ as in
\cref{prop:integrated-oracle}.
This includes $A_m=\cG(U_m)$ with i.i.d.\ $U_m$
drawn from a full-support Borel probability measure on $\cK$.
\end{theorem}

\begin{remark*}
Noisy responses may lie outside $\mathcal X$, and
farthest-point selection \citep{gonzalez1985clustering} generally produces dependent anchors.
Such dictionaries need not satisfy the theorem's sampling assumptions.
\end{remark*}

For fixed $r>0$ and $0<\alpha<1$, it suffices that
$M\geq\{\log N_{\mathcal X}(r)+\log(1/\alpha)\}/p_\mu(r)$ to obtain
$h_M\leq2r$ with probability at least $1-\alpha$.
An explicit asymptotic rate requires quantitative control
of these two quantities as $r$ decreases.
The next corollary assumes a polynomial upper bound on covering
numbers and a uniform polynomial lower bound on neighborhood
probabilities.

\Needspace{10\baselineskip}
\begin{corollary}
\label{cor:random-rate}
Under \cref{thm:random-coverage}, suppose for $0<r\leq r_0$ that
$N_{\mathcal X}(r)\leq C r^{-s}$ and $p_\mu(r)\geq c r^\beta$, where
$r_0,C,c,\beta>0$ and $s\geq0$.
Choose $\eta_0>0$ with $c\eta_0>1+s/\beta$.
For a dictionary of size $M\geq2$, choose the radius
$r=r_M:=(\eta_0\log M/M)^{1/\beta}$,
which lies in $(0,r_0]$ for all sufficiently large $M$.
Then the following conclusions hold.
\begin{enumerate}[label=(\roman*),leftmargin=*,topsep=3pt,itemsep=3pt]
\item For all sufficiently large $M$,
\begin{equation*}
 \mathbb P(h_M>2r_M)
 \leq C \eta_0^{-s/\beta}(\log M)^{-s/\beta}M^{s/\beta-c\eta_0}.
\end{equation*}
\item Almost surely, $h_M\leq2r_M$ for all sufficiently large $M$.
On the same event, the sensors, networks, and parameters
$\theta_M$ in \cref{thm:random-coverage} can be chosen so that
\[
 \sup_{u\in\cK,\ t\in\cT}
 \dOm\!\left(\widetilde{\cG}_{\theta_M,\cA_M}(u)(t),\cG(u)(t)\right)
 =O(r_M)\qquad\text{as }M\to\infty.
\]
For the same predictors,
\[
 \int_{\cK\times\cT}
 \dOm^2\!\left(\widetilde{\cG}_{\theta_M,\cA_M}(u)(t),\cG(u)(t)\right)
 \,d\nu(u,t)=O(r_M^2).
\]
For these dictionaries,
\[
 e_M=O(r_M),\qquad \mathcal O_M(\nu)=O(r_M^2).
\]
These bounds hold simultaneously for every Borel probability measure
$\nu$ on $\cK\times\cT$, with constants independent of $\nu$.
\end{enumerate}
\end{corollary}

\begin{remark*}
For the almost-sure rates in \cref{cor:random-rate}, the
polynomial coverage bounds can be replaced by a general summability condition.
Under \cref{thm:random-coverage}, let $r_M>0$ be deterministic
with $r_M\to0$. If
\[
 \sum_{M=2}^{\infty}N_{\mathcal X}(r_M)
       \exp[-M p_\mu(r_M)]<\infty,
\]
then the almost-sure conclusions in part (ii) of \cref{cor:random-rate}
hold with this choice of $r_M$. The series converges if
$M p_\mu(r_M)-\log N_{\mathcal X}(r_M)\geq(1+\delta)\log M$
for some $\delta>0$ and all sufficiently large $M$.
\end{remark*}

Under the assumptions of \cref{thm:random-coverage}, there almost
surely exist BDON predictors whose uniform error tends to zero as the dictionary
size $M$ increases. \Cref{cor:random-rate} gives a convergence rate under
additional coverage assumptions.
The sensors and networks in these results may vary with the dictionary
and the desired accuracy. The next section bounds the prediction error
for a given network, including error from numerical barycenter computation. The proofs of the random-dictionary
results are given in \cref{app:random-coverage}. In the moving-source experiment, however, we select anchors from a finite training pool by farthest-point sampling. \Cref{sec:supp-anchor-selection} compares its coverage with that of uniform selection from the same pool.

\subsection{Error bounds for computed BDON predictions}
\label{sec:computed-prediction-error}
\label{sec:coverage-transfer}
We next study the prediction error of a given BDON, with its
sensor set, network architecture, parameters $\theta$, and dictionary $\cA_M$
specified. $\widetilde{\cG}_{\theta,\cA_M}$ denotes
the predictor defined by the exact barycenter.
Write $\widehat{\cG}_{\theta,\cA_M}$ for the predictor computed with
the weights $\bpi_\theta(u,t)$ produced by the network and the same
anchor values, using either the exact minimizer in \eqref{eq:frechet-bar}
or an approximation returned by a numerical solver.
The two coincide when the barycenter is computed exactly.
The distribution and covariance simulations compute predicted
barycenters by explicit formulas. For direct predictions at unobserved midpoints
in the moving-source study, we first average each anchor's four corner quantile
functions, then combine these interpolated quantiles using the weights predicted
for the midpoint (Table~\ref{tab:moving-midpoints}).

For comparison, choose continuous reference weights
$\bw(u,t)=(w_1(u,t),\ldots,w_M(u,t))$ for the same dictionary.
Each $w_m(u,t)$ weights $A_m(t)$; the weights are nonnegative and sum
to one. These weights define a reference prediction $B_t(\bw(u,t))$
for error analysis; they are not required to be outputs of a neural network. When $h_M$ is small, they can
be chosen to make the reference prediction uniformly close to
$\cG(u)(t)$. The next corollary compares this reference prediction
with the computed BDON prediction.
\begin{corollary}
\label{cor:decoder-error-transfer}
Under \cref{ass:main}, fix a finite continuous trajectory dictionary
$\cA_M$ and a continuous reference weight map
$\bw:\cK\times\cT\to\simplex$. Define
\[
    a:=\sup_{u,t}\dOm\!\left(
        \cG(u)(t),B_t(\bw(u,t))\right),
    \qquad
    D_M:=\max_{t\in\cT}\max_{1\leq m,k\leq M}
        \dOm\!\left(A_m(t),A_k(t)\right).
\]
\Needspace{8\baselineskip}
For any fixed BDON weight network defined in \cref{sec:weight-network}, let
$\widetilde{\cG}_{\theta,\cA_M}(u)(t)=B_t(\bpi_\theta(u,t))$
be the exact barycentric prediction and let
$\widehat{\cG}_{\theta,\cA_M}$ be its $\Om$-valued numerical
approximation using the same reconstruction weights and anchor values.
Define the uniform weight and decoding errors over
$\cK\times\cT$ by
\[
\begin{aligned}
    \varepsilon_w
    &:=\sup_{u,t}\sum_{m=1}^{M}
      |\pi_{\theta,m}(u,t)-w_m(u,t)|,\\
    \zeta
    &:=\sup_{u,t}\dOm\!\left(
        \widehat{\cG}_{\theta,\cA_M}(u)(t),
        \widetilde{\cG}_{\theta,\cA_M}(u)(t)
    \right)<\infty.
\end{aligned}
\]
Then
\begin{equation}
    \sup_{u,t}\dOm\!\left(
        \widehat{\cG}_{\theta,\cA_M}(u)(t),\cG(u)(t)
    \right)
    \leq
    \underbrace{a}_{\text{reconstruction}}
    +\underbrace{2D_M\varepsilon_w}_{\text{weight approximation}}
    +\underbrace{\zeta}_{\text{numerical decoding}}.
    \label{eq:explicit-error-accounting}
\end{equation}
\end{corollary}

\begin{remark*}
The first term, $a$, measures the uniform error of the
reference prediction $B_t(\bw(u,t))$ relative to $\cG(u)(t)$.
The reference weights may depend on $\cG$ and need not be optimal.
The proof of
\cref{prop:dictionary-bounds} shows that continuous reference weights
can be chosen so that $a$ is at most $h_M$ plus any prescribed
positive tolerance.

The second term, $2D_M\varepsilon_w$, bounds the change in the
exact barycenter when $\bpi_\theta$ replaces $\bw$ on the same anchors.
The quantity $\varepsilon_w$ is the supremum over $(u,t)$ of the total
absolute weight difference, and $D_M$ is the largest distance between
anchor values at a common query location. For anchors in $\mathcal X$,
compactness gives a bound on $D_M$ that does not depend on $M$. For a fixed dictionary and continuous reference map $\bw$,
\cref{lem:softmax-transfer} shows that $\varepsilon_w$ can be made arbitrarily
small by choosing a new sensor set, network size and parameters.

The final term, $\zeta$, measures the uniform numerical error
in computing the barycenter with the same weights $\bpi_\theta$ and
anchor values. It is zero for exact computation; otherwise, its bound
requires an error analysis of the numerical method.
\end{remark*}

The construction in \cref{thm:uat} chooses the dictionary, reference
weights and network so that $a+2D_M\varepsilon_w<\eps$.
The computed predictor then has uniform error at most $\eps+\zeta$.

\providecommand{\ThreeSimPageBreak}{}
\section{Simulations}
\label{sec:threegeom-sim}

We conduct two simulation studies to evaluate BDON for distribution-valued response fields and covariance trajectories.
In the notation of Equation~\eqref{eq:target-operator}, an input curve \(u\) determines
the complete response trajectory \(\mathcal G(u)\). A query \(q\) selects the distribution
or covariance matrix \([\mathcal G(u)](q)\) at one time or space--time location.
Within each setting, a single fitted BDON predicts responses for all test inputs and queries.

Query-concat E2M \citep{zhou2026end} encodes the input and query together in one multilayer perceptron.
We refer to this method as E2M in the tables and figures.
BDON multiplies the branch and trunk features as in \cref{sec:weight-network}.

Let \(v_i\) denote the sensor
vector for \(u_i\). In deep Fr\'echet regression (DFR, \citealp{iao2025deep}),
a coordinate network takes \((v_i,q)\) as input and predicts the embedding of the
single object \(Y_i(q)\). At a new pair \((v,q)\), a local linear decoder combines
the same \(M\) objects \(A_m(q)\) that enter BDON and E2M. Its weights depend
on the fitted coordinates at \(q\) and can be negative. We select one dimension and
one bandwidth by validation and use them across all queries within a fit
(Appendix~\ref{sec:dfr-selection}).

For global and local Fr\'echet regression (GFR and LFR, \citealp{petersen2019frechet}),
we regress \(Y_i(q)\) on the full vector \(v_i\) separately at each observed \(q\).
All training inputs with a label at that query enter the fit. On a common
grid the regression can reuse the same input weights across queries, even
though the response objects and the predicted distribution or matrix change.
For LFR the validation set selects a single input bandwidth for the entire grid.
Appendix~\ref{sec:supp-sim-training} gives the weights and the projection used
when the weights are negative.

We also include direct DeepONet baselines that predict quantile values
in the distribution experiment and entries of the principal square root in the covariance
experiment. The projections used in these two settings are described in
\cref{sec:threegeom-laws,sec:threegeom-spd}.

In each comparison, BDON and E2M receive the same sensor values and query coordinates and use the same loss.
An anchor \(A_m\) specifies an object \(A_m(q)\) at each query. As in Equation~\eqref{eq:full-model}, BDON and E2M use the weights \(w_m(u,q)\) {to} combine the objects \(A_m(q)\) through their Fr\'echet mean in the response metric.
Table~\ref{tab:threegeom-anchors} gives the selected dictionaries.
In both experiments, each dictionary entry is the complete response
of one training input.
The selected input index is fixed {across queries}, and the object entering the weighted Fréchet mean is evaluated at the requested location and time.

\begin{table}[!ht]
\centering\small
\begin{tabularx}{\linewidth}{@{}p{.25\linewidth}rX@{}}
\toprule
Response & \(M\) & Dictionary entry at query \(q\)\\
\midrule
Conditional law field & 128 & The law at \((x,t)\) for one of 500 training inputs, represented by its entire quantile function.\\
Covariance trajectory & 64 & The \(5\times5\) covariance at \(t\) for one of 2,000 training inputs, represented by its principal square root.\\
\bottomrule
\end{tabularx}
\caption{BDON, E2M and DFR share the same \(M\) training trajectories. Each selected input contributes one object at the requested query.}
\label{tab:threegeom-anchors}
\end{table}

For the two trajectory dictionaries, farthest-point sampling (FPS) compares complete
training responses using the grid average of their squared object distances.
Write \(\mathcal Q\) for the query grid, \(I\) for the currently selected
training indices, and \(I^c=\{1,\ldots,N_{\mathrm{tr}}\}\setminus I\) for
the remaining indices among the \(N_{\mathrm{tr}}\) training inputs.
The next index is
\[
 \underset{i\in I^c}{\arg\max}\ \min_{j\in I}
 \frac{1}{|\mathcal Q|}\sum_{q\in\mathcal Q}
 d^2\{Y_i(q),Y_j(q)\}.
\]
All selections use training responses alone.
Appendix~\ref{sec:supp-anchor-selection} compares FPS with random selection.

We summarize performance by mean squared prediction error (MSPE) in the response metric.
On a common query grid \(\mathcal Q\), let \(Y_i(q)=Y_{u_i}(q)\) and
\(\widehat Y_i(q)\) denote the reference response and prediction for held-out
input \(u_i\). With response distance \(d\), we average equally over the
\(n_{\mathrm{test}}\) inputs and \(|\mathcal Q|\) queries,
\[
  \operatorname{MSPE}_d
  =\frac{1}{n_{\mathrm{test}}|\mathcal Q|}
     \sum_{i=1}^{n_{\mathrm{test}}}
     \sum_{q\in\mathcal Q}
     d^2\{\widehat Y_i(q),Y_i(q)\}.
\]
For distributions we take \(d=W_2\), and for
covariances we use the Power-half distance in Equation~\eqref{eq:threegeom-spd}.

For a distribution-valued response, we compute this error from the quantile functions. At one query, let \(Q,\widehat Q\) be the reference and predicted quantile
functions of laws \(P,\widehat P\) on the real line. Write \(Q_k=Q(p_k)\)
and \(\widehat Q_k=\widehat Q(p_k)\) at \(p_k=(k-\tfrac12)/K\). We evaluate
the full squared Wasserstein distance by midpoint quadrature,
\[
  W_2^2(\widehat P,P)=\int_0^1\{\widehat Q(p)-Q(p)\}^2\,dp
  \ \approx\ \frac1K\sum_{k=1}^K(\widehat Q_k-Q_k)^2.
\]

We also evaluate density recovery by integrated squared error (ISE). Index the observed grid by \(q_1,\ldots,q_{|\mathcal Q|}\) and write
\(\mathcal D=\{1,\ldots,n_{\mathrm{test}}\}\times\{1,\ldots,|\mathcal Q|\}\)
for the set of all test input--query pairs. With reference
density \(f_{ij}\), predicted density \(\widehat f_{ij}\), and state value \(s\),
\[
  \mathrm{ISE}_{ij}=\int_{\mathbb R}
       \{\widehat f_{ij}(s)-f_{ij}(s)\}^2\,ds,\qquad
  \overline{\mathrm{ISE}}=\frac1{|\mathcal D|}
       \sum_{(i,j)\in\mathcal D}\mathrm{ISE}_{ij}.
\]
We reconstruct \(\widehat f_{ij}\) from the predicted quantiles without smoothing.

\FloatBarrier
\subsection{Conditional distributions from diffusion with a moving Gaussian source}
\label{sec:threegeom-laws}

The spatial input \(u:[0,1]\to[-1,1]\) is fixed in time and sets the diffusivity \(0.01e^{u(x)}\).
We draw a centered Gaussian vector on 65 equally spaced sensors with a
squared-exponential covariance, apply \(\tanh\) at each sensor and interpolate
the resulting values using a shape-preserving cubic. Write \(\mathcal K_x\) for the
resulting input class (Appendix~\ref{sec:supp-observed-labels}).

The branch receives the 65 sensor values and the trunk receives \(q=(x,t)\in[0,1]^2\).
Given \(u\), the state \(S\) has zero initial and Dirichlet boundary data and satisfies
\begin{equation}
 \partial_t S=\partial_x\!\left(0.01e^{u(x)}\partial_xS\right)
  +R\sin(\pi x)\{1-\eta+\eta K_h(x-\Phi-t/2)\}.
 \label{eq:threegeom-moving}
\end{equation}
Here \(K_h\) is the period-one Gaussian density obtained by summing the
\(N(0,h^2)\) density over integer shifts, with \(h=1/(3\sqrt{12})\).
The phase \(\Phi\sim\mathrm{Unif}[0,1)\) and \(Z\sim N(0,1)\) are independent
of each other and of the input. The amplitude \(R=\exp(0.15 Z-0.15^2/2)\) and
phase stay fixed along each realization. For each \(\eta\in\{0,0.5\}\), the target is
\[
 \mathcal G_\eta\colon\mathcal K_x\longrightarrow C([0,1]^2;\mathcal P_2(\mathbb R)),
 \qquad [\mathcal G_\eta(u)](x,t)=\operatorname{Law}_{\Phi,Z}\{S(x,t;u,\eta,\Phi,Z)\}.
\]
We invert the CDF of the PDE-induced phase mixture to obtain reference quantiles at
\(\eta=0.5\) and use the lognormal quantiles in the amplitude-only control
(\(\eta=0\)). Each of three
paired splits has 500 training, 100 validation and 200 test inputs. We
score new inputs at the 496 observed locations (Table~\ref{tab:threegeom-laws})
and at unseen midpoints (Table~\ref{tab:moving-midpoints}). The initial
and boundary laws are \(\delta_0\).

Write \(Q_{i,q}\) for the quantile function of training input \(i\) at \(q\).
We select 128 whole training fields under the moving source and use the
same input indices in the control, with each condition supplying its own
anchor quantiles. BDON and E2M share the Wasserstein barycenter
\begin{equation}
 \widehat Q_{u,q}(p)=\sum_{m=1}^{128}w_m(u,q)\,Q_{i_m,q}(p),
 \qquad w_m(u,q)\ge0,\qquad \sum_m w_m(u,q)=1 .
 \label{eq:threegeom-quantile}
\end{equation}
Each weight multiplies an anchor's entire quantile curve, so the prediction is
nondecreasing in \(p\) and {BDON and E2M return valid
distributions directly}. At \(t=0\) all anchors return the same point mass.

At each query \(q=(x,t)\), GFR and LFR regress the 500 training
quantile functions at that location on \(v_i=(u_i(k/64))_{k=0}^{64}\).
For DFR, \((v_i,x,t)\) predicts the coordinates of one law. Its decoder reads
the 128 selected quantile functions at this same \((x,t)\), with the
projection in Appendix~\ref{sec:dfr-selection}. For GFR, LFR and DFR,
this projection gives the constrained Fr\'echet fit when negative weights
produce a nonmonotone sum of quantile functions. Direct quantile DeepONet
queries \((x,t,p)\). At some test queries, {its
raw predictions exhibit crossings and therefore do not define valid quantile functions}. We project its
fitted quantiles onto the nondecreasing cone before evaluation. 
BDON and E2M use the same training budget per candidate, and the two models in each candidate pair have comparable numbers of trainable parameters.
Validation selected
a larger BDON on every split in both conditions (Appendix~\ref{sec:supp-moving-selection}).

The relative density \(L^2\) error averages the ratio of the error norm
to the reference norm over {all \(200\times31\times16\) input--query pairs in \(\mathcal D\) on each split},
\[
 \mathrm{Rel.\ density}\ L^2\ (\%)
 =\frac{100}{|\mathcal D|}
  \sum_{(i,j)\in\mathcal D}
  \frac{
   \left[\int_{\mathbb R}
       \{\widehat f_{ij}(s)-f_{ij}(s)\}^2\,ds\right]^{1/2}
  }{
   \left[\int_{\mathbb R} f_{ij}(s)^2\,ds\right]^{1/2}
  } .
\]

Table~\ref{tab:threegeom-laws} compares the fitted distributions at the 496
observed locations for new inputs. BDON has
the lowest mean \(W_2^2\), density ISE and relative density \(L^2\) error
under the moving source. With the shared dictionary in
Equation~\eqref{eq:threegeom-quantile}, its reductions relative to E2M
are 83.1\% for \(W_2^2\) and 77.6\% for unsmoothed density ISE.
Direct quantile DeepONet gives the next lowest \(W_2^2\), while LFR
gives the next lowest density ISE. Figure~\ref{fig:threegeom-law-time}
shows how the errors vary over time. Appendix~\ref{sec:supp-sim-density} reports
how often BDON has lower error across the test inputs.

\begin{table}[!ht]
\centering\small
{\footnotesize
\setlength{\tabcolsep}{1.5pt}
\begin{tabular}{@{}lrrr@{\hspace{.8em}}rrr@{}}
\toprule
 & \multicolumn{3}{c}{Moving source, \(\eta=0.5\)}
 & \multicolumn{3}{c}{Amplitude only, \(\eta=0\)}\\
\cmidrule(lr){2-4}\cmidrule(l){5-7}
Method & \shortstack[r]{\(W_2^2\)\\(\(10^{-6}\))}
 & \shortstack[r]{Density ISE\\(\(10^{-3}\))}
 & \shortstack[r]{Rel. density \(L^2\)\\(\%)}
 & \shortstack[r]{\(W_2^2\)\\(\(10^{-6}\))}
 & \shortstack[r]{Density ISE\\(\(10^{-3}\))}
 & \shortstack[r]{Rel. density \(L^2\)\\(\%)}\\
\midrule
BDON & \textbf{4.121} (0.499) & \textbf{11.953} (1.650) & \textbf{2.42} (0.06) & \textbf{1.458} (0.096) & \textbf{23.492} (5.485) & \textbf{1.84} (0.06) \\
E2M & 24.377 (0.648) & 53.261 (4.784) & 4.01 (0.15) & 14.693 (1.008) & 170.267 (12.215) & 4.38 (0.10) \\
DFR & 13.122 (3.207) & 75.753 (4.601) & 4.04 (0.25) & 20.503 (2.668) & 369.657 (47.323) & 6.31 (0.54) \\
GFR & 23.617 (5.155) & 46.849 (3.321) & 4.12 (0.10) & 17.790 (2.727) & 132.694 (6.341) & 4.55 (0.14) \\
LFR & 19.150 (8.708) & 31.696 (8.821) & 3.24 (0.10) & 14.560 (6.013) & 83.844 (10.627) & 3.51 (0.08) \\
\begin{tabular}[c]{@{}l@{}}Quantile\\DeepONet\end{tabular} & 12.218 (2.522) & 4,355 (940) & 27.92 (5.70) & 9.186 (0.770) & 6,585 (557) & 19.31 (1.78) \\
\midrule
\multicolumn{2}{@{}l}{Reconstructed truth} & 2.358 (0.005) & 1.71 (\(<0.001\)) &  & 2.123 (0.005) & 1.17 (\(<0.001\)) \\
\bottomrule
\end{tabular}\par}
\par\smallskip
\begin{minipage}{\linewidth}\footnotesize
Entries give the mean (sample SD) of three test errors, one per independent
data seed. For quantile DeepONet predictions containing point masses, ISE and relative
density \(L^2\) error are computed from the absolutely continuous component,
retaining its original mass. The \(W_2^2\) score uses the full law.
\end{minipage}
\caption{Distribution prediction on the observed \(31\times16\) space--time grid.
Within each split, all three metrics use the same 200 test inputs at every
location under both source conditions. The last row evaluates density
reconstruction from the reference quantiles.}
\label{tab:threegeom-laws}
\end{table}

We next evaluate the fitted BDON and E2M on held-out inputs at 512
unseen space--time query locations, given by the cell midpoints of the
coarse observation grid. These midpoints lie between the training query
locations. We use the same midpoint set for all test inputs and splits.
Four labeled corners surround 450 of these points. The remaining 62 points lie in cells that adjoin \(t=0\) or a spatial boundary, where the law is \(\delta_0\).
We solve Equation~\eqref{eq:threegeom-moving} at the midpoints to obtain
reference laws used solely for test evaluation.

For direct evaluation at a midpoint, we average the four corner quantile functions of each
training anchor and apply the weights in {E}quation~\eqref{eq:threegeom-quantile}
at the midpoint. For comparison, we also average the model's four fitted
corner quantile functions for the same input. Thus both calculations use
the same corner data, while only the first evaluates the weight network at
the new location.

For the moving source, {BDON's mean \(W_2^2\) over the 450 interior midpoints
is 80.6\% below E2M's under either query rule (Table~\ref{tab:moving-midpoints}).}
At \(\eta=0.5\), direct querying and corner interpolation
differ by less than 0.3\% for each model when we average \(W_2^2\)
over the 450 interior midpoints and the three splits.
Direct querying also gives slightly smaller {mean}~errors than corner interpolation
in the 62 boundary-adjacent cells. For BDON and E2M, respectively, the
relative quantile-field \(L^2\) errors under direct querying are 0.475\% and
1.080\% in the interior and 3.15\% and 5.42\% near the boundary, where the
reference norm is smaller.

\begin{table}[!ht]
\centering\small
\setlength{\tabcolsep}{4pt}
\begin{tabular}{@{}lrrr@{\hspace{1.1em}}rr@{}}
\toprule
 & & \multicolumn{2}{c}{BDON} & \multicolumn{2}{c}{E2M}\\
\cmidrule(lr){3-4}\cmidrule(l){5-6}
Cell type & \(\eta\) & Direct & Corners & Direct & Corners\\
\midrule
Four observed corners & 0.5 & 4.757 (0.612) & 4.746 (0.589) & 24.510 (0.806) & 24.500 (0.816) \\
 & 0 & 1.800 (0.087) & 1.788 (0.090) & 14.442 (0.958) & 14.437 (0.959) \\
\addlinespace[2pt]
Initial or spatial boundary & 0.5 & 0.861 (0.186) & 0.879 (0.188) & 2.570 (0.718) & 2.594 (0.723) \\
 & 0 & 0.484 (0.207) & 0.499 (0.210) & 1.872 (0.436) & 1.885 (0.442) \\
\bottomrule
\end{tabular}
\caption{Test \(W_2^2\) (\(10^{-6}\)) at unseen midpoints for direct queries and
interpolated corner predictions. Entries give the mean (sample SD) across three
independent data seeds. Each seed contributes one error averaged over 200 test
inputs and either the 450 interior or the 62 boundary-adjacent midpoints.}
\label{tab:moving-midpoints}
\end{table}

\begin{figure}[!htbp]
\centering
\makebox[\linewidth][c]{\includegraphics[width=1.10\linewidth]{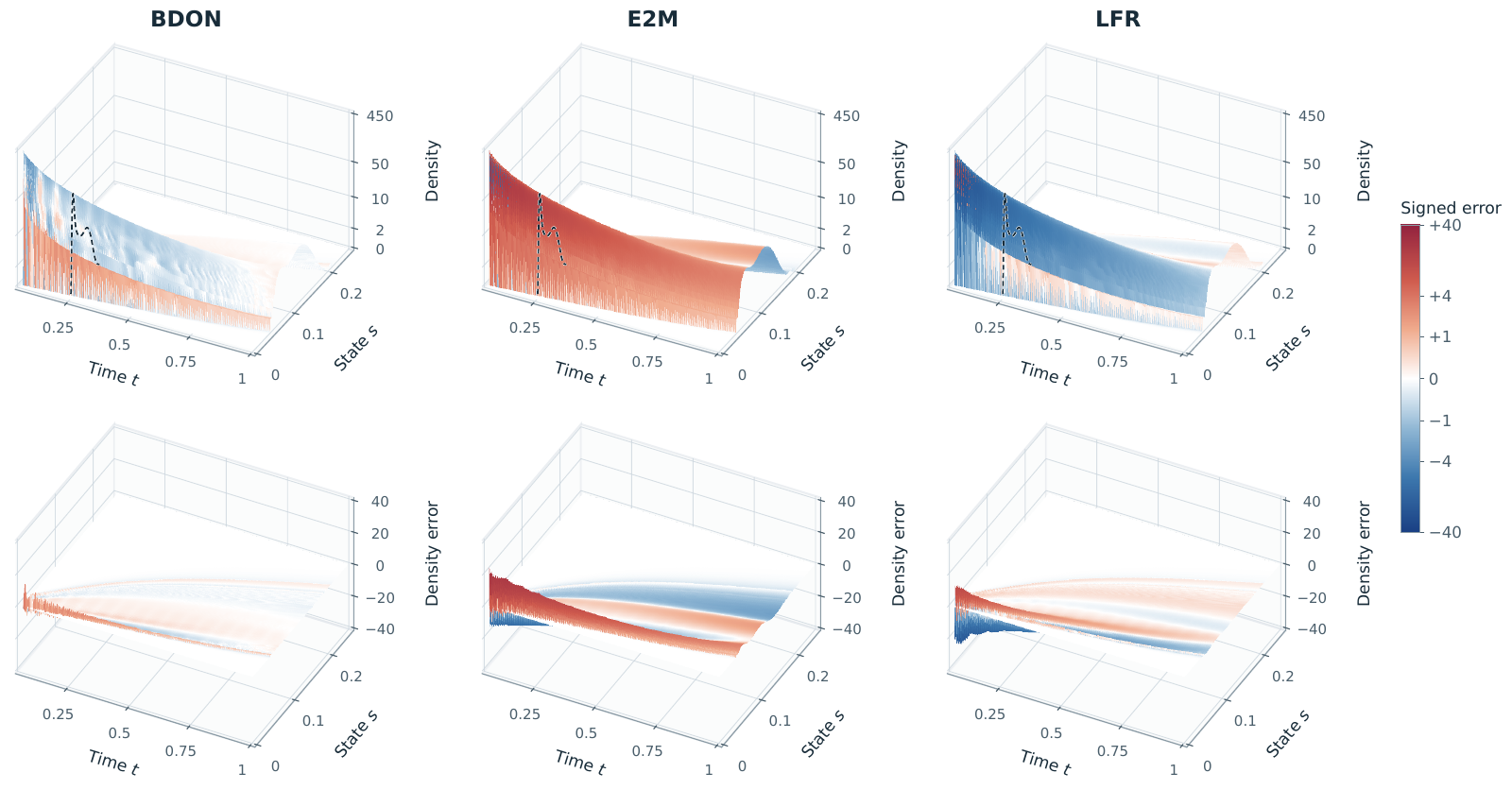}}
\caption{Fitted density (top) and signed density error (bottom) at \(x=1/32\),
\(\eta=0.5\), for a test input selected after fitting
(Appendix~\ref{sec:supp-sim-density}). The upper height scale is inverse
hyperbolic sine, and the lower scale is linear. The dashed curve is the
reference at \(t=1/4\). Red denotes overestimation and blue underestimation.}
\label{fig:threegeom-time-state-surface}
\end{figure}

Figure~\ref{fig:threegeom-time-state-surface} {compares the density reconstructions of BDON, E2M and LFR} over time
for one test input at \(x=1/32\). {The fitted density surfaces and signed
error surfaces show how closely each method follows the reference and where it
over- or underestimates the density.} Between observed times BDON and E2M use
interpolated training quantiles. For LFR we interpolate the fitted quantile
curves at adjacent observed times. The three fits show {how the distribution spreads toward larger state values}.
At later times the discrepancy between E2M and the reference is visible
around the two peaks. Figure~\ref{fig:threegeom-density} in
Appendix~\ref{sec:supp-sim-density} gives the corresponding density
profiles and the relative errors over time.

\ThreeSimPageBreak
\subsection{Covariance trajectories in a rotating frame}
\label{sec:threegeom-spd}
In Section~\ref{sec:threegeom-laws} a space--time query selects a distribution.
Here{, a two-channel} input \(u=(u_1,u_2)^\top\) determines a trajectory of \(5\times5\)
symmetric positive-definite matrices, and a query \(t\in[0,4]\) selects the
covariance \(S_u(t)\). We sample two independent Mat\'ern-\(3/2\) Gaussian
processes at 64 equally spaced times, apply \(\tanh\) at the sensors and
interpolate linearly. These control channels drive two successive filters
 from \(m(0)=h(0)=0\),
\[
 \begin{gathered}
 0.45\dot m=u-m,\qquad 0.23\dot h=g(m)-h,\qquad h=(p,v)^\top,\\
 g(a,b)=\big(\tanh\{3(ab+0.60a)\},\ \tanh\{3(a^2-b^2+0.45b)\}\big)^\top .
 \end{gathered}
\]
The filter states specify an auxiliary symmetric matrix
\(C_u=C_0+pD_1+vD_2+pvD_{12}\), with fixed coefficients
\[
\begin{aligned}
 C_0 &= \operatorname{diag}(1.05,0.39,0.84,0.42,0.61),&
 D_1 &= \operatorname{diag}(0.32,-0.16,0,0,0),\\
 D_2 &= \operatorname{diag}(0,0,0.25,-0.15,0),&
 D_{12} &= 0.08(e_1e_3^\top+e_3e_1^\top).
\end{aligned}
\]
Here \(e_j\) is the \(j\)th standard basis vector in \(\mathbb R^5\).
The directions \(D_1,D_2\) change diagonal entries, and \(D_{12}\) couples
the first and third coordinates through \(pv\). The filter equations give
\(\dot C_u=\dot p(D_1+vD_{12})+\dot v(D_2+pD_{12})\).

All inputs share the block-diagonal rotation
\[
\begin{gathered}
 O(t)=\operatorname{diag}\{R(\theta_1(t)),R(\theta_2(t)),1\},
 \qquad
 R(\theta)=
 \begin{pmatrix}\cos\theta&-\sin\theta\\ \sin\theta&\cos\theta\end{pmatrix},\\
 \theta_1(t)=4\pi t,\qquad
 \theta_2(t)=2.6\pi t+0.22\sin(1.5t).
\end{gathered}
\]
Writing \(\Omega(t)=\dot O(t)O(t)^\top\), we define the covariance
trajectory by the matrix initial-value problem
\begin{equation}
 \dot S_u=\Omega S_u+S_u\Omega^\top+
 O(\dot C_u C_u+C_u\dot C_u)O^\top,\qquad S_u(0)=C_0^2 .
 \label{eq:threegeom-cov-ode}
\end{equation}
Since \(O(0)=I_5\) and \(C_u(0)=C_0\), its solution is
\[
 S_u(t)=O(t)C_u(t)^2O(t)^\top .
\]
For \(|p|,|v|\le1\), \(C_u\) is strictly diagonally dominant with positive
diagonal. Thus \(S_u(t)\) is positive definite, with principal square root
\(S_u(t)^{1/2}=O(t)C_u(t)O(t)^\top\).
The target operator maps the complete control {input} to this covariance trajectory,
\[
 \mathcal G_{\rm cov}\colon C([0,4];[-1,1]^2)
 \longrightarrow C([0,4];\mathbb S^5_{++}),\qquad
 [\mathcal G_{\rm cov}(u)](t)=S_u(t).
\]
Numerical labels are obtained by integrating the filter equations and
evaluating the covariance representation above
(Appendix~\ref{sec:supp-observed-labels}).

Each data set {contains} 2,000 training, 200 validation and 200 test curves {evaluated at} 201
equally spaced times, with a common initial state. FPS selects 64 training
curves using the mean squared Power-half distance over the 200 positive times.
For selected training input \(i_m\), the anchor at \(t\) is its covariance
\(S_{i_m}(t)\). With the distance defined in Section~\ref{sec:uat}, we have
\begin{equation}
 \begin{gathered}
 d_{1/2}(S,T)=2\|S^{1/2}-T^{1/2}\|_F,\qquad
 \bigl[d_{1/2}(S,T)\bigr]^2=4\|S^{1/2}-T^{1/2}\|_F^2,\\
 \widehat S_u(t)=\left\{\sum_{m=1}^{64} w_m(u,t)\,S_{i_m}(t)^{1/2}\right\}^{2}.
 \end{gathered}
 \label{eq:threegeom-spd}
\end{equation}
The factor four cancels in the Fr\'echet minimization. Squaring the weighted
mean of the roots gives a positive-definite covariance. Since \(O(t)\) is
common to all 64 terms, BDON and E2M inherit the same rotation from the anchors.

We evaluate {prediction error in two ways} on the positive time grid
\(\mathcal Q_+=\{k/50:k=1,\ldots,200\}\). The MSPE averages the squared
Power-half distance. For the relative \(L^2\) error, write
\(R_i(t)=S_{u_i}(t)^{1/2}\) and \(\widehat R_i(t)=\widehat S_{u_i}(t)^{1/2}\)
for the reference and predicted principal square roots. As for the densities,
we divide by the reference norm at each query before averaging,
\[
 \mathrm{Rel.\ root}\ L^2\ (\%)
 =\frac{100}{n_{\mathrm{test}}|\mathcal Q_+|}
   \sum_{i=1}^{n_{\mathrm{test}}}\sum_{t\in\mathcal Q_+}
   \frac{\|\widehat R_i(t)-R_i(t)\|_F}{\|R_i(t)\|_F}.
\]

As in the distribution experiment, \(v_i\) contains {all input sensor values}, here
the 64 sensor readings from each of two control channels. At time \(t\),
GFR and LFR regress the 2,000 training roots at \(t\) on \(v_i\). DFR
takes \((v_i,t)\), predicts the embedded root and decodes it from the
64 selected roots at \(t\). Its decoder therefore sees the same rotation
as the two barycentric networks. 
Direct DeepONet predicts the 15 upper-triangular entries of the principal square root
\(S_u(t)^{1/2}\).
We replace each eigenvalue \(\lambda\) of this symmetric estimate
by \(\max\{\lambda,10^{-3}\}\) and square the resulting matrix
to obtain the predicted covariance matrix.
We repeat the comparison on six independent data sets.

\FloatBarrier

\begin{table}[!ht]
\centering\small
\begin{tabular}{@{}lrrrr@{}}
\toprule
 & \multicolumn{2}{c}{Power-half MSPE (\(10^{-3}\))} & \multicolumn{2}{c}{Rel. root \(L^2\) (\%)}\\
\cmidrule(lr){2-3}\cmidrule(l){4-5}
Method & Mean & SD & Mean & SD\\
\midrule
BDON & \textbf{6.31} & 0.52 & \textbf{1.987} & 0.074\\
E2M & 16.01 & 3.11 & 3.193 & 0.316\\
DFR & 13.07 & 0.46 & 3.071 & 0.053\\
LFR & 56.49 & 2.05 & 6.296 & 0.107\\
GFR & 117.83 & 4.36 & 9.108 & 0.182\\
Projected square-root DeepONet & 1,146.54 & 47.43 & 28.601 & 0.680\\
\bottomrule
\end{tabular}
\caption{Covariance prediction on six independent data sets. Means and standard
deviations are across data sets. Each score averages over the 200 positive
times of each of 200 test curves.}
\label{tab:threegeom-spd-basic}
\end{table}

Among the methods in Table~\ref{tab:threegeom-spd-basic}, BDON has the lowest
MSPE and relative root error on each of the six data sets.
In units of \(10^{-3}\), mean MSPE is 6.31 for BDON, 13.07 for DFR
and 16.01 for E2M.
Their mean relative errors are \(1.987\%\), \(3.071\%\) and \(3.193\%\),
respectively. All three methods {use} the same 64 covariances at a given
time. Their errors thus reflect how they
predict the weights attached to those covariances, including the choice
of decoder for DFR.

\begin{figure}[!htbp]
\centering
\includegraphics[width=.90\linewidth]{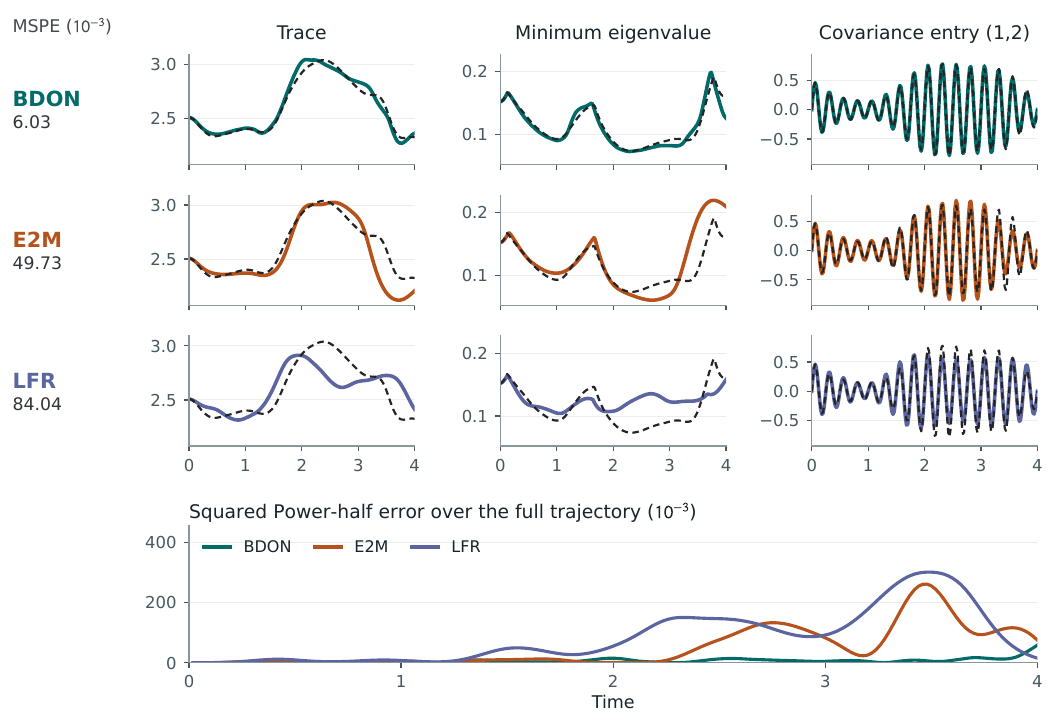}
\caption{Covariance predictions for one test trajectory selected after fitting.
Dashed curves give the reference.
The left margin gives the pathwise MSPE and the bottom panel shows the
squared Power-half error over time, both in units of \(10^{-3}\).}
\label{fig:threegeom-spd}
\end{figure}

Figure~\ref{fig:threegeom-spd} shows how BDON, E2M and LFR track the oscillating
\((1,2)\) entry. The trace and minimum eigenvalue reveal differences in
the control response since both are invariant under \(O(t)\).

\space%
\section{Real-data applications}
\label{sec:v4-applications}

In Section~\ref{sec:threegeom-sim}{, responses are computed} from
the governing {equations}. Here{,} each window supplies {an input trajectory} and
several measured response objects. For each
application, one fitted BDON estimates the conditional Fr\'echet mean {defined in}
\cref{sec:problem} across all windows. Its query selects an aerosol forecast
horizon in {E}quation~\eqref{eq:smear-operator} or a center and lag within a
known circuit waveform in {E}quation~\eqref{eq:circ-operator}.

\subsection{Forecasting aerosol size distributions at SMEAR II}
\label{sec:smear-aerosol}

At the SMEAR II station in Hyyti\"al\"a, Finland, we use recent observations
to forecast how aerosol particles will be distributed by size over the next
three hours. \href{https://smear.avaa.csc.fi/}{SmartSMEAR} reports half-hourly number concentrations in 35 size
bins with centers from 10 to 501~nm \citep{junninen2009smart}. We multiply
the concentration per unit log diameter by each bin's log width, normalize
the bin masses by total concentration and use constant density within
each log-diameter bin.

Let \(\Delta=0.5\) hours and let \(\mu_s\) be the distribution of
\(\log_{10}(D/\mathrm{nm})\) among particles measured during
\([s-\Delta,s)\), where \(D\) is particle diameter. Write \(Q_s\) for its
quantile function. The observation \(v_s\in\mathbb R^{133}\) contains
\(Q_s(p_\ell)\) at the 129 midpoints \(p_\ell=(\ell-\tfrac12)/129\), the
total number concentration, air temperature, relative humidity and solar
radiation. At forecast origin \(\tau\) the input \(U_\tau\) consists of the
six consecutive half-hour observations covering \([\tau-3,\tau)\), with
times measured in hours. Its values \(U_\tau(r)=v_{\tau+r}\) at
\(r=-5\Delta,-4\Delta,\ldots,0\) give \(6\times133=798\) coordinates.
Writing \(\mathcal U_{\rm hist}\subset(\mathbb R^{133})^6\) for the space of
these histories and \(\mathcal H=\{0.5,1,1.5,2,2.5,3\}\) for the forecast
horizons in hours, we estimate the operator
\begin{equation}
\label{eq:smear-operator}
  \mathcal G_{\rm aer}\colon\mathcal U_{\rm hist}\longrightarrow
       \mathcal P_2(\mathbb R)^{\mathcal H},\qquad
  [\mathcal G_{\rm aer}(u)](h)
  =\underset{\nu\in\mathcal P_2(\mathbb R)}{\arg\min}\,
       \mathbb E\!\left[W_2^2(\mu_{\tau+h},\nu)\mid U_\tau=u\right].
\end{equation}
Its quantile function at \(h\) is
\(Q_{[\mathcal G_{\rm aer}(u)](h)}(p)=
\mathbb E[Q_{\tau+h}(p)\mid U_\tau=u]\).
For example, at a forecast origin of 07:00, the observations from
04:00 to 07:00 give a forecast for the whole distribution in
08:00--08:30 when \(h=1.5\).

Each nonoverlapping six-hour window supplies one input and six observed
response distributions. We use 9,731 windows from 2014--2021 for training,
1,207 from 2022 for validation and 1,103 from 2023 for testing. All six
horizons are observed in each split.

FPS selects 128 training trajectories using \(W_2^2\) averaged over the six horizons.
At {horizon} \(h\), {the anchor for} training origin \(\tau_m\) {is} \(\mu_{\tau_m+h}\).
BDON and E2M use the same dictionary and predict
\begin{equation}
\label{eq:smear-decoder}
  \widehat Q_u(h,p)=\sum_{m=1}^{128}w_m(u,h)\,Q_{\tau_m+h}(p),
  \qquad w_m(u,h)\geq0,\qquad \sum_{m=1}^{128}w_m(u,h)=1 .
\end{equation}
As in {E}quation~\eqref{eq:threegeom-quantile}, one weight vector acts on the whole quantile curve and preserves monotonicity.
Both methods use the same loss and training budget. We {use the}
2022 observations {to select the models} before scoring the forecasts for 2023
(Appendix~\ref{sec:supp-application-fits}).

\ThreeSimPageBreak

Table~\ref{tab:smear-test} compares the six methods at the same forecast
origins. For each horizon \(h\), GFR and LFR regress the measured
distributions \(\mu_{\tau+h}\) on the 798 coordinates of the three-hour
history. DFR takes those coordinates together with \(h\). It reconstructs
the distribution at \(h\) from the same 128 training origins as in
{E}quation~\eqref{eq:smear-decoder}. We select its dimension and bandwidth
on the six-horizon validation forecasts for 2022
(Appendix~\ref{sec:dfr-selection}). Direct quantile DeepONet projects its
forecasts onto the nondecreasing cone.

\begin{table}[!ht]
\centering\small
\begin{tabular}{@{}lcccccc@{}}
\toprule
Method & BDON & E2M & Direct quantile DeepONet & DFR & GFR & LFR\\
\midrule
\(W_2^2\) & \textbf{8.837} & 9.245 & \textbf{8.829} & 11.918 & 10.462 & 10.457 \\
\bottomrule
\end{tabular}
\caption{Mean test \(W_2^2\) on the log particle diameter scale, in units of
\(10^{-3}\). Forecasts use the preceding three-hour history and are scored
over 1,103 windows and six horizons in 2023. GFR and LFR fit each horizon separately using the full three-hour history.}
\label{tab:smear-test}
\end{table}

With the common trajectory dictionary in {E}quation~\eqref{eq:smear-decoder},
BDON has lower \(W_2^2\) than E2M at each of the six forecast horizons.
Its mean error is \(4.42\%\) lower. The paired {mean error} difference is
\(-0.409\) on the table scale, with a 95\% interval of
\([-0.558,-0.266]\) from resampling test weeks
(Appendix~\ref{sec:supp-application-fits}).

BDON {and} direct quantile DeepONet {have similar} prediction
accuracy, with mean \(W_2^2\) {values} of 8.837 and 8.829, respectively.
Before projection, direct quantile DeepONet has crossings at all six
horizons for every test window in each of the three fits. Its raw output
therefore fails to define a valid quantile function. The reported \(W_2^2\) {for direct quantile DeepONet}
is computed after an additional monotone projection.
BDON's barycentric forecast preserves quantile order by construction.
Appendix Table~\ref{tab:supp-aerosol-inputs}
gives the error of each method at each forecast horizon.

\subsection{Voltage-driven covariance trajectories in a nonlinear circuit}
\label{sec:circuit-real}

{Given} the complete applied voltage segment{,} we predict the local variance of
the circuit output and its covariance with a delayed value. The parallel
Wiener--Hammerstein benchmark records input and output voltages on a physical
circuit with two nonlinear branches \citep{schoukens2015parametric,schoukens2020circuitdata}.
At each of five root-mean-square (RMS) drive amplitudes, twenty random-phase
multisine waveforms were each recorded for two periods.
{{Each} multisine combines sinusoidal components at several frequencies
with random phases. The five nominal RMS levels are
\(0.100,0.325,0.550,0.775,1.000\)~V.}
We {divide the recordings into}
nonoverlapping 96-sample segments. In a segment starting at \(b\), the input
is the average {over the two recorded periods of the applied waveform},
\(u_b(s)=\{u^{(1)}(b+s)+u^{(2)}(b+s)\}/2\), \(s=0,\ldots,95\).
{Thus \(u_b\) is a sampled input-voltage curve, measured in volts.
The relative sample position \(s\) corresponds to time \(s/f_s\) seconds,
where \(f_s=78{,}125\)~Hz.}

The query \((t,\ell)\) specifies a center
\(t\in\mathcal T=\{36,44,52,60,68,76,84\}\) and a lag
\(\ell\in\mathcal L=\{1,4,8\}\), in samples. Write \(I_t=\{t-8,\ldots,t+8\}\),
\(v_r^{(j)}=(y^{(j)}(b+r),y^{(j)}(b+r-\ell))^\top\) and
\(\bar v^{(j)}=17^{-1}\sum_{r\in I_t}v_r^{(j)}\). The measured response
averages the local output covariance over the two recorded periods,
\begin{equation}
 C_b(t,\ell)=\frac{1}{2}\sum_{j=1}^{2}\frac{1}{16}
       \sum_{r\in I_t}(v_r^{(j)}-\bar v^{(j)})(v_r^{(j)}-\bar v^{(j)})^\top .
 \label{eq:circ-target}
\end{equation}
The diagonal entries are the present and delayed output variances. The
off-diagonal entry is their signed covariance. All measured matrices are
positive definite. Let \((U,C)\) denote the applied waveform and measured
covariance field of a random segment. On the input support
\(\mathcal U_{\rm circ}\subset\mathbb R^{96}\), the conditional Power-half
mean defines the operator
\begin{equation}
\begin{aligned}
 \mathcal G_{\rm circ}&\colon\mathcal U_{\rm circ}\longrightarrow
      (\mathbb S^2_{++})^{\mathcal T\times\mathcal L},\\
 [\mathcal G_{\rm circ}(u)](t,\ell)
   &=\underset{P\in\mathbb S^2_{++}}{\arg\min}\,
     \mathbb E\!\left[d_{1/2}^2\{C(t,\ell),P\}\mid U=u\right]
   =\left(\mathbb E\!\left[C(t,\ell)^{1/2}\mid U=u\right]\right)^2 .
\end{aligned}
\label{eq:circ-operator}
\end{equation}
Equation~\eqref{eq:circ-target} averages within a measured segment. Equation~\eqref{eq:circ-operator}
averages roots conditional on the waveform and squares the mean as in {E}quation~\eqref{eq:threegeom-spd}.
One fitted operator serves all 21 queries. The full-input methods {receive the segment's} 96
voltages, seven local standard deviations and 21 local lag covariances
computed on the same windows. Denote this vector of 124 waveform features by \(v_b\).
{The additional 28 features are computed from \(u_b\) alone.}

In the split used for independent testing, 256 of the 8,450 training
segments retain all 21 measured covariances. Each remaining segment supplies
only the three lags at one center, giving 16.9\% of {the labels available on the full training query grid}.
Evaluation uses all 21 queries. From the fully labeled segments, FPS selects
128 fields. At query \((t,\ell)\) the \(m\)th anchor is the covariance
\(A_m(t,\ell)=C_{b_m}(t,\ell)\) of the same training segment \(b_m\). At \((68,4)\), we use the same 128 training segments as at
\((60,4)\), with the covariance window centered eight samples later
within each segment.
As in {E}quation~\eqref{eq:threegeom-spd}, BDON and E2M use the same roots
and assign one weight to each matrix,
\begin{equation}
 \widehat C_u(t,\ell)=
   \left[\sum_{m=1}^{128}w_m(u,t,\ell)A_m(t,\ell)^{1/2}\right]^2 ,
 \qquad w_m\geq 0,\quad \sum_m w_m=1 .
 \label{eq:circ-decoder}
\end{equation}

BDON combines the waveform and query through separate encoders. E2M
encodes them jointly \citep{zhou2026end}. Direct DeepONet predicts a
Cholesky factor of the matrix square root. DFR uses
\((v_b,\widetilde t,\widetilde{\log_2\ell})\in\mathbb R^{126}\) to predict
the coordinates of one measured covariance, with each query coordinate
rescaled to \([-1,1]\). Its local decoder uses the same 128 fully labeled
segments as BDON and E2M and reads their matrices at \((t,\ell)\).
GFR and LFR regress roots on \(v_b\) separately at each center and lag,
using every training segment with an {observed} label there. Thus each method
has access to the same {waveform measurements and observed response labels}. We {select tuning parameters using held-out}
excitations (Appendices~\ref{sec:circuit-dfr-selection}
and~\ref{sec:supp-application-fits}).

BDON has the smallest error among the six methods in every fold when
whole excitations are held out. Across 16,900 segments its pooled error is
43.3\% below E2M's (\(4.274\) versus \(7.539\) in \(10^{-3}\,\mathrm V^2\),
Appendix Table~\ref{tab:circ-folds}). Table~\ref{tab:circ-independent}
{reports their errors} on separately recorded drives from the same circuit.
Five new multisine drives supply 845 segments, and one filtered Gaussian
drive of increasing amplitude supplies 164.

\begin{table}[!htb]
\centering\small\setlength{\tabcolsep}{3.8pt}
\begin{tabular}{@{}lrrrrrr@{\hspace{8pt}}r@{}}
\toprule
& \multicolumn{6}{c}{New multisines, nominal drive amplitude (V RMS)}
& \multicolumn{1}{c}{Growing} \\
\cmidrule(lr){2-7}
Method & Overall & 0.100 & 0.325 & 0.550 & 0.775 & 1.000 & Gaussian \\
\midrule
BDON & \textbf{4.757} & \textbf{0.256} & \textbf{1.106} & \textbf{3.301} & \textbf{6.475} & \textbf{12.647} & \textbf{8.813} \\
E2M & 8.683 & 0.381 & 2.415 & 6.590 & 12.934 & 21.096 & 14.121 \\
Direct DeepONet & 13.642 & 0.528 & 4.160 & 11.545 & 20.659 & 31.315 & 21.173 \\
DFR & 16.339 & 1.977 & 5.857 & 14.366 & 24.831 & 34.662 & 23.890 \\
\addlinespace[2pt]
GFR & 18.083 & 1.147 & 6.142 & 15.442 & 26.168 & 41.516 & 9,733.274 \\
LFR & 16.041 & 0.834 & 5.566 & 13.728 & 23.102 & 36.973 & 12,466.484 \\
\bottomrule
\end{tabular}
\caption{Mean squared Power-half errors (\(10^{-3}\,\mathrm V^2\)) on independent
drives. Overall pools the five new multisines. The Gaussian drive is scored
separately. GFR and LFR
use the waveform features and the available training labels at each center--lag pair.}
\label{tab:circ-independent}
\end{table}

\FloatBarrier
BDON gives the lowest overall error on both the new multisines and the
Gaussian drive, \(45.2\%\) and \(37.6\%\) below E2M, respectively.
BDON also has the smallest error at each of the five multisine amplitudes.
The Gaussian drive reaches 1.39~V RMS over {the final 10\% of its duration}, beyond the highest
nominal training amplitude of 1.00~V. GFR and LFR both have larger errors
on this drive than on the new multisines. At each query both methods extrapolate
from the waveform features of the training segments labeled there.

\section{Discussion}
\label{sec:conclusion}

{The proposed BDON combines} separate input and query representations with a
shared trajectory dictionary and Fr\'echet-barycentric decoding
{to predict metric-space-valued response trajectories}.
Under the stated Hadamard and network assumptions, we establish
well-posedness and universal approximation, {with error bounds governed
by dictionary coverage}.

With the same trajectory dictionary and Fr\'echet decoder, BDON has
lower mean prediction error than E2M in both simulations and both applications.
In the aerosol application, direct quantile DeepONet has
slightly smaller overall Wasserstein error, while BDON remains competitive
and preserves quantile order without projection (Table~\ref{tab:smear-test}).

{Prediction at an unobserved} query requires {evaluating or reconstructing} the anchor objects at that query.
{In the midpoint study,} direct evaluation of the weight networks
and interpolation of corner predictions have similar errors in the interior
(Table~\ref{tab:moving-midpoints}). {Prediction} accuracy {at unobserved} locations
thus also depends on how the dictionary trajectories are reconstructed.

{This dependence motivates future research on} adaptive dictionary selection to balance
approximation accuracy and reconstruction cost.
{A complementary direction is to extend} the error decomposition in
{E}quation~\eqref{eq:explicit-error-accounting}
{to account for finite training data and optimization error alongside}
network approximation, dictionary coverage, {trajectory} reconstruction and numerical decoding.
Quantifying {how these errors depend} on the number of training inputs,
dictionary size and observation resolution would help guide the joint choice
of dictionary and network capacity.

\protected\long\def\VnineEndOld#1{\begingroup\color{blue}%
\hypersetup{linkcolor=blue,citecolor=blue,urlcolor=blue}#1\endgroup}
\protected\long\def\VnineEndNew#1{\begingroup\color{red}%
\hypersetup{linkcolor=red,citecolor=red,urlcolor=red}(#1)\endgroup}

\protected\long\def\VnineEndIssue#1#2{\par\smallskip\noindent\begingroup
\color{green!45!black}\small
\hypersetup{linkcolor=green!45!black,citecolor=green!45!black,urlcolor=green!45!black}%
\begin{CJK*}{UTF8}{gbsn}\textbf{#1}\enspace 审阅问题：#2\end{CJK*}%
\par\endgroup\nobreak\smallskip\noindent}

\appendix
\section{Proofs}
\label{app:proofs}

We first establish four tools: finite-barycenter geometry, shared
finite-sensor logit density, continuous local weights, and softmax-to-decoder
error transfer. We then use these tools to prove the main results.
All statements allow $M=1$, repeated
anchors, and zero simplex coordinates. No compactness of bounded subsets
of the Hadamard space is used.

\Needspace{6\baselineskip}
\subsection{Finite-barycenter geometry}
\label{app:wellposed-barycentric-decoder}

We begin with a minimization result that will be used for both finite
and population Fr\'echet functionals.
Let $\gamma_{z,z'}:[0,1]\to\Om$ be the constant-speed geodesic from $z$
to $z'$. The squared-distance convexity inequality is
\[
 \dOm^2(a,\gamma_{z,z'}(s))
 \leq(1-s)\dOm^2(a,z)+s\dOm^2(a,z')-s(1-s)\dOm^2(z,z').
\]
More generally, suppose a finite, continuous functional $J:\Om\to\R$
is bounded below and satisfies, for every $z,z'\in\Om$ and $s\in[0,1]$,
\[
 J(\gamma_{z,z'}(s))
 \leq(1-s)J(z)+sJ(z')-s(1-s)\dOm^2(z,z').
\]
Then $J$ has a unique minimizer $b$, and
\begin{equation}
 J(y)\geq J(b)+\dOm^2(y,b).
 \label{eq:app-variance-inequality}
\end{equation}

\begin{proof}[Proof of the minimization result]
\emph{Existence.} Let $j=\inf_{z\in\Om}J(z)\in\R$ and choose
$z_n$ such that $j\leq J(z_n)\leq j+1/n$. At the midpoint,
\begin{align*}
 j&\leq J(\gamma_{z_n,z_k}(1/2))
 \leq\tfrac12J(z_n)+\tfrac12J(z_k)-\tfrac14\dOm^2(z_n,z_k),\\
 \dOm^2(z_n,z_k)
 &\leq2\{J(z_n)-j\}+2\{J(z_k)-j\}
 \leq\frac2n+\frac2k.
\end{align*}
Thus $(z_n)$ is Cauchy. Completeness supplies $b\in\Om$ with $z_n\to b$,
and continuity gives $J(b)=\lim_nJ(z_n)=j$.

\emph{Uniqueness.} If $b'$ also minimizes $J$, then
\[
 j\leq J(\gamma_{b,b'}(1/2))
 \leq j-\tfrac14\dOm^2(b,b'),
\]
so $b=b'$.

\emph{Variance inequality.} Fix $y\in\Om$ and $0<s<1$. Minimality and
strong convexity imply
\begin{align*}
 J(b)&\leq J(\gamma_{b,y}(s))
 \leq(1-s)J(b)+sJ(y)-s(1-s)\dOm^2(b,y),\\
 J(y)-J(b)&\geq(1-s)\dOm^2(b,y).
\end{align*}
Letting $s\downarrow0$ proves \cref{eq:app-variance-inequality}.
\end{proof}

We use this result for finite Fr\'echet functionals below and for the
population functional in \cref{app:conditional-operator}; in each case
its hypotheses are checked before applying it.

\begin{proof}[Proof of Proposition~\ref{prop:wellposed}]
We first establish the barycenter map on $\simplex\times\Om^M$ and then
compose it with the continuous weights and anchor trajectories.

For $\bw\in\simplex$ and $a_1,\ldots,a_M\in\Om$, define
\[
 \Phi(z)=\sum_{m=1}^M w_m\dOm^2(z,a_m).
\]
This functional is finite, continuous, and nonnegative. Multiplying the
squared-distance convexity inequality by $w_m$, summing, and using $\sum_mw_m=1$ gives
\[
 \Phi(\gamma_{z,z'}(s))
 \leq(1-s)\Phi(z)+s\Phi(z')-s(1-s)\dOm^2(z,z').
\]
The minimization result therefore yields a unique barycenter $b$ and
$\Phi(y)\geq\Phi(b)+\dOm^2(y,b)$ for every $y\in\Om$.

To establish joint continuity, suppose $(\bw^{(n)},a_1^{(n)},\ldots,a_M^{(n)})\to
(\bw,a_1,\ldots,a_M)$ in $\simplex\times\Om^M$, and write
\[
 \Phi_n(z)=\sum_{m=1}^M w_m^{(n)}\dOm^2(z,a_m^{(n)}),\qquad
 \Phi(z)=\sum_{m=1}^M w_m\dOm^2(z,a_m),
\]
with minimizers $b_n,b$. The variance inequality at $a_1$ gives
\[
 \dOm^2(b_n,a_1)
 \leq\Phi_n(a_1)-\Phi_n(b_n)
 \leq\Phi_n(a_1)
 \leq\max_m\dOm^2(a_1,a_m^{(n)}).
\]
The last quantity is uniformly bounded, since each of the finitely many
support sequences converges. Hence a bounded ball $B$ contains
$b,b_n,a_m,a_m^{(n)}$ for all $m,n$. Choose a finite $L$ bounding
$\dOm(z,a_m)$ and $\dOm(z,a_m^{(n)})$ for all $z\in B,m,n$.
For such $z$, split the difference as
\begin{align*}
 \Phi_n(z)-\Phi(z)
 &=\sum_m(w_m^{(n)}-w_m)\dOm^2(z,a_m^{(n)})\\
 &\quad+\sum_mw_m\{\dOm^2(z,a_m^{(n)})-\dOm^2(z,a_m)\}.
\end{align*}
The difference-of-squares identity and the reverse triangle inequality give
\begin{align*}
 |\dOm^2(z,a_m^{(n)})-\dOm^2(z,a_m)|
 &\leq\{\dOm(z,a_m^{(n)})+\dOm(z,a_m)\}\dOm(a_m^{(n)},a_m)\\
 &\leq2L\dOm(a_m^{(n)},a_m).
\end{align*}
Consequently,
\[
 \sup_{z\in B}|\Phi_n(z)-\Phi(z)|
 \leq L^2\|\bw^{(n)}-\bw\|_1
       +2L\max_m\dOm(a_m^{(n)},a_m)\longrightarrow0.
\]
Minimality of $b$ and the variance inequality for $\Phi_n$ imply
\begin{align*}
 \dOm^2(b_n,b)&\leq\Phi_n(b)-\Phi_n(b_n)\\
 &=\{\Phi_n(b)-\Phi(b)\}+\{\Phi(b)-\Phi(b_n)\}
   +\{\Phi(b_n)-\Phi_n(b_n)\}\\
 &\leq2\sup_{z\in B}|\Phi_n(z)-\Phi(z)|\longrightarrow0.
\end{align*}
The middle term is nonpositive because $b$ minimizes $\Phi$, and both
$b,b_n$ lie in $B$. Thus $b_n\to b$. Since $\simplex\times\Om^M$ is a
metric space, sequential continuity proves joint continuity. This
argument does not require $B$ to be compact or the weights to be positive.

Continuity of the output trajectories now follows by composition.
By the assumptions of the proposition, the map
\[
 (u,t)\longmapsto(\bpi(u,t),A_1(t),\ldots,A_M(t))
 \in\simplex\times\Om^M
\]
is continuous. Composing it with the jointly continuous barycenter map
proves that
\[
 (u,t)\longmapsto
 \Bary_\Om\{\bpi(u,t);A_1(t),\ldots,A_M(t)\}
\]
is single-valued and continuous. Fixing $u$ gives a member of
$C(\cT;\Om)$. All operations in the admissible weight network, including
finite point evaluation, are continuous, so its predictions satisfy this
conclusion. The proof covers $M=1$, repeated anchors, and zero weights.
\end{proof}

We will also use the continuity of evaluation on the trajectory space.
The evaluation map $(v,t)\mapsto v(t)$ is continuous under the supremum
metric, since for $(v_n,t_n)\to(v,t)$,
\[
 \dOm(v_n(t_n),v(t))\leq\dinfty(v_n,v)+\dOm(v(t_n),v(t))\longrightarrow0.
\]
Consequently, (A2) and (A4) give a nonempty compact trajectory range
$\mathcal X=\cG(\cK)$, and (A1) also makes $F(u,t)=\cG(u)(t)$ continuous
with compact pointwise range. Conversely, a continuous $F$ on compact
$\cK\times\cT$ is uniformly continuous. Given $\epsilon>0$, choose
$\delta>0$ so that
\[
 \|u-u'\|_\infty<\delta
 \quad\Longrightarrow\quad
 \dOm(F(u,t),F(u',t))<\epsilon/2
 \quad\text{for every }t\in\cT.
\]
Taking the supremum in $t$ gives
$\dinfty(F(u,\cdot),F(u',\cdot))\leq\epsilon/2<\epsilon$.
Thus $u\mapsto F(u,\cdot)$ is continuous in $\dinfty$.

When the support points are fixed, the dependence on the weights
admits the following uniform bound.
\label{app:finite-dictionary-weight-stability}
\begin{lemma}[Finite-dictionary stability in the weights]
\label{lem:weight-stability}
Let $(\Om,\dOm)$ be a Hadamard space, let $M\geq1$, and fix
$a_1,\ldots,a_M\in\Om$. Define
$D_{\cA}:=\max_{1\leq i,j\leq M}\dOm(a_i,a_j)$.
For every $\bw,\bv\in\simplex$,
\begin{equation*}
 \dOm\!\left(\Bary_\Om(\bw;a_1,\ldots,a_M),
                 \Bary_\Om(\bv;a_1,\ldots,a_M)\right)
 \leq2D_{\cA}\|\bw-\bv\|_1.
\end{equation*}
Consequently, the finite-dictionary barycenter map is Lipschitz, and hence
uniformly continuous, on $\simplex$ equipped with the $\ell_1$ metric.
\end{lemma}

\begin{proof}
Let $\Phi_{\bw},\Phi_{\bv}$ be the two finite Fr\'echet functionals and
$b_{\bw},b_{\bv}$ their minimizers. If $D_{\cA}=0$, all anchors and both
barycenters coincide. Otherwise the variance inequality gives
$\dOm^2(b_{\bw},a_1)\leq\Phi_{\bw}(a_1)\leq D_{\cA}^2$, and likewise
for $b_{\bv}$. Both barycenters are therefore within $2D_{\cA}$ of each
$a_m$. Set $r=\dOm(b_{\bw},b_{\bv})$ and apply the variance inequality
to each functional at the other minimizer:
\begin{align*}
 r^2&\leq\Phi_{\bw}(b_{\bv})-\Phi_{\bw}(b_{\bw}),\\
 r^2&\leq\Phi_{\bv}(b_{\bw})-\Phi_{\bv}(b_{\bv}).
\end{align*}
Moreover, for every $m$,
\begin{align*}
 |\dOm^2(b_{\bv},a_m)-\dOm^2(b_{\bw},a_m)|
 &\leq\{\dOm(b_{\bv},a_m)+\dOm(b_{\bw},a_m)\}
       \dOm(b_{\bv},b_{\bw})\\
 &\leq4D_{\cA}r.
\end{align*}
Adding the two variance inequalities and applying this bound yields
\begin{align*}
 2r^2
 &\leq\sum_m(w_m-v_m)
       \{\dOm^2(b_{\bv},a_m)-\dOm^2(b_{\bw},a_m)\}\\
 &\leq\sum_m|w_m-v_m|
       |\dOm^2(b_{\bv},a_m)-\dOm^2(b_{\bw},a_m)|\\
 &\leq4D_{\cA}r\|\bw-\bv\|_1.
\end{align*}
Divide by $2r$ when $r>0$; for $r=0$ the bound is immediate.
\end{proof}

\subsection{Shared vector-valued finite-sensor density}
\label{app:shared-vector-density}

For fixed $M$, let $\mathcal Z_M$ be the union over all finite sensor sets,
feature dimensions, network widths, and parameters of maps
\begin{equation}
    \bz_\theta(u,t)
    =C_\theta\!\left[
       \bb_\theta\{E_q(u)\}\odot\btau_\theta(t)
      \right]+c_\theta.
    \label{eq:logit-class}
\end{equation}

\begin{lemma}[Shared vector-valued DeepONet density]
\label{lem:vector-density}
Under Assumption~\ref{ass:main}(A1), (A2), and (A5), for every fixed
$M\geq1$, every continuous map
$\bz^*:\cK\times\cT\to\R^M$, and every $\eta>0$, there exist finite
integers $q,R\geq1$, sensors $x_1,\ldots,x_q\in\cD$, and network
parameters $\theta$ such that the function in \eqref{eq:logit-class}
satisfies
\[
 \sup_{(u,t)\in\cK\times\cT}
 \|\bz_\theta(u,t)-\bz^*(u,t)\|_\infty<\eta.
\]
\end{lemma}

\begin{proof}
We first approximate scalar targets and then assemble their shared features.

To approximate scalar functions of the input, we use finite point
evaluations. For $X=(x_1,\ldots,x_q)$, the evaluation map $E_X(u)=(u(x_1),\ldots,u(x_q))$
is continuous, since
\[
 \|E_X(u)-E_X(v)\|_2^2
 =\sum_{j=1}^q\|u(x_j)-v(x_j)\|_2^2
 \leq q\|u-v\|_\infty^2.
\]
Hence $E_X(\cK)$ is compact. Let $\mathcal C_{\mathrm{cyl}}$ be the set of continuous
cylinder functions $g\circ E_X$, with finite $X$ and $g\in C(E_X(\cK))$.
To check the algebra property, take $f_i=g_i\circ E_{X_i}$, $i=1,2$,
and let $X=X_1\cup X_2$. Coordinate projections $P_i$ satisfy
$E_{X_i}=P_i\circ E_X$, and thus
\[
 f_1+f_2=(g_1\circ P_1+g_2\circ P_2)\circ E_X,
 \qquad
 f_1f_2=\{(g_1\circ P_1)(g_2\circ P_2)\}\circ E_X.
\]
The functions inside the parentheses are continuous on $E_X(\cK)$.
The algebra contains constants. If $u\neq v$, some $x\in\cD$ and
component $k$ satisfy $u_k(x)\neq v_k(x)$, so the cylinder
$u\mapsto u_k(x)$ separates them.
The real Stone--Weierstrass theorem on compact Hausdorff $\cK$ gives density
of $\mathcal C_{\mathrm{cyl}}$ in $C(\cK)$ under the supremum norm.

To include dependence on the query location, consider products of
input and query functions. Finite sums $\sum_{r=1}^R f_r(u)\chi_r(t)$, with $f_r\in C(\cK)$ and
$\chi_r\in C(\cT)$, form an algebra containing constants and separating
pairs in $\cK\times\cT$: use a function of $u$ alone when inputs differ,
or a coordinate of $t$ when queries differ. Stone--Weierstrass on the
compact product gives density of these sums.

Fix $h\in C(\cK\times\cT)$ and $\xi>0$. Select a finite sum such that
\[
 \left\|h-\sum_{r=1}^R f_r\chi_r\right\|_{\infty,\cK\times\cT}
 <\frac\xi3.
\]
Here and below the subscript on a supremum norm specifies its domain.
For each $r$, set
\[
 Q_r=\|\chi_r\|_{\infty,\cT},\qquad
 \alpha_r=\frac{\xi}{9R(1+Q_r)},
\]
and choose a cylinder $\widetilde f_r$ with
$\|f_r-\widetilde f_r\|_{\infty,\cK}<\alpha_r$.
Take the finite union $X$ of their sensor sets. Using the coordinate
projections just constructed, write
\[
 \widetilde f_r(u)=G_r(E_X(u)),\qquad
 G_r\in C(E_X(\cK)).
\]

On any compact $S\subset\R^d$, finite linear combinations of the units
$\sigma(a^\top x+b)$ and constants are uniformly dense under (A5)
\citep{leshno1993multilayer}. To apply the ambient-space theorem when
$S$ has empty interior, first approximate the target on $S$ by polynomial
restrictions using Stone--Weierstrass, then approximate that polynomial on
an enclosing full-dimensional cube, and restrict back to $S$. Thus neither
convexity nor positive Lebesgue measure of $S$ is required. On that cube,
the polynomial and neural approximant are continuous, so an essential
supremum bound is also an ordinary supremum bound.

Apply this finite-dimensional approximation result to each $G_r$ on
$E_X(\cK)$ and choose a scalar neural combination $b_r$ with
\[
 \sup_{x\in E_X(\cK)}|b_r(x)-G_r(x)|<\alpha_r.
\]
Equivalently,
$\|b_r\circ E_X-\widetilde f_r\|_{\infty,\cK}<\alpha_r$.
Set
\[
 L_r=\|\widetilde f_r\|_{\infty,\cK}+\alpha_r,\qquad
 \beta_r=\frac{\xi}{9R(1+L_r)}.
\]
Then $\|b_r\|_{\infty,E_X(\cK)}\leq L_r$. Choose a scalar neural
combination $\tau_r$ on $\cT$ satisfying
\[
 \sup_{t\in\cT}|\tau_r(t)-\chi_r(t)|<\beta_r.
\]
The three approximation contributions are exposed by the identity
\begin{align*}
 f_r(u)\chi_r(t)-b_r(E_X(u))\tau_r(t)
 &=[f_r(u)-\widetilde f_r(u)]\chi_r(t)\\
 &\quad+[\widetilde f_r(u)-b_r(E_X(u))]\chi_r(t)\\
 &\quad+b_r(E_X(u))[\chi_r(t)-\tau_r(t)].
\end{align*}
Taking the supremum and then summing yields
\begin{align*}
 \left\|h-\sum_r b_r(E_X(\cdot))\tau_r(\cdot)\right\|_{\infty,\cK\times\cT}
 &<\frac{\xi}{3}
   +\sum_r(2\alpha_r Q_r+L_r\beta_r)\\
 &\leq\frac\xi3+\frac{2\xi}{9}+\frac\xi9
 =\frac{2\xi}{3}<\xi.
\end{align*}

To realize this approximation in the declared network class, expand
the scalar combinations as
\[
 b_r(x)=\sum_{j=0}^{J_r}a_{rj}\psi_{rj}(x),\qquad
 \tau_r(t)=\sum_{k=0}^{K_r}d_{rk}\varphi_{rk}(t),
\]
where $\psi_{r0}=\varphi_{r0}=1$ and the other factors are allowed
scalar hidden-unit outputs. Their product sum equals
\[
 \sum_{r=1}^R\sum_{j=0}^{J_r}\sum_{k=0}^{K_r}
 a_{rj}d_{rk}\psi_{rj}(E_X(u))\varphi_{rk}(t).
\]
Flattening the finite index set $(r,j,k)$ gives a representation
$\sum_j c_j\psi_j(E_X(u))\varphi_j(t)$ with allowed branch and trunk
coordinates. Assumption (A5) permits their finite concatenation, including
repeated or constant coordinates; the coefficients belong in the affine
output layer. This step does not assume an additional affine output convention
for the branch or trunk.

For a vector-valued target, apply this scalar construction to each
$z_m^*$ with tolerance $\eta$.
Let $R_m$ denote the number of expanded terms for coordinate $m$.
Take the union of all coordinate-specific sensors; subnetworks ignore
unused coordinates by zero first-layer weights. Concatenate their expanded
features, indexed by $(m,j)$, into vectors of finite dimension
$R_{\mathrm{tot}}=\sum_{m=1}^M R_m$:
\[
 \bb_\theta(E_X(u))=(\psi_{m,j}(E_X(u)))_{m,j},\qquad
 \btau_\theta(t)=(\varphi_{m,j}(t))_{m,j}.
\]
Choose $c_\theta=0$ and
$C_{\theta,k,(m,j)}=\mathbf1_{\{k=m\}}c_{m,j}$. Then
\begin{align*}
 z_{\theta,k}(u,t)
 &=\bigl[C_\theta\{\bb_\theta(E_X(u))\odot\btau_\theta(t)\}\bigr]_k\\
 &=\sum_{j=1}^{R_k}c_{k,j}\psi_{k,j}(E_X(u))\varphi_{k,j}(t).
\end{align*}
This is exactly the scalar approximant constructed for $z_k^*$. Since
$M$ is finite,
\[
 \sup_{u,t}\|\bz_\theta(u,t)-\bz^*(u,t)\|_\infty
 =\max_{1\leq k\leq M}\sup_{u,t}|z_{\theta,k}(u,t)-z_k^*(u,t)|
 <\eta.
\]
The lemma's separation dimension is $R=R_{\mathrm{tot}}$.
For input-only targets, the cylinder construction with all trunk
coordinates identically one suffices. This proves the lemma in the shared
architecture of \cref{eq:logit-class}.
\end{proof}

\subsection{Continuous local weights}
\label{app:finite-barycentric-localization}

The local weight construction requires only a metric space.
Let $S$ be a nonempty subset of a metric space $(E,d)$, fix finite centers
$a_1,\ldots,a_M\in E$, and suppose $h=\sup_{x\in S}\min_m d(x,a_m)<r$.
Define
\begin{equation}
 \varphi_m(x)=\frac{(r-d(x,a_m))_+}{\sum_j(r-d(x,a_j))_+}.
 \label{eq:app-local-weight-construction}
\end{equation}
The denominator is bounded away from zero because, for every $x\in S$,
\[
 \sum_j(r-d(x,a_j))_+
 \geq\max_j(r-d(x,a_j))_+
 =r-\min_jd(x,a_j)\geq r-h>0.
\]
Each numerator is continuous and nonnegative, and division gives
\[
 \sum_m\varphi_m(x)=1,\qquad
 \varphi_m(x)>0\ \Longrightarrow\ d(x,a_m)<r.
\]
Thus $\boldsymbol\varphi:S\to\simplex$ is continuous. Only metric
distances are used here; $E$ need not be Hadamard.

\begin{lemma}[Finite barycentric localization]
\label{lem:bary-localization}
Let $\varnothing\neq\cR\subset\Om$ be compact and let $(\Om,\dOm)$ be a
Hadamard space. For every $\rho>0$, there exist a finite integer $M\geq1$,
anchors $a_1,\ldots,a_M\in\cR$, and a continuous map
$\bw^*:\cR\to\simplex$ such that
\[
 \sup_{y\in\cR}\dOm\!\left(
 y,\Bary_\Om\{\bw^*(y);a_1,\ldots,a_M\}\right)<\rho.
\]
\end{lemma}

\begin{proof}
Compactness supplies $a_1,\ldots,a_M\in\cR$ such that
\[
 \cR\subset\bigcup_{m=1}^M B_\Om(a_m,\rho/4),\qquad
 \sup_{y\in\cR}\min_m\dOm(y,a_m)\leq\rho/4<\rho/2.
\]
Use
\cref{eq:app-local-weight-construction} with $r=\rho/2$ and
$\bw^*=\boldsymbol\varphi$. This is a continuous simplex map. Define
\[
 \Phi_y(z)=\sum_mw_m^*(y)\dOm^2(z,a_m),\qquad
 b_y=\Bary_\Om(\bw^*(y);a_1,\ldots,a_M).
\]
The variance inequality and $\Phi_y(b_y)\geq0$ imply
\begin{align*}
 \dOm^2(y,b_y)
 &\leq\Phi_y(y)-\Phi_y(b_y)\leq\Phi_y(y)\\
 &=\sum_{m:w_m^*(y)>0}w_m^*(y)\dOm^2(y,a_m)
 <\frac{\rho^2}{4}\sum_mw_m^*(y)=\frac{\rho^2}{4}.
\end{align*}
The strict inequality holds because every positively weighted anchor
lies within $\rho/2$ of $y$. Therefore
\[
 \sup_{y\in\cR}\dOm(y,b_y)\leq\rho/2<\rho.
\]
The smaller localization radius ensures that taking a supremum does not
lose the strict margin required in the conclusion.
\end{proof}

\begin{remark*}[Trajectory-distance variant]
For compact $S\subset(C(\cT;\Om),\dinfty)$, the same construction
applies to continuous centers $A_m$, not necessarily in $S$, with coverage
$h<r$. In this case its weights use trajectory distances:
\[
 \varphi_m(v)=\frac{(r-\dinfty(v,A_m))_+}
 {\sum_j(r-\dinfty(v,A_j))_+}.
\]
For every positive weight and every $t\in\cT$,
$\dOm(v(t),A_m(t))\leq\dinfty(v,A_m)<r$.
The variance inequality in $\Om$ therefore gives
\begin{equation}
 \dOm^2\!\left(v(t),
  \Bary_\Om\{\boldsymbol\varphi(v);A_1(t),\ldots,A_M(t)\}\right)
 \leq\sum_m\varphi_m(v)\dOm^2(v(t),A_m(t))<r^2.
 \label{eq:app-trajectory-localization}
\end{equation}
This does not assert that the trajectory-sup space is Hadamard.
Composition with continuous $u\mapsto\cG(u)\in S$ produces continuous
input-only weights with uniform reconstruction residual at most $r$.
\end{remark*}

\subsection{A single softmax and decoder transfer argument}
\label{app:softmax-transfer}

\begin{lemma}[Regularization and uniform transfer]
\label{lem:softmax-transfer}
Let $\Om$ be Hadamard, let $\cK$ be a nonempty topological space, let
$\cT$ be nonempty and compact, and fix
$A_1,\ldots,A_M\in C(\cT;\Om)$ and a continuous map
$\bw:\cK\times\cT\to\simplex$. Set
$B_t(\bv)=\Bary_\Om(\bv;A_1(t),\ldots,A_M(t))$ and
$D_M=\max_{t,i,j}\dOm(A_i(t),A_j(t))<\infty$.
For $\delta>0$, let $w_m^\delta=(w_m+\delta)/(1+M\delta)$ and
$\boldsymbol\ell^\delta=\log\bw^\delta$ coordinatewise. Then
$\boldsymbol\ell^\delta$ is continuous,
$\softmax(\boldsymbol\ell^\delta)=\bw^\delta$, and
\begin{equation}
 \sup_{u,t}\|\bw^\delta-\bw\|_1\leq\frac{2M\delta}{1+M\delta},\qquad
 \|\softmax(z)-\softmax(z')\|_1\leq2\|z-z'\|_\infty.
 \label{eq:app-softmax-global-lipschitz}
\end{equation}
For $\eta,\zeta\geq0$, let a logit map $z$ satisfy
$\sup_{u,t}\|z-\boldsymbol\ell^\delta\|_\infty\leq\eta$, and let a target
$F:\cK\times\cT\to\Om$ have finite residual
$a=\sup_{u,t}\dOm(F(u,t),B_t(\bw(u,t)))$.
If $\widetilde F:\cK\times\cT\to\Om$ differs from
$B_t(\softmax z(u,t))$ by at most $\zeta$
uniformly, then
\begin{equation}
 \sup_{u,t}\dOm(F(u,t),\widetilde F(u,t))
 \leq a+2D_M\left(2\eta+\frac{2M\delta}{1+M\delta}\right)+\zeta.
 \label{eq:app-transfer-bound}
\end{equation}
If additionally (A1), (A2), and (A5) hold, then for every $\tau>0$ an
admissible finite logit network has exact barycentric output with uniform
error less than $a+\tau$.
\end{lemma}

\begin{proof}
We first control the weight error, then transfer it through the fixed
dictionary, and finally choose a finite network for the desired tolerance.

Each $w_m^\delta\geq\delta/(1+M\delta)>0$, and the coordinates sum to
one. Thus each logarithm is continuous, and
\[
 [\softmax(\boldsymbol\ell^\delta)]_m
 =\frac{\exp(\log w_m^\delta)}{\sum_j\exp(\log w_j^\delta)}
 =w_m^\delta.
\]
Moreover,
\[
 \|\bw^\delta-\bw\|_1
 =\frac{\delta}{1+M\delta}\sum_m|1-Mw_m|
 \leq\frac{2M\delta}{1+M\delta}.
\]
To control the effect of logit approximation, we bound the derivative
of softmax. For $p=\softmax(z)$ and a direction $h\in\R^M$, differentiation gives
\[
 (D\softmax(z)h)_m=p_m\left(h_m-\sum_jp_jh_j\right).
\]
Since $p\in\simplex$,
\begin{align*}
 \|D\softmax(z)h\|_1
 &\leq\sum_mp_m|h_m|+\sum_mp_m\sum_jp_j|h_j|\\
 &\leq2\|h\|_\infty.
\end{align*}
Integrating along $z'+s(z-z')$, $0\leq s\leq1$, yields
\begin{align*}
 \|\softmax(z)-\softmax(z')\|_1
 &\leq\int_0^1
 \|D\softmax(z'+s(z-z'))(z-z')\|_1\,ds\\
 &\leq2\|z-z'\|_\infty.
\end{align*}
In particular, if $p(u,t)=\softmax(z(u,t))$, then at every $(u,t)$,
\begin{align*}
 \|p-\bw\|_1
 &\leq\|\softmax(z)-\softmax(\boldsymbol\ell^\delta)\|_1
       +\|\bw^\delta-\bw\|_1\\
 &\leq2\eta+\frac{2M\delta}{1+M\delta}.
\end{align*}

This weight bound yields a response-error bound through barycenter
stability. Continuity of the finite dictionary and compactness of $\cT$ give
$D_M<\infty$. Lemma~\ref{lem:weight-stability} applies at each $t$
with support diameter at most $D_M$. Suppressing the common arguments
$(u,t)$ in the weights, the triangle inequality gives
\begin{align*}
 \dOm(F(u,t),\widetilde F(u,t))
 &\leq\dOm(F(u,t),B_t(\bw))
       +\dOm(B_t(\bw),B_t(p))\\
 &\quad+\dOm(B_t(p),\widetilde F(u,t))\\
 &\leq a+2D_M\|\bw-p\|_1+\zeta\\
 &\leq a+2D_M\left(2\eta+\frac{2M\delta}{1+M\delta}\right)+\zeta.
\end{align*}
Taking a supremum proves \cref{eq:app-transfer-bound}.

For the last assertion keep the dictionary and $\bw$ fixed. If $D_M>0$,
one may choose, in order,
\[
 0<\delta<\frac{\tau}{8D_MM},\qquad
 0<\eta<\frac{\tau}{8D_M}.
\]
These choices imply
\[
 2D_M\left(2\eta+\frac{2M\delta}{1+M\delta}\right)
 \leq4D_M\eta+4D_MM\delta<\tau.
\]
Only then apply \cref{lem:vector-density}, under (A1), (A2), and (A5),
to the continuous $\boldsymbol\ell^\delta$ with tolerance $\eta$.
It supplies finite sensors, rank and network widths. With exact decoding
($\zeta=0$), the response-error bound above gives uniform error less
than $a+\tau$.
If $D_M=0$, anchors coincide at every $t$ and the output is independent
of weights; a zero logit output layer suffices. The resulting outputs are continuous
by \cref{prop:wellposed}. Assumption (A4) is not used in this lemma.
\end{proof}

\subsection{Universal approximation}
\label{app:universal-approximation-theorem}

\begin{proof}[Proof of \cref{thm:uat}]
We construct a dictionary and a continuous lifting before applying the
common transfer lemma.

The evaluation argument in \cref{app:wellposed-barycentric-decoder} makes
$F(u,t)=\cG(u)(t)$ continuous, with nonempty compact pointwise range
$\cR=F(\cK\times\cT)$. Fix $\eps>0$ and $0<\rho<\eps$.
Lemma~\ref{lem:bary-localization} provides finite anchors $a_m\in\cR$ and
continuous weights $\bw^*$ on $\cR$ with reconstruction error below $\rho$.
Define the constant anchor trajectories and the pulled-back weights by
\[
 A_m(t)\equiv a_m,\qquad
 \bw(u,t)=\bw^*(F(u,t)).
\]
They are continuous, and their residual satisfies
\[
 a:=\sup_{u,t}\dOm\!\left(F(u,t),
 \Bary_\Om\{\bw(u,t);a_1,\ldots,a_M\}\right)<\rho.
\]

With the dictionary and continuous weights fixed, apply
\cref{lem:softmax-transfer} with this dictionary and weights, exact
decoding, and $\tau=\eps-\rho$. Its hypotheses follow from (A1)--(A3),
(A5), and the construction. It gives a finite model satisfying
\[
 \sup_{u,t}\dOm\!\left(
 \widetilde{\cG}_{\theta,\cA_M}(u)(t),F(u,t)\right)
 <a+(\eps-\rho)<\eps.
\]
The choices are made in the order
\[
 \eps\longrightarrow\rho\longrightarrow(M,\cA_M,D_M,\bw)
 \longrightarrow\delta\longrightarrow\eta
 \longrightarrow(q,R,x_{1:q},\theta);
\]
the zero-diameter case is included in the lemma. Proposition~\ref{prop:wellposed}
ensures continuous output trajectories. All selected anchor trajectories
are constant, proving the final assertion as well.
\end{proof}

\subsection{Uniform transfer under an exact continuous lifting}
\label{app:fixed-dictionary-transfer}

\begin{corollary}[Uniform transfer for a fixed dictionary]
\label{cor:fixed-dictionary}
Let Assumption~\ref{ass:main}(A1), (A2), (A3), and (A5) hold, and fix
$A_1,\ldots,A_M\in C(\cT;\Om)$. Suppose that there exists a continuous map
$\bw^*:\cK\times\cT\to\simplex$ such that
\begin{equation*}
 \cG(u)(t)=\Bary_\Om\{\bw^*(u,t);A_1(t),\ldots,A_M(t)\}
\end{equation*}
for every $(u,t)\in\cK\times\cT$. Then, for every $\eps>0$, a shared
vector-valued DeepONet weight network with this fixed dictionary satisfies
\eqref{eq:uat-conclusion}.
\end{corollary}

\begin{proof}
Use \cref{lem:softmax-transfer} with $\bw=\bw^*$, $F(u,t)=\cG(u)(t)$,
$a=0$, exact decoding, and $\tau=\eps$. It gives a finite model with
\[
 \sup_{u,t}\dOm\!\left(
 \widetilde{\cG}_{\theta,\cA_M}(u)(t),\cG(u)(t)\right)<0+\eps.
\]
Its hypotheses are exactly those stated here; (A4) is not added.
Indeed the lifting and \cref{prop:wellposed}
make $F$ jointly continuous, which on the compact input--query product
also gives continuity of $\cG$ in $\dinfty$ by the evaluation discussion
in \cref{app:wellposed-barycentric-decoder}. This transfers a given lifting;
it does not assert that an arbitrary target admits one for this dictionary.
\end{proof}

\subsection{Fixed-dictionary approximation bounds}
\label{app:dictionary-bounds}
\label{app:fixed-dictionary-obstruction}

\begin{proof}[Proof of \cref{prop:dictionary-bounds}]
Fix $\cA_M=\{A_1,\ldots,A_M\}$ throughout the proof.

By (A2) and (A4), $\mathcal X=\cG(\cK)$ is nonempty and compact in
$\dinfty$. For each $m$, the function
$v\mapsto\dinfty(v,A_m)$ is finite and $1$-Lipschitz.
Its minimum over the finite dictionary is continuous, so $h_M$ is finite
and attained on $\mathcal X$.
Joint continuity of the barycenter map, established in
\cref{prop:wellposed}, makes $(t,\bw)\mapsto B_t(\bw)$ continuous.
For every $t$, the set $\mathcal H_M(t)$ is therefore the nonempty compact
image of $\simplex$.
The admissible model class is nonempty, since one sensor and a zero logit
output layer give uniform weights. That model and the target are continuous on
the compact input--query domain, so $e_M$ is finite.

The lower bound follows because every exact prediction belongs to $\mathcal H_M(t)$.
Consequently, for every admissible model and every $(u,t)$,
\[
 \dOm\!\left(
   \widetilde{\cG}_{\theta,\cA_M}(u)(t),\cG(u)(t)\right)
 \geq
 \operatorname{dist}\!\left(\cG(u)(t),\mathcal H_M(t)\right).
\]
Taking the supremum over $(u,t)$ and then the infimum over the model class
gives the lower bound in \cref{eq:dictionary-approximation-bounds}.

For the upper bound, we construct continuous weights from trajectory
coverage. Let $r>h_M$. For each $u\in\cK$, define
\begin{equation}
 s_m(u)=\bigl(r-\dinfty\{\cG(u),A_m\}\bigr)_+,
 \qquad
 Z_r(u)=\sum_{j=1}^M s_j(u),
 \qquad
 w_{r,m}(u)=\frac{s_m(u)}{Z_r(u)}.
 \label{eq:app-dictionary-local-weights}
\end{equation}
Here $(x)_+=\max\{x,0\}$.
For each $u$, at least one anchor is within $h_M$ of $\cG(u)$ in
$\dinfty$. It follows that
\[
 Z_r(u)\geq r-\min_m\dinfty\{\cG(u),A_m\}
          \geq r-h_M>0.
\]
By (A4), each $s_m$ is continuous.
Hence $\bw_r$ is a continuous simplex-valued map on $\cK$ and,
by setting $\bw_r(u,t)=\bw_r(u)$, on $\cK\times\cT$.
Moreover,
\[
 w_{r,m}(u)>0
 \quad\Longrightarrow\quad
 \dOm\{\cG(u)(t),A_m(t)\}
 \leq\dinfty\{\cG(u),A_m\}<r
 \quad\text{for every }t\in\cT.
\]
With $b_r(u,t)=B_t(\bw_r(u))$, the variance inequality gives
\begin{align*}
 \dOm^2\{\cG(u)(t),b_r(u,t)\}
 &\leq
 \sum_{m=1}^M w_{r,m}(u)
 \left[
   \dOm^2\{\cG(u)(t),A_m(t)\}
   -\dOm^2\{b_r(u,t),A_m(t)\}
 \right]\\
 &\leq
 \sum_{m=1}^M w_{r,m}(u)
     \dOm^2\{\cG(u)(t),A_m(t)\}
 \leq r^2.
\end{align*}
Thus the uniform reconstruction residual
\[
 a_r:=\sup_{u,t}\dOm\{\cG(u)(t),B_t(\bw_r(u))\}
\]
satisfies $a_r\leq r$.
The construction uses distances to all anchors and does not require a
continuous choice of a nearest anchor.

It remains to approximate these weights by a finite network.
Fix $\epsilon>0$ and take $r=h_M+\epsilon/2$.
The continuous dictionary and weights satisfy the hypotheses of
\cref{lem:softmax-transfer}. With exact decoding and
$\tau=\epsilon/2$, that lemma supplies finite sensors and network parameters
such that
\[
 \sup_{u,t}\dOm\!\left(
   \widetilde{\cG}_{\theta,\cA_M}(u)(t),\cG(u)(t)\right)
 <a_r+\epsilon/2\leq h_M+\epsilon.
\]
The dictionary is fixed during this construction.
The regularization and logit tolerances, followed by the finite network,
may depend on $\epsilon$.
It follows that $e_M<h_M+\epsilon$ for every $\epsilon>0$ and hence
$e_M\leq h_M$.
The transfer lemma covers $M=1$ and zero dictionary diameter.
If $h_M=0$, the argument gives $e_M=0$ as an infimum, with no claim that
one finite network attains zero error.
This proves the existence statement and both bounds.
\end{proof}

\subsection{Integrated dictionary reconstruction error}
\label{app:integrated-oracle}

\begin{proof}[Proof of \cref{prop:integrated-oracle}]
Fix the dictionary $\cA_M$ and define
\[
 \Phi(u,t,\bw)
 =\dOm^2\!\left(\cG(u)(t),B_t(\bw)\right).
\]
The joint-evaluation argument in \cref{app:wellposed-barycentric-decoder}
and (A4) imply continuity of $(u,t)\mapsto\cG(u)(t)$.
Joint barycenter continuity, established in the same appendix,
then makes $\Phi$ continuous on the compact product
$\cK\times\cT\times\simplex$.
The minimum over $\bw$ is attained.
For any $(u,t)$ and $(u',t')$,
\[
 |c_M(u,t)-c_M(u',t')|
 \leq
 \sup_{\bw\in\simplex}
 |\Phi(u,t,\bw)-\Phi(u',t',\bw)|.
\]
Uniform continuity of $\Phi$ implies continuity of the minimum value
$c_M$. Thus $c_M$ is bounded and Borel measurable, and
$\mathcal O_M(\nu)$ is finite for every Borel probability measure
$\nu$ on $\cK\times\cT$.

For each $u$, choose an index $m$ minimizing
$\dinfty\{\cG(u),A_m\}$. At the corresponding simplex vertex, the
barycenter is $A_m(t)$.
Therefore, for every $(u,t)$,
\[
 0\leq c_M(u,t)
 \leq\dOm^2\{\cG(u)(t),A_m(t)\}
 \leq h_M^2.
\]
This pointwise bound does not require a measurable choice of $m$.
Since $\nu$ is a probability measure, integration yields
$0\leq\mathcal O_M(\nu)\leq h_M^2$.
For every exact model, membership in $\mathcal H_M(t)$ also gives
\[
 \dOm^2\!\left(
   \widetilde{\cG}_{\theta,\cA_M}(u)(t),\cG(u)(t)\right)
 \geq c_M(u,t).
\]
Both sides are continuous and bounded on $\cK\times\cT$.
Integrating and taking the infimum over the BDON class gives
$\mathcal O_M(\nu)$ as a lower bound for the infimum of the integrated error.
For the upper bound, since $\nu$ is a probability measure, every exact model satisfies
\[
 \int_{\cK\times\cT}
 \dOm^2\!\left(
    \widetilde{\cG}_{\theta,\cA_M}(u)(t),\cG(u)(t)
 \right)\,d\nu(u,t)
 \leq
 \left[
    \sup_{u\in\cK,\ t\in\cT}
    \dOm\!\left(
       \widetilde{\cG}_{\theta,\cA_M}(u)(t),\cG(u)(t)
    \right)
 \right]^2.
\]
For any $\eps>0$, choose the sensors and network supplied by
\cref{prop:dictionary-bounds}, whose uniform error is less than $h_M+\eps$.
The displayed inequality and the pointwise lower bound give the asserted
integrated-error bounds simultaneously for every $\nu$.

Taking the infimum over the same model class on both sides
of the displayed inequality bounds the integrated infimum by $e_M^2$. Finally,
$e_M^2\leq h_M^2$ follows from \cref{prop:dictionary-bounds}, proving
\cref{eq:integrated-oracle-bounds}.
\end{proof}

\subsection{Response-trajectory anchors}
\label{app:trajectory-anchor-universality}

\begin{proof}[Proof of \cref{cor:trajectory-anchors}]
By (A2) and (A4), $\mathcal X=\cG(\cK)$ is nonempty and compact in
$\dinfty$. Fix $\eps>0$ and choose a finite cover by open
radius-$\eps/4$ balls with centers $A_1,\ldots,A_M\in\mathcal X$.
Then $h_M\leq\eps/4$.
For each $m$, choose $u_m\in\cK$ such that $A_m=\cG(u_m)$.

Apply the construction in \cref{eq:app-dictionary-local-weights} with
$r=\eps/2$.
The denominator is at least $r-h_M\geq\eps/4$,
so it defines continuous input-only weights $\bw_r(u)$.
The variance-inequality argument in the proof of
\cref{prop:dictionary-bounds} gives their uniform
barycentric reconstruction residual $a_r\leq\eps/2$.
Applying \cref{lem:softmax-transfer} with this dictionary, these weights,
exact decoding, and $\tau=\eps/4$ yields a finite model with
\[
 \sup_{u,t}\dOm\!\left(
   \widetilde{\cG}_{\theta,\cA_M}(u)(t),\cG(u)(t)\right)
 <a_r+\eps/4\leq3\eps/4<\eps.
\]
By \eqref{eq:dense-dictionary-error}, this gives $e_M<\eps$.
The anchors are complete trajectories in the target range, and the ideal
weights depend only on $u$, as asserted.
\end{proof}

\subsection{Random response-trajectory coverage}
\label{app:random-coverage}

\begin{proof}[Proof of \cref{thm:random-coverage}]
All balls below are relative to the trajectory range $\mathcal X$.

The nonempty compact metric space $\mathcal X$ is separable and complete.
An i.i.d. sequence with law $\mu$ may be realized on its countable
product probability space. For two ordered dictionaries $\mathbf A$
and $\mathbf A'$ of size $M$, the triangle inequality gives, for every $v$,
\[
 \left|\min_m\dinfty(v,A_m)-\min_m\dinfty(v,A'_m)\right|
 \leq\max_m\dinfty(A_m,A'_m).
\]
Taking suprema in $v\in\mathcal X$ proves that their fill distances
differ by at most the same right side: indeed, for any bounded functions
$g,g'$ on $\mathcal X$,
\[
 |\sup_{v\in\mathcal X}g(v)-\sup_{v\in\mathcal X}g'(v)|
 \leq\sup_{v\in\mathcal X}|g(v)-g'(v)|.
\]
Consequently $h_M$ is $1$-Lipschitz on $\mathcal X^M$ equipped with
the maximum product metric. It is therefore a continuous, and in
particular measurable, function of the random dictionary. Repeated
sampled anchors cause no change to this argument.

To obtain a uniform lower bound on neighborhood probabilities,
fix $r>0$. Choose finitely many $x_1,\ldots,x_J\in\mathcal X$ whose
open radius-$r/2$ balls cover $\mathcal X$. Full support means every
nonempty relatively open ball has positive measure. Hence
$b=\min_{j\leq J}\mu\{B(x_j,r/2)\}>0$.
For each $x\in\mathcal X$ choose $j$ with $\dinfty(x,x_j)<r/2$.
For $y\in B(x_j,r/2)$,
\[
 \dinfty(y,x)\leq\dinfty(y,x_j)+\dinfty(x_j,x)<r/2+r/2=r.
\]
Thus $B(x_j,r/2)\subset B(x,r)$, so
$\mu\{B(x,r)\}\geq b$. Taking the infimum in $x$ gives
$p_\mu(r)\geq b>0$; no continuity of the ball-mass function is required.

The finite-sample bound follows from the standard net/empty-ball argument; compare
\citet[Section 5.2, {E}quation (5.2)]{reznikov2016covering}.
Choose an open radius-$r$ cover with $J=N_{\mathcal X}(r)$ centers
$x_1,\ldots,x_J$. For $j\leq J$, let
\[
 E_{j,M}=\{A_m\notin B(x_j,r)\text{ for all }1\leq m\leq M\}.
\]
On $\bigcap_{j=1}^J E_{j,M}^c$, choose, for any $v\in\mathcal X$,
a cover center $x_j$ with $\dinfty(v,x_j)<r$ and an anchor $A_m$
with $\dinfty(x_j,A_m)<r$. Then
\[
 \min_{k\leq M}\dinfty(v,A_k)
 \leq\dinfty(v,A_m)
 \leq\dinfty(v,x_j)+\dinfty(x_j,A_m)<2r.
\]
Taking the supremum in $v$ gives $h_M\leq2r$. This establishes the
event inclusion $\{h_M>2r\}\subset\bigcup_{j=1}^J E_{j,M}$, and hence
\begin{align*}
 \mathbb P(h_M>2r)
 &\leq\sum_{j=1}^J
    \mathbb P\{A_m\notin B(x_j,r)\text{ for all }m\leq M\}\\
 &=\sum_{j=1}^J[1-\mu\{B(x_j,r)\}]^M\\
 &\leq J\exp[-M p_\mu(r)].
\end{align*}
The equality uses independence; the last inequality uses $1-x\leq e^{-x}$
for $0\leq x\leq1$. A probability is also at most one, proving the
displayed bound.

To deduce almost-sure convergence, take $r=1/k$ for each positive
integer $k$. The positive neighborhood-probability bound above implies
\[
 \sum_{M=1}^\infty\mathbb P(h_M>2/k)
 \leq N_{\mathcal X}(1/k)\sum_{M=1}^\infty
       e^{-M p_\mu(1/k)}<\infty.
\]
The first Borel--Cantelli lemma implies $h_M\leq2/k$ for all
sufficiently large $M$, almost surely, for this fixed $k$; independence between the events for
different $M$ is not needed. More explicitly, the event
\[
 \Omega_0=\bigcap_{k=1}^{\infty}
           \bigcup_{N=1}^{\infty}
           \bigcap_{M\geq N}\{h_M\leq2/k\}
\]
has probability one by countable intersection. On $\Omega_0$, given
$\epsilon>0$, choose $k$ with $2/k<\epsilon$ and then take $M$ sufficiently
large. This proves $h_M\to0$.
On each such sample path, apply \cref{prop:dictionary-bounds}
with tolerance $1/M$ for each $M$. This gives a sequence of BDON predictors,
with finite sensor sets, finite-sized networks, and parameters $\theta_M$,
satisfying
\[
 \sup_{u\in\cK,\ t\in\cT}
 \dOm\!\left(\widetilde{\cG}_{\theta_M,\cA_M}(u)(t),\cG(u)(t)\right)
 <h_M+1/M\longrightarrow0.
\]
On each such sample path,
\Cref{prop:dictionary-bounds,prop:integrated-oracle} give
\[
 0\leq e_M\leq h_M\longrightarrow0,\qquad
 0\leq\mathcal O_M(\nu)\leq h_M^2\longrightarrow0.
\]
The inequalities hold for every $\nu$ simultaneously, so no uncountable
intersection of probabilistic events is being used. These are pathwise
approximation conclusions, not a claim of a measurable fitted estimator.

Finally, when anchors are obtained by sampling inputs, let $\lambda$ be a full-support Borel law on $\cK$ and let
$\mu=\cG_\#\lambda$ be its pushforward. Continuity makes $\cG$ Borel
measurable, and its image is $\mathcal X$. For $v\in\mathcal X$ and $r>0$,
the set $\cG^{-1}\{B(v,r)\}$ is relatively open and nonempty in $\cK$:
it contains any $u$ with $\cG(u)=v$. It therefore has positive
$\lambda$-measure. Thus $\mu\{B(v,r)\}>0$, proving full support on
$\mathcal X$. Independence and the common pushforward law of
$\cG(U_m)$ follow from those of $U_m$, so the preceding coverage
and convergence arguments apply.
\end{proof}

\begin{proof}[Proof of \cref{cor:random-rate}]
Since $\log M/M\to0$, $r_M\leq r_0$ for all sufficiently large $M$.
At such $M$, the two assumed bounds are applicable. The identities
\[
 r_M^{-s}=\eta_0^{-s/\beta}(\log M)^{-s/\beta}M^{s/\beta},\qquad
 Mc r_M^\beta=c\eta_0\log M
\]
and \cref{eq:random-coverage-bound} yield
\begin{align*}
 \mathbb P(h_M>2r_M)
 &\leq C r_M^{-s}\exp(-Mc r_M^\beta)\\
 &= C \eta_0^{-s/\beta}(\log M)^{-s/\beta}M^{s/\beta-c\eta_0}.
\end{align*}
Put $\gamma=c\eta_0-1-s/\beta>0$, and choose a deterministic $M_0\geq3$
such that $r_M\leq r_0$ for all $M\geq M_0$. For $M\geq3$,
$(\log M)^{-s/\beta}\leq1$, since $s\geq0$, and hence
\[
 \sum_{M=M_0}^\infty\mathbb P(h_M>2r_M)
 \leq C \eta_0^{-s/\beta}\sum_{M=M_0}^\infty M^{-1-\gamma}
 <\infty.
\]
Borel--Cantelli implies $h_M\leq2r_M$ for all sufficiently large $M$,
almost surely. On that event,
\cref{prop:dictionary-bounds,prop:integrated-oracle} give
\[
 0\leq e_M\leq2r_M,\qquad
 0\leq\mathcal O_M(\nu)\leq4r_M^2
 \quad\text{for all sufficiently large }M.
\]
These are the claimed $O(r_M)$ and $O(r_M^2)$ bounds; the
threshold in $M$ may depend on the sample path, whereas the displayed constants
do not depend on $\nu$. The finitely many excluded values of $M$ have no
effect on the conclusion, including when $s=0$.

For each $M\geq2$, apply \cref{prop:dictionary-bounds} with tolerance
$r_M$ to choose finite sensors, finite-sized networks, and parameters
$\theta_M$ satisfying
\[
 \sup_{u\in\cK,\ t\in\cT}
 \dOm\!\left(\widetilde{\cG}_{\theta_M,\cA_M}(u)(t),\cG(u)(t)\right)
 <h_M+r_M.
\]
On the same probability-one event, $h_M+r_M\leq3r_M$ for all sufficiently
large $M$, proving the predictor-error rate. Since $\nu$ is a probability
measure, the squared uniform bound also gives
\[
 \int_{\cK\times\cT}
 \dOm^2\!\left(\widetilde{\cG}_{\theta_M,\cA_M}(u)(t),\cG(u)(t)\right)
 \,d\nu(u,t)<9r_M^2
\]
for all sufficiently large $M$ on this event, simultaneously for every $\nu$.
The constant $9$ here and the constant $4$ in the oracle bound are
independent of $\nu$.
\end{proof}

\subsection{Error transfer for approximate decoding}
\label{app:coverage-transfer}

\begin{proof}[Proof of \cref{cor:decoder-error-transfer}]
The evaluation and barycenter-continuity results in
\cref{app:wellposed-barycentric-decoder} make
$(u,t)\mapsto\dOm(\cG(u)(t),B_t(\bw(u,t)))$ continuous.
Compactness of $\cK\times\cT$ therefore gives $a<\infty$.
The continuous finite dictionary and compactness of $\cT$ also give
$D_M<\infty$.
For each $(u,t)$, \cref{lem:weight-stability} applies to
$\bw(u,t)$ and $\bpi_\theta(u,t)$ with the common support
$A_1(t),\ldots,A_M(t)$, whose diameter is at most $D_M$.
Since $\widetilde{\cG}_{\theta,\cA_M}(u)(t)=B_t(\bpi_\theta(u,t))$,
the triangle inequality gives
\begin{align*}
 \dOm\!\left(
   \widehat{\cG}_{\theta,\cA_M}(u)(t),\cG(u)(t)\right)
 &\leq\dOm\!\left(
   \widehat{\cG}_{\theta,\cA_M}(u)(t),
   \widetilde{\cG}_{\theta,\cA_M}(u)(t)\right)\\
 &\quad+\dOm\!\left(B_t(\bpi_\theta(u,t)),B_t(\bw(u,t))\right)
   +\dOm\!\left(B_t(\bw(u,t)),\cG(u)(t)\right)\\
 &\leq\zeta+2D_M\|\bpi_\theta(u,t)-\bw(u,t)\|_1+a\\
 &\leq a+2D_M\varepsilon_w+\zeta.
\end{align*}
Taking the supremum proves \cref{eq:explicit-error-accounting}.
No continuity of the numerical prediction is needed for this uniform
bound. The proof also covers $M=1$, $D_M=0$, and reference weights
on the simplex boundary, as does \cref{lem:weight-stability}.
\end{proof}

The weight error in this bound can be controlled by softmax
regularization and logit approximation. For the same reference weights, fix $\delta>0$ and set
\[
 w_m^\delta(u,t)=\frac{w_m(u,t)+\delta}{1+M\delta},
 \qquad m=1,\ldots,M.
\]
These weights are continuous, sum to one, and satisfy
$w_m^\delta\geq\delta/(1+M\delta)>0$.
Thus their componentwise logarithm is continuous and
$\softmax(\log\bw^\delta)=\bw^\delta$.
If the network logits satisfy
\[
 \sup_{u,t}
 \|\bz_\theta(u,t)-\log\bw^\delta(u,t)\|_{\ell_\infty}
 \leq\eta
\]
for some $\eta\geq0$, the two bounds in
\cref{eq:app-softmax-global-lipschitz} give
\begin{align*}
 \|\bpi_\theta(u,t)-\bw(u,t)\|_{\ell_1}
 &\leq\|\bpi_\theta(u,t)-\bw^\delta(u,t)\|_{\ell_1}
       +\|\bw^\delta(u,t)-\bw(u,t)\|_{\ell_1}\\
 &\leq 2\eta+\frac{2M\delta}{1+M\delta}.
\end{align*}
Consequently, taking the supremum gives
\[
 \varepsilon_w\leq2\eta+\frac{2M\delta}{1+M\delta}.
\]
Substituting this bound into \cref{eq:explicit-error-accounting} recovers
\cref{eq:app-transfer-bound} with
$F(u,t)=\cG(u)(t)$ and
$\widetilde F(u,t)=\widehat{\cG}_{\theta,\cA_M}(u)(t)$.
The quantity $\zeta$ is the uniform numerical error defined in
\cref{cor:decoder-error-transfer}.




\subsection{Finite-pool, finite-grid, and perturbed-anchor coverage}
\label{app:empirical-coverage}

Under \cref{ass:main}, we assess dictionary coverage on finite
trajectory and query sets.
For $\cA_M\subset\mathcal X$, a finite evaluation pool
$\mathcal V\subset\mathcal X$ and a finite query grid $\mathcal T_0\subset\cT$,
define
\begin{equation*}
 \widehat h_M=\max_{v\in\mathcal V}\min_m
              \max_{t\in\mathcal T_0}\dOm\{v(t),A_m(t)\}.
\end{equation*}
If $\mathcal V$ is a $\kappa$-net of $\mathcal X$ in $\dinfty$ and
$\mathcal T_0$ an $a$-net of $\cT$ in Euclidean distance, then
\begin{equation}
 \widehat h_M\leq h_M
 \leq\widehat h_M+\kappa+2\omega_{\mathcal X}(a),
 \label{eq:empirical-coverage-bound}
\end{equation}
where $\omega_{\mathcal X}(a)=\sup_{v\in\mathcal X,\|t-s\|\leq a}
\dOm\{v(t),v(s)\}\to0$ as $a\downarrow0$.
The correction terms account for the finite evaluation pool and
query grid. A small $\widehat h_M$ provides a small upper bound on $e_M$
when these corrections are also controlled.

Coverage also motivates our anchor-selection rule,
farthest-point sampling (FPS), following \citet{gonzalez1985clustering}.
At each step, the procedure adds the candidate trajectory whose distance
to its nearest selected anchor is largest. Our implementation measures
these distances by aggregating discrepancies over the query grid,
whereas $h_M$ uses the uniform trajectory metric.

We first establish uniform equicontinuity of the trajectory range.
The modulus $\omega_{\mathcal X}$ defined above is finite: the evaluation
map is continuous by \cref{app:wellposed-barycentric-decoder}, so the
compact set $\mathcal X\times\cT$ has compact evaluation image in $\Om$.
To show it tends to zero, fix $\epsilon>0$ and choose
a finite $\epsilon/3$-net $v_1,\ldots,v_J$ of $\mathcal X$ in
$\dinfty$. Each $v_j$ is uniformly continuous on compact $\cT$.
Choose $a_0>0$ so that $\|t-s\|<a_0$ implies
$\dOm\{v_j(t),v_j(s)\}<\epsilon/3$ for every $j$.
For any $v\in\mathcal X$, select $j$ with
$\dinfty(v,v_j)<\epsilon/3$. For $\|t-s\|<a_0$, the triangle
inequality yields
\begin{align*}
 \dOm\{v(t),v(s)\}
 &\leq\dOm\{v(t),v_j(t)\}+\dOm\{v_j(t),v_j(s)\}
       +\dOm\{v_j(s),v(s)\}\\
 &\leq2\dinfty(v,v_j)+\dOm\{v_j(t),v_j(s)\}<\epsilon.
\end{align*}
In particular $\omega_{\mathcal X}(a)\leq\epsilon$ for $a<a_0$.
Since $\epsilon>0$ was arbitrary, $\omega_{\mathcal X}(a)\to0$ as
$a\downarrow0$.

This modulus controls the error from evaluating trajectories on a
finite grid. Suppose $\mathcal T_0$ is a finite $a$-net and $v,A_m\in\mathcal X$.
For every $t\in\cT$, take $s\in\mathcal T_0$ with $\|t-s\|\leq a$.
Then
\begin{align*}
 \dOm\{v(t),A_m(t)\}
 &\leq\dOm\{v(t),v(s)\}+\dOm\{v(s),A_m(s)\}
       +\dOm\{A_m(s),A_m(t)\}\\
 &\leq\dOm\{v(s),A_m(s)\}+2\omega_{\mathcal X}(a).
\end{align*}
Taking a supremum gives
\[
 \max_{s\in\mathcal T_0}\dOm\{v(s),A_m(s)\}
 \leq\dinfty(v,A_m)
 \leq\max_{s\in\mathcal T_0}\dOm\{v(s),A_m(s)\}
       +2\omega_{\mathcal X}(a).
\]
Write
\[
 g_0(v)=\min_m\max_{s\in\mathcal T_0}\dOm\{v(s),A_m(s)\},\qquad
 g(v)=\min_m\dinfty(v,A_m).
\]
Taking the finite minimum in the left inequality gives $g_0(v)\leq g(v)$.
For the upper bound, choose an index attaining the finite minimum in
$g_0(v)$ and apply the right inequality at this index. Thus
\[
 g_0(v)\leq g(v)\leq g_0(v)+2\omega_{\mathcal X}(a).
\]
The two modulus terms are justified because both $v$ and every $A_m$
belong to $\mathcal X$.

To account for the finite evaluation pool, observe that the function
$g$ is $1$-Lipschitz: the reverse triangle inequality
gives $|\dinfty(v,A_m)-\dinfty(v',A_m)|\leq\dinfty(v,v')$ for every
$m$, and taking finite minima preserves this bound. For any
$v\in\mathcal X$, the $\kappa$-net condition gives $v_0\in\mathcal V$
with $\dinfty(v,v_0)\leq\kappa$. Consequently
\[
 g(v)\leq\kappa+g(v_0)
 \leq\kappa+\widehat h_M+2\omega_{\mathcal X}(a).
\]
Taking the supremum in $v$ proves the upper bound in
\cref{eq:empirical-coverage-bound}. For its lower bound,
\[
 \widehat h_M=\max_{v\in\mathcal V}g_0(v)
 \leq\max_{v\in\mathcal V}g(v)
 \leq\sup_{v\in\mathcal X}g(v)=h_M.
\]
If the pool is merely sampled, its $\kappa$ need not be known or small.

We now prove the anchor perturbation bound stated in the remark following \cref{cor:trajectory-anchors}.
For each $m$ and every $v\in\mathcal X$,
$|\dinfty(v,A_m)-\dinfty(v,\widetilde A_m)|\leq\xi$ by the reverse
triangle inequality. If $\widetilde g(v)=\min_m\dinfty(v,\widetilde A_m)$,
taking the finite minimum in
\[
 \dinfty(v,A_m)-\xi\leq\dinfty(v,\widetilde A_m)
 \leq\dinfty(v,A_m)+\xi
\]
gives $g(v)-\xi\leq\widetilde g(v)\leq g(v)+\xi$. Taking the supremum
over $v\in\mathcal X$ yields
\[
 h_M-\xi\leq\widetilde h_M\leq h_M+\xi,
 \qquad |\widetilde h_M-h_M|\leq\xi.
\]
This does not require
$\widetilde A_m\in\mathcal X$. It controls coverage, not by itself the
change in a fixed network's barycentric prediction.

\subsection{Well-posedness of the conditional Fr\'echet operator}
\label{app:conditional-operator}

We prove the conditional-operator assertion in \cref{sec:uat}
without assuming that bounded subsets of $\Om$ are compact and without
requiring a barycenter contraction theorem. The additional separability
assumption allows the usual Borel probability and coupling formulation of
$\mathcal P_2(\Om)$. Fix $o\in\Om$ and write
\[
 J_\mu(z)=\int\dOm^2(z,y)\,\mu(dy),\qquad
 m_2(\mu)=\int\dOm^2(o,y)\,\mu(dy).
\]

The triangle inequality and $(a+b)^2\leq2a^2+2b^2$ give
\[
 0\leq J_\mu(z)\leq2\dOm^2(z,o)+2m_2(\mu)<\infty
 \quad\text{for every }z\in\Om.
\]
The difference-of-squares identity and the reverse triangle inequality
give, for $z,z'$ in a bounded ball about $o$,
\begin{align*}
 |J_\mu(z)-J_\mu(z')|
 &\leq\dOm(z,z')\int[\dOm(z,y)+\dOm(z',y)]\,\mu(dy)\\
 &\leq\dOm(z,z')\{\dOm(z,o)+\dOm(z',o)+2\sqrt{m_2(\mu)}\}.
\end{align*}
The second line uses
$\int\dOm(o,y)\,\mu(dy)\leq\sqrt{m_2(\mu)}$, by Cauchy--Schwarz
and $\mu(\Om)=1$. The displayed bound proves continuity on each bounded
ball, and hence at every point of $\Om$. Integrating the squared-distance convexity inequality along
the geodesic $\gamma$ from $z$ to $z'$ yields
\[
 J_\mu(\gamma(s))\leq(1-s)J_\mu(z)+sJ_\mu(z')
                  -s(1-s)\dOm^2(z,z'),\quad 0\leq s\leq1.
\]
Thus $J_\mu$ is finite, continuous, nonnegative and strongly convex, exactly
the hypotheses of the minimization argument in
\cref{app:wellposed-barycentric-decoder}. It has a unique minimizer $b_\mu$
and satisfies \cref{eq:app-variance-inequality}, here in the form
\[
 J_\mu(z)\geq J_\mu(b_\mu)+\dOm^2(z,b_\mu)
 \quad\text{for every }z\in\Om.
\]
Taking $z=o$ and using $J_\mu(b_\mu)\geq0$ gives
\[
 \dOm^2(o,b_\mu)\leq J_\mu(o)-J_\mu(b_\mu)
 \leq m_2(\mu).
\]
This applies the common minimization result after checking its hypotheses;
no compactness of a sublevel set is needed.

We next consider how the minimizer depends on the law.
For laws $\mu,\lambda$, define
$W_2(\mu,\lambda)=\inf_\pi(\int\dOm^2(x,y)\,d\pi)^{1/2}$, with the
infimum over couplings. Suppose both second moments are at most $Q<\infty$.
If $\dOm(z,o)\leq\sqrt Q$, Minkowski's inequality gives
\[
 \left(\int\dOm^2(z,x)\,\mu(dx)\right)^{1/2}
 \leq\dOm(z,o)+\sqrt{m_2(\mu)}\leq2\sqrt Q;
\]
the same bound holds with $\lambda$ in place of $\mu$.
For any coupling $\pi$ of $\mu$ and $\lambda$, its marginal identities
allow us to write
\begin{align*}
 |J_\mu(z)-J_\lambda(z)|
 &=\left|\int[\dOm^2(z,x)-\dOm^2(z,y)]\,d\pi(x,y)\right|\\
 &\leq\int\dOm(x,y)[\dOm(z,x)+\dOm(z,y)]\,d\pi\\
 &\leq\left(\int\dOm^2(x,y)\,d\pi\right)^{1/2}
       \left(\int[\dOm(z,x)+\dOm(z,y)]^2\,d\pi\right)^{1/2}\\
 &\leq4\sqrt Q\left(\int\dOm^2(x,y)\,d\pi\right)^{1/2}.
\end{align*}
Here the first inequality uses the difference of squares and the reverse
triangle inequality, the second is Cauchy--Schwarz, and the last uses
Minkowski and the two marginal bounds above. Taking the infimum over
couplings, without requiring attainment, gives
\[
 \sup_{\dOm(z,o)\leq\sqrt Q}|J_\mu(z)-J_\lambda(z)|
 \leq4\sqrt Q\,W_2(\mu,\lambda).
\]
The second-moment bound for each barycenter puts both in this ball. The variance inequality and
minimality of $b_\lambda$ now give
\begin{align*}
 \dOm^2(b_\mu,b_\lambda)
 &\leq J_\mu(b_\lambda)-J_\mu(b_\mu)\\
 &= [J_\mu(b_\lambda)-J_\lambda(b_\lambda)]
   +[J_\lambda(b_\lambda)-J_\lambda(b_\mu)]+[J_\lambda(b_\mu)-J_\mu(b_\mu)]\\
 &\leq8\sqrt Q\,W_2(\mu,\lambda).
\end{align*}
The middle bracket is nonpositive because $b_\lambda$ minimizes
$J_\lambda$; each of the other two brackets is at most the preceding
uniform functional-difference bound.
When $Q=0$, both laws and barycenters are concentrated at $o$, and the
same conclusion holds exactly. This estimate is used only for continuity;
no optimal Lipschitz constant is claimed.

It remains to obtain a common moment bound for the conditional-law
family. For any coupling, Minkowski also gives
\begin{align*}
 |\sqrt{m_2(\mu)}-\sqrt{m_2(\lambda)}|
 &=\left|\|\dOm(o,x)\|_{L^2(\pi)}
          -\|\dOm(o,y)\|_{L^2(\pi)}\right|\\
 &\leq\|\dOm(o,x)-\dOm(o,y)\|_{L^2(\pi)}\\
 &\leq\left(\int\dOm^2(x,y)\,d\pi\right)^{1/2}.
\end{align*}
Taking the infimum makes $\sqrt{m_2(\cdot)}$ a $1$-Lipschitz function
of the law in $W_2$. The assumed $W_2$-continuous family on compact
$\cK\times\cT$ therefore has a finite common second-moment bound,
which we may take to be
\[
 Q=\max_{(u,t)\in\cK\times\cT}m_2(\mu_{u,t})<\infty.
\]
For $F(u,t)=b_{\mu_{u,t}}$, the barycenter estimate above consequently yields
\[
 \dOm^2\{F(u,t),F(u',t')\}
 \leq8\sqrt Q\,W_2(\mu_{u,t},\mu_{u',t'}).
\]
As $(u',t')\to(u,t)$, the right side tends to zero by the assumed
$W_2$ continuity. Thus $F$ is jointly continuous, including the case
$Q=0$, when it is identically $o$.

Joint continuity also gives continuity into the trajectory space.
The compact-product argument in \cref{app:wellposed-barycentric-decoder}
applies to this jointly continuous $F$. Each section $F(u,\cdot)$ is
continuous, and uniform continuity on $\cK\times\cT$ gives, for every
$\epsilon>0$, a $\delta>0$ such that whenever
$\|u-u'\|_\infty<\delta$,
\[
 \dinfty\{F(u,\cdot),F(u',\cdot)\}
 =\sup_{t\in\cT}\dOm\{F(u,t),F(u',t)\}
 \leq\epsilon/2<\epsilon.
\]
Therefore $u\mapsto F(u,\cdot)$ is a continuous operator into
$C(\cT;\Om)$.
All these arguments concern the specified continuous conditional-law
version; none assert that an arbitrary version defined almost everywhere
admits such an extension.

\subsection{Power-half geometry on a closed spectral domain}
\label{app:power-half}

Let $\mathbb S^d$ denote the finite-dimensional Hilbert space of real
symmetric matrices with the Frobenius norm. For
$0<\ell\leq L<\infty$, consider
$\Phi(S)=2S^{1/2}$ on $\Om_{\ell,L}$. The spectral theorem implies that
its image is exactly
\[
 \mathcal C=\{B\in\mathbb S^d:2\sqrt\ell I\preceq B
                                  \preceq2\sqrt L I\}.
\]
Indeed the eigenvalues of $2S^{1/2}$ are in the displayed interval;
conversely every $B\in\mathcal C$ has the positive-definite preimage
$S=(B/2)^2$ in $\Om_{\ell,L}$. By definition
$d_{1/2}(S,T)=\|\Phi(S)-\Phi(T)\|_F$, so $\Phi$ is a bijective isometry.
The set $\mathcal C$ is closed (quadratic-form inequalities pass to limits)
and convex (the same inequalities are preserved by convex combinations).
It is complete as a closed subset of a finite-dimensional Hilbert space.
For $B_0,B_1,C\in\mathcal C$ and $s\in[0,1]$, the straight segment
$B_s=(1-s)B_0+sB_1$ stays in $\mathcal C$ and satisfies
\[
 \|C-B_s\|_F^2=(1-s)\|C-B_0\|_F^2+s\|C-B_1\|_F^2
                 -s(1-s)\|B_0-B_1\|_F^2.
\]
Thus these geodesics satisfy the squared-distance convexity inequality. Pulling them back
through the isometry gives the geodesics in $\Om_{\ell,L}$, which is
therefore Hadamard.

For simplex weights $w_m$, write $B_m=\Phi(S_m)$ and
$\overline B=\sum_mw_mB_m\in\mathcal C$. For every $B\in\mathcal C$,
expansion in the Frobenius inner product gives
\begin{align*}
 \sum_mw_m\|B-B_m\|_F^2
 &=\|B-\overline B\|_F^2+\sum_mw_m\|\overline B-B_m\|_F^2+2\left\langle B-\overline B,
                  \sum_mw_m(\overline B-B_m)\right\rangle_F\\
 &=\|B-\overline B\|_F^2+\sum_mw_m\|\overline B-B_m\|_F^2.
\end{align*}
The cross term vanishes because $\sum_mw_m=1$ and
$\sum_mw_mB_m=\overline B$. The unique minimizer is $\overline B$;
mapping back gives
\[
 \Phi^{-1}(\overline B)=(\overline B/2)^2
 =\left(\sum_mw_mS_m^{1/2}\right)^2.
\]
Since $\sqrt\ell I\preceq\overline B/2\preceq\sqrt L I$, the
spectral theorem places the eigenvalues of $(\overline B/2)^2$ in
$[\ell,L]$. This argument uses convexity of the
square-root image, not a claim that matrix squaring is order-preserving
between arbitrary noncommuting matrices.

Finally, in the unrestricted SPD cone the sequence $S_n=n^{-2}I$ is
$d_{1/2}$-Cauchy since $\Phi(S_n)=2n^{-1}I\to0$, but no SPD matrix
has image zero. The full open cone is therefore not complete under this
metric. Completeness cannot be inferred merely from positivity of each
individual observed matrix.

\subsection{Universal approximation with MLP fusion}
\label{app:fusion-extension}

\begin{proof}[Proof of the MLP-fusion extension claim]
Fix $\epsilon>0$ under \cref{ass:main}. Theorem~\ref{thm:uat} supplies a
finite product--affine model and dictionary with uniform error less than
$\epsilon/2$. Keep its sensor set, branch, trunk, and dictionary fixed, and
set $D_M=\max_{t,i,j}\dOm\{A_i(t),A_j(t)\}<\infty$.
The encoder ranges
\[
 K_b=\{\bb_\theta(E_q(u)):u\in\cK\},\qquad
 K_\tau=\{\btau_\theta(t):t\in\cT\}
\]
are compact subsets of $\R^R$. The map
$\Psi(x,y)=C_\theta(x\odot y)+c_\theta$ is a continuous polynomial
map on the compact set $K_b\times K_\tau$. The finite-dimensional
network density used in \cref{lem:vector-density}, with affine output and
finite coordinate concatenation, supplies for every $\eta>0$ an MLP
$g_\vartheta:\R^{2R}\to\R^M$ with
\[
 \sup_{x\in K_b,y\in K_\tau}
 \|g_\vartheta(x,y)-\Psi(x,y)\|_\infty<\eta.
\]
Replacing the fusion map changes softmax weights by at most $2\eta$
in $\ell_1$, and the exact barycentric prediction by at most $4D_M\eta$,
by \cref{eq:app-softmax-global-lipschitz,lem:weight-stability}.
Indeed every input--query encoder pair belongs to $K_b\times K_\tau$,
so the displayed logit tolerance is uniform on the original domain.
If $D_M>0$, choose
$\eta<\epsilon/(8D_M)$; the triangle inequality gives total error less
than $\epsilon$. If $D_M=0$, the output is independent of the weights
and there is no replacement error. This establishes the universal approximation theorem for the
unrestricted-width fusion class. It neither keeps a prescribed fusion
parameter budget nor proves exact representation of multiplication by a
finite network with the chosen activation.
\end{proof}

\pdfbookmark[1]{References}{main-references}
\putbib[references]
\endbibunit

\clearpage
\Vfourreviewtrue 
\bdonsupplementnumbering
\setcounter{page}{1}
\setcounter{table}{0}\setcounter{figure}{0}\setcounter{equation}{0}
\renewcommand{\thetable}{S\arabic{table}}\renewcommand{\thefigure}{S\arabic{figure}}
\renewcommand{\theequation}{S\arabic{equation}}
\renewcommand{\theHtable}{supp.\arabic{table}}\renewcommand{\theHfigure}{supp.\arabic{figure}}
\renewcommand{\theHequation}{supp.\arabic{equation}}
\renewcommand{\thepage}{S\arabic{page}}
\thispagestyle{plain}
\pdfbookmark[0]{Supplementary Material}{supplementary-material}
\begin{center}
{\Large\bfseries Supplementary Material to\par}
\vspace{0.6em}
{\Large\bfseries ``Barycentric DeepONet for Regression with Functional
Predictors and Metric-Space-Valued Functional Responses''}\par
\vspace{0.8em}
{\large Wenhao Yuan and Yin Xia\par}
\end{center}
\vspace{1em}
\bdonbibnamespace{supp}\VfourSuppBibtrue
\bibunit[plainnat]

\begin{abstract}
{This supplementary material provides implementation details for the
moving-source diffusion and rotating-frame covariance experiments, including
the construction of numerical labels and trajectory dictionaries. It
describes network training and the choice of embedding dimension and
bandwidth for deep Fr\'echet regression in the simulations and the aerosol
and circuit studies. Numerical diagnostics assess dictionary coverage and
density recovery. A near-linear Ornstein--Uhlenbeck example compares
global and local Fr\'echet regression with neural predictors.}
\end{abstract}

\section{Dimension and bandwidth selection for DFR}
\label{sec:dfr-selection}

In Sections~\ref{sec:threegeom-sim} and~\ref{sec:v4-applications}, DFR
predicts the coordinates of one observed response \(Y_i(q)\) from the
complete input vector \(v_i\) and the query \(q\). The embedding is fitted
to visible training responses. For a distribution we use its quantiles
with equal quadrature weights, and for a covariance its distinct principal-root
entries with off-diagonals multiplied by \(\sqrt{2}\). The complete-neighbor
Isomap distances then agree with Euclidean distances in these coordinates
up to a constant. Each coordinate network is shared over queries.

Let \(I=\{i_1,\ldots,i_M\}\) denote the training indices chosen for BDON
and E2M. At query \(q\), write \(z_m(q)\) for the fitted coordinates of
\((v_{i_m},q)\) and \(z_*(q)\) for those of \((v_*,q)\), standardized using
the training fits. If \(y_m(q)\) denotes the quantiles or the root entries
of \(Y_{i_m}(q)\), the local intercept \(\widehat a\) is computed from
\[
 \min_{a,B}\sum_{m=1}^{M}
     K_h\!\left(z_m(q)-z_*(q)\right)
     \left\|y_m(q)-a-B\{z_m(q)-z_*(q)\}\right\|^2 .
\]
Here \(K_h(d)=\exp\{-\|d\|^2/(2h^2)\}\), with \(K_\infty=1\). The
intercept is a signed weighted mean of the \(M\) responses at \(q\).
For distributions we project it onto the cone of nondecreasing quantiles.
For covariances we project the fitted root and square it. The input indices
are common to all queries. Their fitted coordinates and object values can
both change with \(q\). This same-position reconstruction adapts the
decoder of \citet{iao2025deep} to trajectory dictionaries.

We retain the fitted networks and select the number of leading coordinates
and the decoder bandwidth on validation inputs. The candidate dimensions
are \(r\in\{1,2,4,8\}\) for the simulations and aerosol forecasts and
\(r\in\{1,2,3\}\) for the circuit, omitting values above the training
rank. In each case we select \(h\) from \(\{0.25,0.5,1,2,4,\infty\}\).
The \href{https://github.com/SUIIAO/Deep-Frechet-Regression/blob/fc9ffc3a8fa5096607380ad344d432528d9d2fed/code/DFR.R\#L79-L87}{released DFR decoder}
supports one or two coordinates. For larger \(r\) we use the multivariate
local linear fit above. One pair \((r,h)\) minimizes mean decoded validation error over
queries and inputs, averaging over initializations when there are several.
Every query in a fitted comparison uses this same numerical bandwidth.
Appendix~\ref{sec:supp-query-alternatives} holds the fitted coordinates
fixed and varies the reconstruction dictionary.

\subsection{Simulations and aerosol forecasts}
In the simulations and aerosol study each coordinate network has three
hidden layers of width 32. The update limits per coordinate are 15,000
for the PDE, 20,000 for simulated covariances and 15,400 for aerosols.
Table~\ref{tab:supp-dfr-fps-validation} gives the validation error at each
candidate dimension.
All three moving-source splits select \(r=8,h=1\). All three amplitude-only
splits have rank one and select \(h=0.25\). With 200 validation curves
per covariance data set, all six select \(r=8\) and \(h=4\). At this
dimension, mean validation MSPE in units of \(10^{-3}\) is 12.75 for
\(h=2\), 12.52 for \(h=4\) and 12.63 for \(h=\infty\).
For the aerosol forecasts {from the three-hour history}, the 2022
validation error averaged over all six horizons and three initializations
selects \(r=4,h=4\).

\begin{table}[!ht]
\centering\small
\begin{tabular}{@{}lrrrrr@{}}
\toprule
Validation set & \(r=1\) & \(r=2\) & \(r=4\) & \(r=8\) & Selected bandwidth \(h\)\\
\midrule
Moving source, \(\eta=0.5\) & 80.889 & 18.778 & 14.417 & \textbf{12.295} & \(1\) \\
Amplitude only, \(\eta=0\) & \textbf{18.604} & \multicolumn{1}{c}{---} & \multicolumn{1}{c}{---} & \multicolumn{1}{c}{---} & \(0.25\) \\
Rotating covariance & 252.84 & 243.65 & 233.11 & \textbf{12.52} & \(4\) \\
SMEAR II, three-hour history & 17.298 & 12.303 & \textbf{12.243} & 13.361 & \(4\) \\
\bottomrule
\end{tabular}
\caption{Decoded validation error at the best bandwidth for each dimension with
the shared trajectory dictionary. The PDE and aerosol rows give
\(W_2^2\) in \(10^{-6}\) and \(10^{-3}\), respectively. The covariance row
gives squared Power-half error in units of \(10^{-3}\). Bandwidths are selected within each split
before averaging. {The last column gives the bandwidth at the dimension with the lowest validation error.}
Dashes indicate dimensions above the available rank. {At \(\eta=0\), all training quantile functions are scalar multiples of the same lognormal quantile function.}}
\label{tab:supp-dfr-fps-validation}
\end{table}

\FloatBarrier
\subsection{Circuit covariances}
\label{sec:circuit-dfr-selection}

For \(R=C^{1/2}\), write \(v(C)=(R_{11},\sqrt2R_{12},R_{22})^\top\).
Then \(d_{1/2}^2(C,C')=4\|v(C)-v(C')\|^2\). All three principal axes of
the visible training roots have positive variance. A three-layer residual
network of width 54 predicts each coordinate from the waveform and query
(26,354 parameters for two networks, 39,531 for three). Using the same
batches and seeds, we fit each with Adam at 0.002 for 7,296 updates in
each grouped fold and 5,632 updates in the independent-test fit.
Validation coordinate MSE selects a separate checkpoint for each coordinate.

We use the same 128 complete trajectories and same-position local
decoder as the circuit comparison in Section~\ref{sec:circuit-real}.
At each \(r\), Table~\ref{tab:circuit-dfr-selection} gives the smallest
validation error over the six candidate bandwidths. Selection averages
over two initializations, 21 queries and 2,535 validation segments.

\begin{table}[!htb]
\centering\small
\begin{tabular}{@{}lrrrcc@{}}
\toprule
& \multicolumn{3}{c}{Best validation error at each dimension}
& \multicolumn{2}{c}{Selected}\\
\cmidrule(lr){2-4}\cmidrule(l){5-6}
Training split & \(r=1\) & \(r=2\) & \(r=3\) & \(r\) & Bandwidth\\
\midrule
Fold 1 & 15.985 & \textbf{15.804} & 16.308 & 2 & \(1\) \\
Fold 2 & 16.148 & \textbf{16.044} & 16.285 & 2 & \(2\) \\
Fold 3 & \textbf{15.965} & 16.126 & 16.231 & 1 & \(0.5\) \\
Fold 4 & 16.290 & \textbf{16.242} & 16.383 & 2 & \(2\) \\
Fold 5 & \textbf{16.387} & 16.452 & 16.832 & 1 & \(0.5\) \\
Independent-test fit & 16.203 & \textbf{16.199} & 16.451 & 2 & \(2\) \\

\bottomrule
\end{tabular}
\caption{Minimum validation error over candidate bandwidths at each dimension, in
\(10^{-3}\,\mathrm V^2\). The last fit serves both independent tests in Table~\ref{tab:circ-independent}.}
\label{tab:circuit-dfr-selection}
\end{table}

Three grouped folds and the fit used for independent testing select
\(r=2\). The other two folds select \(r=1\). For the independent-test fit,
the minimum is attained at \(r=2,h=2\). We use this pair on all five
new multisine drives and the growing Gaussian drive.

Each fold keeps periods and amplitudes together, with 13 realization
indices for training, three for tuning and four for testing. The
training split has 37,563 of 230,685 covariances visible. We rebuild
scales, masks and anchors for each fold. Table~\ref{tab:circ-folds}
reports 
{grouped test errors for the six methods in}
Table~\ref{tab:circ-independent} {that use sparse covariance labels for training}.

\begin{table}[!htb]
\centering\footnotesize\renewcommand{\arraystretch}{.95}
\begin{tabular}{@{}lrrrrrr@{}}
\toprule
& \multicolumn{5}{c}{Held-out fold} & \\
\cmidrule(lr){2-6}
Method & 1 & 2 & 3 & 4 & 5 & Pooled \\
\midrule
BDON & \textbf{4.391} & \textbf{4.183} & \textbf{4.303} & \textbf{4.214} & \textbf{4.277} & \textbf{4.274} \\
E2M & 7.786 & 7.399 & 7.900 & 7.282 & 7.326 & 7.539 \\
Direct DeepONet & 10.358 & 8.303 & 10.944 & 9.802 & 8.167 & 9.515 \\
DFR & 15.937 & 15.670 & 15.886 & 16.205 & 16.145 & 15.969 \\
GFR & 16.934 & 16.675 & 17.156 & 16.885 & 16.985 & 16.927 \\
LFR & 15.166 & 15.001 & 15.237 & 15.141 & 15.089 & 15.127 \\
\bottomrule
\end{tabular}
\caption{Held-out squared Power-half error (\(10^{-3}\,\mathrm V^2\)) on 3,380 segments per fold.}
\label{tab:circ-folds}
\end{table}

\section{Simulation inputs, numerical labels and anchors}
\label{sec:supp-sim-design}
\subsection{Observation grids and numerical labels}
\label{sec:supp-observed-labels}
Table~\ref{tab:supp-design-size} separates the number of independent inputs
from the amount of supervision attached to one input. One conditional
distribution at a query is one label, regardless of how many quantiles
represent it.

\begin{table}[!ht]
\centering\small\setlength{\tabcolsep}{4pt}
\begin{tabular}{@{}lrrrrll@{}}
\toprule
Design & \(N_{\rm tr}/N_{\rm val}/N_{\rm te}\) & Sensors & \(M\) & \(K\) & Training queries \(P\) & Test queries\\
\midrule
Conditional laws & 500/100/200 & 65 & 128 & 256 & \(31\times16\) & \(496+512^\dagger\)\\
Covariances & 2,000/200/200 & \(2\times64\) & 64 & --- & 201 times\(^*\) & 200 times\\
\bottomrule
\end{tabular}
\caption{Counts per split. \(M\) is the dictionary size and \(K\) the number of
probability levels per distribution. \(^{\dagger}\)The 512 additional queries are cell
midpoints (Table~\ref{tab:moving-midpoints}). \(^*\)The stored covariance trajectory includes
the common initial state. Its 200 positive times enter the distance and test score.}
\label{tab:supp-design-size}
\end{table}

For the moving source in {E}quation~\eqref{eq:threegeom-moving}, the sensors
are \(r_j=j/64\), \(j=0,\ldots,64\). We draw \(G\sim N_{65}(0,\Sigma)\) with
\(\Sigma_{ij}=\exp\{-(r_i-r_j)^2/[2(0.2)^2]\}
+10^{-10}\mathbf 1_{\{i=j\}}\), set \(u(r_j)=\tanh G_j\) and use
shape-preserving piecewise cubic Hermite interpolation.
{To compute the numerical reference responses, we discretize the
spatial interval at \(\xi_\ell=\ell/256\), \(\ell=0,\ldots,256\), giving
257 solver nodes including the two boundaries. We evaluate the interpolated
input at cell faces to form the diffusion operator. The 65 sensors represent
the input curve, whereas this finer grid is used to solve the PDE.
For \(\eta=0.5\), we approximate the periodic Gaussian source kernel by
\[
 K_{h,12}(r)=1+2\sum_{k=1}^{12}
       e^{-2\pi^2h^2k^2}\cos(2\pi kr).
\]
Thus 12 is the highest retained Fourier frequency. The constant term and
the sine and cosine components of each frequency give 25 real response
components. For a fixed input \(u\), the PDE is linear in the state and
forcing. We compute the responses of these components, including the
\(\sin(\pi x)\) source factor, and combine them with the phase-dependent
coefficients and amplitude \(R\) to obtain the state.}
We average the conditional lognormal CDF over 256 phases and
invert it at 256 probability midpoints. At \(\eta=0\) we use the lognormal
quantile function. The 496 observed queries are \((i/32,j/16)\) with
\(i=1,\ldots,31\) and \(j=1,\ldots,16\).

For the covariance operator the independent Mat\'ern controls have length
scales 0.7 and 0.4. We apply \(\tanh\) at the 64 sensors in each channel
and interpolate linearly. We use the coefficient matrices and common
rotation specified in Section~\ref{sec:threegeom-spd}. On each interval of
length \(4/200\), we evaluate the control at its midpoint and update the
two filters with their exponential factors. From the resulting states
we form \(C_u\) and evaluate \(S_u=OC_u^2O^\top\), using the representation
of the solution to {E}quation~\eqref{eq:threegeom-cov-ode}.

For a set \(I\) of selected training indices and observed queries
\(\mathcal Q\), FPS adds the index maximizing
\(\min_{j\in I}|\mathcal Q|^{-1}\sum_{q\in\mathcal Q}d^2\{Y_i(q),Y_j(q)\}\)
over \(i\notin I\). The distribution dictionary starts farthest from the
training mean quantile field, using all 496 queries and 256 levels. Both
source conditions use the 128 training indices selected at \(\eta=0.5\).
The covariance dictionary starts closest to the training mean root
trajectory and uses squared Power-half distances at the 200 positive times.
At each query we read the field or trajectory of the same selected input.

\subsection{Farthest-point and random anchor selection}
\label{sec:supp-anchor-selection}
The random coverage result in \cref{sec:random-dictionaries} assumes independent draws from a distribution
with full support on the range of response trajectories. FPS selects each
new trajectory using the ones already chosen. We evaluated its coverage on
held-out fields.

For the moving-source PDE at \(\eta=0.5\), a separate diagnostic split supplied 500 candidates and
100 independent evaluation fields.
FPS started farthest from the mean training field and used the mean squared
quantile distance over observed queries. Three independent uniform random permutations
of the same candidates selected fields without replacement. Prefixes of each ordering gave nested dictionaries at \(M=64,128,256\).

Let \(d_K^2(Q,Q')=K^{-1}\sum_k\{Q(p_k)-Q'(p_k)\}^2\), with \(K=256\).
Write \(Q_{i,q}\) for the quantiles of evaluation field \(i\) and \(A_{m,q}\)
for those of training anchor \(m\). On the 496 observed queries
\(\mathcal Q\), we computed
\[
\begin{aligned}
 \widehat h_M &=
 \max_{1\le i\le100}\min_{1\le m\le M}\max_{q\in\mathcal Q}
      d_K(Q_{i,q},A_{m,q}),\\
 \widehat R_M &=
 \frac{1}{100|\mathcal Q|}\sum_{i=1}^{100}\sum_{q\in\mathcal Q}
     \min_{\substack{w_m\ge0\\ \sum_m w_m=1}}
       d_K^2\!\left(Q_{i,q},\sum_{m=1}^M w_m A_{m,q}\right).
\end{aligned}
\]
As in Appendix~\ref{app:empirical-coverage}, the fill distance \(\widehat h_M\) uses one anchor for each entire evaluation
field and takes its worst query. The oracle error \(\widehat R_M\) allows
a separate barycenter at each query and uses the evaluation quantiles to
choose its weights. It measures the approximation error attainable with the
dictionary. In Table~\ref{tab:moving-midpoints} the fitted networks predict
the weights from the input and query.

\begin{table}[!ht]
\centering\small
\setlength{\tabcolsep}{5pt}
\begin{tabular}{@{}r rrl@{\hspace{1.2em}}rrl@{}}
\toprule
 & \multicolumn{3}{c}{Field fill distance \(\widehat h_M\)}
 & \multicolumn{3}{c}{Oracle \(W_2^2\), \(10^6\widehat R_M\)}\\
\cmidrule(lr){2-4}\cmidrule(l){5-7}
\(M\) & FPS & Random & Random range & FPS & Random & Random range\\
\midrule
64  & 0.07392 & 0.07510 & [0.07302, 0.07813] & 0.546 & 1.966 & [1.573, 2.250]\\
128 & 0.06002 & 0.07100 & [0.06686, 0.07415] & 0.431 & 1.169 & [1.030, 1.299]\\
256 & 0.06002 & 0.06519 & [0.06002, 0.07067] & 0.323 & 0.489 & [0.413, 0.623]\\
\bottomrule
\end{tabular}
\caption{Dictionary coverage for the moving-source PDE. Random columns give
the mean and range over three orderings of the fixed candidate pool. Smaller
values indicate better coverage.}
\label{tab:moving-anchor-selection}
\end{table}

At \(M=128\), the size used in the main experiment, FPS reduced oracle error
by 63.2\% relative to the random mean and had a smaller fill distance than
all three random dictionaries (Table~\ref{tab:moving-anchor-selection}).
Increasing the FPS dictionary to 256 further
reduced mean oracle error while leaving the worst-field fill distance unchanged.

On these same 100 fields, a further check used 45 preselected cell midpoints
and the 128 FPS anchors. Mean oracle \(W_2^2\) was \(0.214\times10^{-6}\)
when the PDE supplied the anchor quantiles at the midpoint and
\(0.361\times10^{-6}\) when the anchor quantiles were interpolated from
the corners. The frozen predictors in Table~\ref{tab:moving-midpoints} use
the interpolated anchors at all 512 midpoints.
\space%
\space%

\section{Model inputs, validation and repeated fits}
\label{sec:supp-sim-training}
\begin{table}[!ht]
\centering\small
\begin{tabularx}{\linewidth}{@{}p{.20\linewidth}XX@{}}
\toprule
Estimator & Use of input sensors and query & Output at that query\\
\midrule
GFR and LFR & At each observed query, a global or locally weighted affine fit on the full sensor vector. & Projected signed mean of all training responses observed at that query.\\
E2M & One MLP receives the sensors and query together. &
Weighted Fr\'echet mean of the dictionary objects \(A_m(q)\),
with softmax weights from the joint MLP.\\

BDON & Branch and trunk encode the sensors and query separately. &
Weighted Fr\'echet mean of the same dictionary objects \(A_m(q)\),
with softmax weights from an affine map of the branch--trunk product.\\Direct DeepONet & Separate input and query encoders. The quantile model also receives the probability level. & Projected quantiles or the square of a projected symmetric root.\\
DFR & Sensors and query predict the embedding coordinates of one response. & Signed local linear decoding from the shared trajectory dictionary evaluated at the same query, followed by projection.\\

\bottomrule
\end{tabularx}
\caption{Inputs and output construction for the distribution and covariance simulations in the main text. Each method receives the same visible labels within a design.}
\label{tab:supp-model-inputs}
\end{table}

For GFR and LFR, fix \(q\) and let \(I(q)\) contain all training inputs
with a visible response there. In the least-squares expression of
Appendix~\ref{sec:dfr-selection}, replace \(z_m(q)\) by \(v_i\), replace
\(z_*(q)\) by \(v_*\), and sum over \(i\in I(q)\). GFR gives each squared
residual weight one. LFR gives it the Gaussian kernel weight at the
distance from \(v_i\) to \(v_*\). The fitted intercept in either case
is a signed affine combination of the observed quantiles or roots. 
On a balanced grid \(I(q)\) is constant, and a common bandwidth makes the
linear weights the same across queries for the same target input.
The labels they multiply still vary with \(q\). In the sparse circuit
study \(I(q)\) can change with the center.

For each split, LFR considers bandwidths equal to \(0.25,0.5,1,2\) times
the estimated median pairwise distance between training input vectors.
We select one bandwidth by mean validation error over inputs and queries
and use it at all query locations.

The direct and Fr\'echet regression fits for simulated covariances floor the
root eigenvalues at \(10^{-3}\) before squaring. Direct DeepONet predicts
the 15 distinct root entries from the 128 sensors and time.

For the six covariance data sets, the BDON, E2M and direct DeepONet fits in
Table~\ref{tab:threegeom-spd-basic} use three hidden layers of width 128
and up to 20,000 updates. BDON has 124,096 parameters and E2M has 57,920.

Table~\ref{tab:supp-law-splits} gives
the distribution-field results by split, with GFR and LFR fitted separately
at each observed location and DFR using the shared dictionary.
Table~\ref{tab:supp-moving-selection} gives the network choices for BDON and E2M.

\begin{table}[!ht]
\centering\small\setlength{\tabcolsep}{4pt}
\begin{tabular}{@{}rlrrrrrr@{}}
\toprule
\(\eta\) & Seed & GFR & LFR & DFR & E2M & BDON & Quantile DeepONet \\
\midrule
0.5 & 2026111881 & 20.008 & 14.689 & 12.492 & 23.974 & 4.658 & 15.121 \\
 & 2026111891 & 29.521 & 29.184 & 16.597 & 25.125 & 4.032 & 10.964 \\
 & 2026111901 & 21.321 & 13.576 & 10.276 & 24.032 & 3.672 & 10.569 \\
\addlinespace[2pt]
0.0 & 2026111881 & 15.609 & 11.381 & 21.585 & 13.529 & 1.383 & 9.998 \\
 & 2026111891 & 20.848 & 21.494 & 17.464 & 15.251 & 1.566 & 8.466 \\
 & 2026111901 & 16.912 & 10.803 & 22.461 & 15.300 & 1.426 & 9.096 \\
\bottomrule
\end{tabular}
\caption{Conditional-law fields. Mean test \(W_2^2\) in \(10^{-6}\), averaging 496 queries within each of 200 inputs.}
\label{tab:supp-law-splits}
\end{table}

\FloatBarrier
\subsection{Network selection for the moving-source PDE}
\label{sec:supp-moving-selection}
Within each split and source condition, BDON and query-concat E2M share
500 training inputs and 128 training distribution fields selected by
farthest-point sampling.
For each depth and learning rate, we choose the integer E2M width that
most closely matches the BDON parameter count. The two counts in each pair
differ by less than 0.3\%. Paired candidates receive the same sequence of
minibatches, each with 32 inputs and 16 query positions, for 15,000 AdamW
updates.

Every 500 updates we compute the mean validation \(W_2^2\) over 100 inputs
and all 496 observed positions per input, using 256 quantile levels at each
position. Each candidate keeps the checkpoint with the lowest of its 30
validation scores. Direct quantile DeepONet also evaluates three candidates
for 15,000 updates each, with validation every 500 updates. We select the best candidate for each
method, separately within each split and each \(\eta\).
{We evaluate the selected BDON, E2M and direct quantile DeepONet}
on the observed grid (Table~\ref{tab:threegeom-laws}) and
{only the frozen BDON and E2M fits} at unseen midpoints
(Table~\ref{tab:moving-midpoints}).

\begin{table}[!ht]
\centering\small\setlength{\tabcolsep}{4.5pt}
\begin{tabular}{@{}lcrr@{\hspace{1.1em}}rrrr@{}}
\toprule
 & & & & \multicolumn{4}{c}{Validation \(W_2^2\) (\(10^{-6}\))}\\
\cmidrule(l){5-8}
Method & Depth \(\times\) width & Learning rate & Parameters & Split 1 & Split 2 & Split 3 & Mean\\
\midrule
\multicolumn{8}{@{}l}{\emph{Moving source, \(\eta=0.5\)}}\\[2pt]
BDON & \(2\times64\) & \(10^{-3}\) & 29,376 & 4.732 & 5.615 & 4.003 & 4.783\\
 & \(3\times128\) & \(5\times10^{-4}\) & 124,416 & 4.904 & 5.580 & 4.732 & 5.072\\
 & \(3\times128\) & \(10^{-3}\) & 124,416 & \textbf{3.326} & \textbf{3.400} & \textbf{3.486} & \textbf{3.404}\\
\addlinespace[2pt]
E2M & \(2\times99\) & \(10^{-3}\) & 29,432 & \textbf{18.031} & \textbf{23.825} & \textbf{23.565} & \textbf{21.807}\\
 & \(3\times205\) & \(5\times10^{-4}\) & 124,768 & 21.076 & 25.819 & 24.757 & 23.884\\
 & \(3\times205\) & \(10^{-3}\) & 124,768 & 25.443 & 30.307 & 27.326 & 27.692\\
\midrule
\multicolumn{8}{@{}l}{\emph{Amplitude only, \(\eta=0\)}}\\[2pt]
BDON & \(2\times64\) & \(10^{-3}\) & 29,376 & 1.970 & 1.731 & 1.419 & 1.707\\
 & \(3\times128\) & \(5\times10^{-4}\) & 124,416 & 1.525 & 1.692 & 1.494 & 1.570\\
 & \(3\times128\) & \(10^{-3}\) & 124,416 & \textbf{1.145} & \textbf{1.175} & \textbf{0.950} & \textbf{1.090}\\
\addlinespace[2pt]
E2M & \(2\times99\) & \(10^{-3}\) & 29,432 & \textbf{10.182} & \textbf{15.686} & \textbf{15.299} & \textbf{13.722}\\
 & \(3\times205\) & \(5\times10^{-4}\) & 124,768 & 14.315 & 17.059 & 16.465 & 15.946\\
 & \(3\times205\) & \(10^{-3}\) & 124,768 & 15.601 & 19.437 & 17.860 & 17.632\\
\bottomrule
\end{tabular}
\caption{Validation scores for the three candidates per method. Depth and
width describe the hidden layers of each BDON encoder or of the joint E2M
network. Splits 1--3 use seeds 2026111881, 2026111891 and 2026111901.
Bold marks each method's lowest score within a split and condition.
The final column averages the three split scores.}
\label{tab:supp-moving-selection}
\end{table}

At \(\eta=0.5\), the two smaller candidates give mean validation \(W_2^2\)
of \(4.783\times10^{-6}\) for BDON and \(21.807\times10^{-6}\) for E2M.
Across all three splits and both conditions, validation selected the larger
BDON (three hidden layers of width 128) and the smaller E2M (two of width
99), both at learning rate \(10^{-3}\). For BDON, the 65-sensor branch, the
two-coordinate trunk and the output layer contribute 57,984, 49,920 and
16,512 trainable parameters, totaling 124,416. E2M maps 67 inputs through
its two hidden layers to 128 anchor logits, giving 29,432 parameters.
All counts include biases. The anchor quantiles are fixed training data.
\space%

\subsection{Training and evaluation in the data applications}
\label{sec:supp-application-fits}

{For the aerosol forecasts from the three-hour history
(Table~\ref{tab:supp-aerosol-inputs}), BDON and E2M have 100,002 and 99,996
trainable parameters, respectively.} They share the loss, minibatches
and 128 anchors. FPS starts with the six-horizon quantile trajectory farthest
from the training mean trajectory. We use initialization seeds 3407, 7411 and 9029
and learning rates \(0.0003\) and \(0.0008\). Each candidate trains for 200
epochs (15,400 updates) in batches of 128 windows. Every two epochs we
compute six-horizon validation \(W_2^2\) in 2022 to select the rate and
checkpoint. Direct quantile DeepONet uses the same branch and trunk,
predicts 129 quantiles and uses the same seeds and per-fit budget.
DFR uses this budget per coordinate. Given the three-hour history and the
forecast horizon, it predicts the coordinates of one distribution and
reconstructs it from the 128 anchors at that horizon
(Appendix~\ref{sec:dfr-selection}).

For the aerosol comparisons, \(W_2^2\) gives equal weight to the
129 probability levels and the six forecast horizons at each
test origin. Neural entries average the
seed-specific errors. The proportions of direct quantile forecasts with
crossings also average over seeds. For paired BDON--E2M intervals we
resample the 49 observed seven-day blocks of 2023 with replacement 20,000
times. Each sampled block retains the same origins, horizons and methods.

The circuit benchmark samples at 78,125 Hz and records two periods of
16,384 samples per drive. Skipping the first 96 samples gives 169 complete
96-sample segments. For the fit used in Table~\ref{tab:circ-independent},
ten realization indices are assigned to training, three to tuning, three
to screening and four to confirmation. Of 8,450 training segments, 256
are selected uniformly without replacement for complete labeling.
The others receive all three lags at a single center, balanced across
segments and randomly assigned. This gives 29,958 visible matrices out of
177,450. FPS selects 128 complete fields using squared Power-half distances
averaged over the 21 queries, starting closest to the training mean root
field. The grouped cross-validation fits rebuild the masks and dictionaries
on their own training groups (Appendix Table~\ref{tab:circ-folds}).

Circuit BDON, query-concat E2M and direct DeepONet have 39,584, 39,440 and
39,567 trainable parameters, respectively. They share the same sparse
training labels and segment batches. The neural fits use 7,296 updates per
grouped fold and 5,632 updates in the independent-test fit. DFR applies
these budgets to each coordinate network. We average errors
over initializations 7163 and 8209. The waveform-to-matrix networks were
fitted before the independent drives were scored. The dimension and bandwidth for DFR were chosen on separate validation drives. For the increasing-amplitude
Gaussian drive we discard the first 500 samples, giving a first retained
segment offset of 576. Each new multisine contributes 169 segments.

Circuit GFR and LFR average training roots with signed weights, project
onto the positive semidefinite cone and square the result. In the independent
test fit, the validation set selects one waveform bandwidth for all
21 queries.

\subsection{Reconstruction dictionary and forecast horizon}
\label{sec:supp-query-alternatives}
Table~\ref{tab:supp-dfr-dictionaries} keeps the fitted DFR coordinate
networks and validation criterion fixed. In the first column the decoder
uses the training indices selected for BDON and E2M. In the second it uses
all training responses observed at the requested query. We reselect dimension
and bandwidth on the same validation set for each dictionary. The larger
dictionary lowers the mean error in both simulations and for aerosols.
For the circuit the pooled new-multisine scores are close.

\begin{table}[!ht]
\centering\small
\begin{tabular}{@{}lrr@{}}
\toprule
Test set & Shared FPS trajectories & All labeled training inputs\\
\midrule
Moving source & 13.122 & 9.364 \\
Amplitude only & 20.503 & 19.836 \\
Rotating covariance & {13.068} & {9.855} \\
SMEAR II, three-hour history & 11.918 & 9.075 \\
Circuit, grouped folds & 15.969 & 15.736 \\
Circuit, new multisines & 16.339 & 16.342 \\
Circuit, Gaussian drive & 23.890 & 23.132 \\
\bottomrule
\end{tabular}
\caption{DFR test errors under two same-query reconstruction dictionaries.
For laws the entries give \(W_2^2\), in \(10^{-6}\) for the PDE and
\(10^{-3}\) for SMEAR II. Covariance entries give squared Power-half error in units
of \(10^{-3}\) for the simulation and \(10^{-3}\,\mathrm V^2\) for the circuit.
Both entries for rotating covariances use %
{the same six data sets as Table~\ref{tab:threegeom-spd-basic},
with 200 validation curves and 200 test curves per data set}.}
\label{tab:supp-dfr-dictionaries}
\end{table}

For the three-hour history in Table~\ref{tab:smear-test}, the six
horizons contribute equally to the overall \(W_2^2\).
Table~\ref{tab:supp-aerosol-inputs} gives their individual contributions.
LFR has the lowest error at half an hour. BDON has a lower error than
E2M at each horizon, including the final three-hour forecast.

\begin{table}[!ht]
\centering\small\setlength{\tabcolsep}{4pt}
\begin{tabular}{@{}lrrrrrrr@{}}
\toprule
Method & Overall & 0.5 h & 1 h & 1.5 h & 2 h & 2.5 h & 3 h\\
\midrule
BDON & 8.837 & 3.902 & 6.090 & 8.325 & 10.113 & 11.457 & 13.133 \\
E2M & 9.245 & 4.438 & 6.552 & 8.745 & 10.441 & 11.794 & 13.501 \\
Quantile DeepONet & 8.829 & 3.912 & 6.085 & 8.237 & 10.099 & 11.453 & 13.188 \\
DFR & 11.918 & 4.892 & 8.724 & 12.348 & 13.852 & 14.852 & 16.841 \\
GFR & 10.462 & 3.803 & 6.978 & 9.840 & 12.693 & 13.753 & 15.702 \\
LFR & 10.457 & 3.780 & 7.004 & 9.822 & 12.735 & 13.752 & 15.646 \\
\bottomrule
\end{tabular}
\caption{SMEAR II test \(W_2^2\) in \(10^{-3}\) by forecast horizon.
{Forecasts use the preceding three-hour history.}
Each column uses the same 1,103 windows in 2023.}
\label{tab:supp-aerosol-inputs}
\end{table}

\section{Density recovery and paired input errors}
\label{sec:supp-sim-density}

At \(p_k=(k-\tfrac12)/K\), \(K=256\), write \(v_k=Q(p_k)\) and
\(\widehat v_k=\widehat Q(p_k)\). We average \(K^{-1}\sum_k(\widehat v_k-v_k)^2\)
over 496 queries per input.

Rebuilding the coarse anchors of Table~\ref{tab:moving-midpoints} from the
archived training inputs reproduced all observed-grid mean \(W_2^2\) values
within \(8.5\times10^{-12}\).

For the relative errors reported after Table~\ref{tab:moving-midpoints},
let \(\langle\cdot\rangle\) average over all 200 test inputs and the midpoint
cells in the specified group on one split. We report the three-split mean of
\[
  100\sqrt{\frac{\langle W_2^2(\widehat P,P)\rangle}
                   {\langle W_2^2(P,\delta_0)\rangle}}.
\]
Here \(W_2^2(P,\delta_0)=K^{-1}\sum_k Q(p_k)^2\) under the evaluation
quadrature. Zero is the state on the initial and spatial boundaries. At
\(\eta=0.5\) the reference root-mean-square state, pooled across splits, is
0.458 on the 450 interior cells and 0.0294 on the other 62.

Averaging direct-query \(W_2^2\) over midpoints within each input at
\(\eta=0.5\), BDON has lower error than E2M for 593/600 inputs on the
450 interior midpoints (198, 198 and 197 by split) and 539/600 on the other
62. At \(\eta=0\) the counts are 599/600 and 538/600, respectively.

To reconstruct a density, we join adjacent predicted quantiles linearly in probability and extend
each endpoint slope to probability zero or one. For successive state
endpoints \(a_j,a_{j+1}\) and their probability gap \(\Delta p_j\),
the unsmoothed density is \(\Delta p_j/(a_{j+1}-a_j)\) on each
positive-width interval. Integrating this histogram against the
phase-mixture reference CDF gives its cross term in squared density error.
A zero-width interval contributes its probability to the total point mass \(a\).
When \(a>0\), the full law has no Lebesgue density. We retain the original
mass of each positive-width bin, so that \(\int\widehat f=1-a\).
Every query enters both density averages, and \(W_2^2\) uses the full law.

For each of the 200 test inputs we evaluate the saved fits on a CPU at
\(x=a/32\), \(a=1,\ldots,31\), and \(t=b/16\), \(b=1,\ldots,16\).
Each split contributes 99,200 laws per source condition. Passing the reference
quantiles through the same reconstruction gives mean ISE \(2.358\times10^{-3}\)
for the moving source and \(2.123\times10^{-3}\) for amplitude alone. These
values measure the discretization error of the reconstruction. Across the three
splits, quantile DeepONet produces point masses in 26,470 of 297,600 moving-source
predictions (8.89\%) and 15,679 of 297,600 control predictions (5.27\%). The
other five methods give strictly increasing quantiles at the evaluated levels.

For the relative density errors in Table~\ref{tab:threegeom-laws}, we compute
\(\int f_{ij}^2\) from the reference lognormal mixture at each query and give
each input--query pair equal weight. BDON's mean relative error is 2.42\%
for the moving source and 1.84\% for amplitude alone, although the latter
has the larger absolute ISE. Rescaling the state by \(s\mapsto cs\),
\(0<c<1\), in both distributions multiplies ISE by \(1/c\) and preserves
their relative density \(L^2\) error.

\begin{figure}[!htbp]
\centering
\includegraphics[width=.94\linewidth]{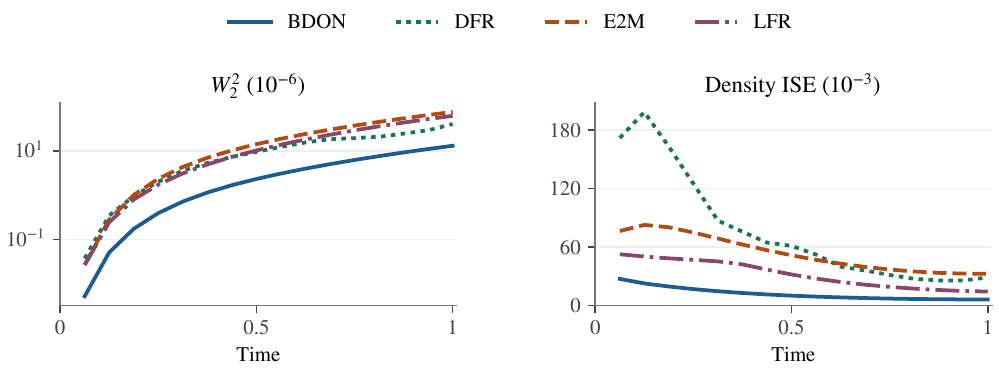}
\caption{Moving-source errors by time at \(\eta=0.5\). At each of the 16 observed
times, both panels average over all 31 spatial positions and 200 test inputs
in each of the three splits. The left panel uses a log scale for \(W_2^2\).
The right panel gives unsmoothed density ISE.}
\label{fig:threegeom-law-time}
\end{figure}

At all 16 observed times on each moving-source split, BDON has lower mean
\(W_2^2\) and density ISE than LFR (Figure~\ref{fig:threegeom-law-time}).
Averaging each curve over the 16 times recovers the corresponding entry
in Table~\ref{tab:threegeom-laws}.

Averaging over the grid within each input,
BDON has smaller full-field \(W_2^2\) than E2M on 593 of 600 moving-source
inputs (198, 198 and 197 by split) and smaller error than LFR on
532 of 600. In the amplitude-only control the counts are 600 and 583,
respectively.

\begin{figure}[!htbp]
\centering
\makebox[\linewidth][c]{\includegraphics[trim=0bp 35bp 0bp 0bp,clip,width=.99\linewidth]{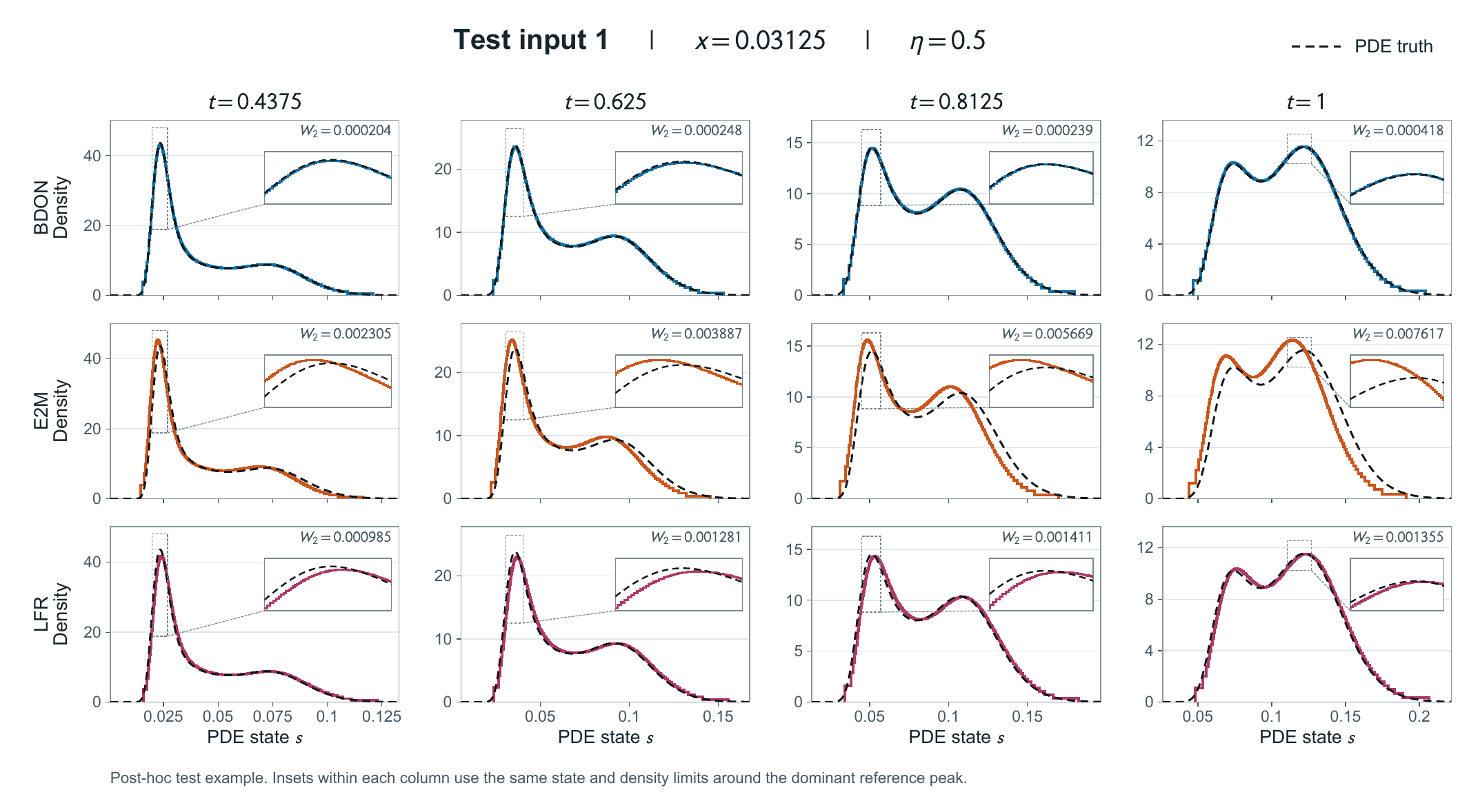}}\par
\vspace{3pt}
\includegraphics[trim=0bp 9bp 0bp 57bp,clip,width=.70\linewidth]{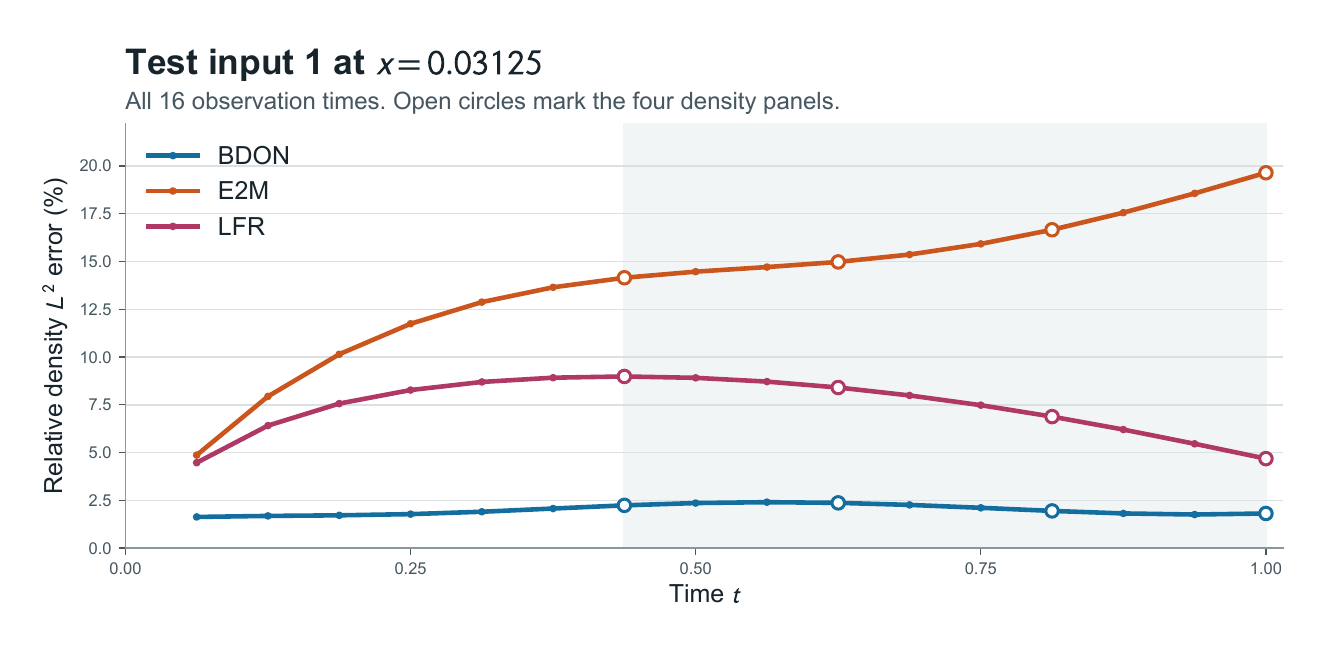}
\caption{Cross-sections of Figure~\ref{fig:threegeom-time-state-surface} at
four observed times. Insets share limits within each column. Dashed curves
give the PDE reference and annotations give \(W_2\). Below, relative density
\(L^2\) error at all 16 times. BDON ranges from 1.63\% to 2.40\%. Between
the first and last open circles E2M rises from 14.15\% to 19.65\% and LFR
falls from 8.98\% to 4.68\%.}
\label{fig:threegeom-density}
\end{figure}

Figure~\ref{fig:threegeom-density} follows input~1 (numbered from zero)
in split 2026111881 at the first interior spatial position, \(x=1/32\). We selected four equally spaced observed times at least \(3/16\)
apart. At each time BDON's relative density error was at most 3\% and its
\(W_2\) at most 2\% of the reference standard deviation. Both comparators
had at least three times BDON's pointwise \(W_2\) and exceeded its density
error and full-field root-mean-square \(W_2\). E2M and LFR erred oppositely
in peak location and height, with residual cosine similarity below \(-0.5\).
Their relative density errors changed monotonically in opposite directions
by at least two percentage points.

Among the three coordinate planes considered, the fixed-\(x\)
plane maximized the smaller comparator-to-BDON ratio of root-mean-square
density error. Among the recorded times the dashed slice maximized the
smallest of the four corresponding \(W_2\) and \(\sqrt{\mathrm{ISE}}\)
ratios. Figure~\ref{fig:threegeom-time-state-surface} uses 241 PDE reference
times. Between observed times BDON and E2M evaluate their networks with
interpolated anchor quantiles. We interpolate LFR's fitted quantiles.
All four cross-sections use observations on the recorded grid.

\enlargethispage{\baselineskip}

\section{A near-linear Ornstein--Uhlenbeck comparison}
\label{sec:supp-ou}
For a forcing curve \(u\) on \([0,2]\), let \(X^u\) solve
\(dX_t^u=(-X_t^u+u(t))\,dt+0.25e^{u(t)/2}\,dB_t\). The initial state
\(X_0^u\sim\tfrac12 N(-1.2,0.18^2)+\tfrac12 N(1.2,0.18^2)\) is independent of the Brownian motion \(B\).
The operator returns a distribution at each time,
\[
 \mathcal G_{\rm OU}\colon C([0,2];\mathbb R)\longrightarrow C([0,2];\mathcal P_2(\mathbb R)),
 \qquad [\mathcal G_{\rm OU}(u)](t)=\operatorname{Law}(X_t^u).
\]
At fixed \(t\), the two Gaussian components have means \(m_u(t)\pm1.2e^{-t}\),
where \(m_u(t)=\int_0^t e^{-(t-s)}u(s)\,ds\). Their common variance depends
nonlinearly on \(u\) through \(e^{u(s)}\). Write \(Q_u(t,p)\) for the quantile
at level \(p\) and let bars denote averages over training curves. The common
shift of the two components gives the approximation
\[
 Q_u(t,p)\ \approx\ \bar Q(t,p)+m_u(t)-\bar m(t).
\]

Over the test inputs and times, this shift accounts for about 98.9\% of
the squared quantile variation around \(\bar Q\). At each time, quadrature
approximates \(m_u(t)\) by a linear combination of the 64 sensor readings.
The global affine fit of GFR and the local affine fit of LFR both reproduce
such a term when they weight the training laws at that time.
{This dominant linear shift makes
the OU setting favorable to GFR and LFR under \(W_2^2\). Both} methods have lower test \(W_2^2\) than all three
neural predictors on each of the five training subsets (Table~\ref{tab:supp-ou}).

{Each fit in Table~\ref{tab:supp-ou} uses \(N=200\) training curves.
BDON and E2M share \(M=32\) trajectories selected by FPS from a core of
100 curves within each training subset. Each trajectory supplies one
quantile function at each of the 101 times. With these same 32 trajectories,
increasing \(N\) to 500 reduced BDON's mean test \(W_2^2\) from 318.4 to
114.0 in units of \(10^{-6}\). The original training budget was specified
in epochs, so the larger training set also allowed more updates per epoch.
At \(N=200\), extending the same FPS sequence from 32 to 64 trajectories
reduced the error from 318.4 to 312.0.}

\begin{table}[!ht]
\centering\small
\begin{tabular}{@{}lrrrrr@{}}
\toprule
& LFR & GFR & \shortstack[r]{{Monotone Quantile}\\DeepONet} & BDON & Query-concat E2M\\
\midrule
Mean test \(W_2^2\) & \textbf{1.358} & 2.225 & 196.019 & 318.384 & 718.004\\
\bottomrule
\end{tabular}
\caption{Mean test \(W_2^2\) in units of \(10^{-6}\) over five training
subsets of 200 curves, with a common set of 400 validation and 500 test
curves. All methods are scored at the same 101 times.
{The OU quantile network preserves monotonicity by accumulating
positive increments. The direct quantile DeepONet in Table~\ref{tab:threegeom-laws}
projects its predictions onto the nondecreasing cone.}}
\label{tab:supp-ou}
\end{table}
\FloatBarrier

\pdfbookmark[1]{References}{supp-references}
\begingroup
\small
\setlength{\bibsep}{2pt plus 1pt}
\putbib[references]
\endgroup
\endbibunit
\end{document}